\documentclass[Afour,sageh,times]{sagej}

\usepackage{textcomp}

\usepackage{pdfpages}
\usepackage{moreverb,url}
\usepackage{dblfloatfix} 

\usepackage[labelsep=period,font={small}]{caption}
\usepackage{multicol}

\usepackage[]{algorithm}
\usepackage[noend]{algpseudocode}

\usepackage{nccmath}
\usepackage{amsthm}
\usepackage{mathtools}
\usepackage[thinc]{esdiff}
\usepackage{mathrsfs}
\usepackage[mathscr]{euscript}
\usepackage[colorinlistoftodos]{todonotes}

\usepackage{comment}

\DeclareMathOperator*{\argmin}{arg\,min}

\usepackage{balance} 
\usepackage{import}
\usepackage{epsfig} 
\usepackage{times} 
\usepackage{amsmath} 
\usepackage{amssymb}  

\usepackage{bm}
\usepackage{epstopdf}
\usepackage{graphicx}
\usepackage{float}
\usepackage{subcaption}
\usepackage{enumitem}
\usepackage{setspace}
\usepackage[export]{adjustbox}

\usepackage{tikz}
\usetikzlibrary{arrows}

\usepackage{xcolor}
\usepackage[dvips,frame,rotate,import]{xy}

\usepackage{url}

\usepackage[bookmarks=true, hyperfootnotes=true]{hyperref}
\hypersetup{
    colorlinks,
    linkcolor={blue!70!black},
    citecolor={blue!50!green},
    urlcolor={blue!70!black},
}

\newtheorem{theorem}{Theorem}

\newtheorem{proposition}[theorem]{Proposition}

\newtheorem{assumption}{Assumption}
\theoremstyle{definition}
\newtheorem{definition}{Definition}
\newtheorem{problem}{Problem}
\newtheorem{remark}{Remark}

\newcommand{\dStar}{D$^*$}
\newcommand{\rrtStar}{RRT$^* \:$}
\newcommand{\rrtX}{RRT$^X \:$}
\newcommand{\algName}{PiP-X}

\newcommand{\subroutine}[1]{\texttt{#1}}

\newcommand{\compositeNode}[2]{$\begin{array}{cc} \cline{1-2}
    \multicolumn{1}{|c|}{#1} & \multicolumn{1}{c|}{#2} \\\cline{1-2} \end{array}$}
 
\algdef{SE}[SUBALG]{Indent}{EndIndent}{}{\algorithmicend\ }%
\algtext*{Indent}
\algtext*{EndIndent}

\definecolor{medium-blue}{rgb}{0,0.25,1}
\definecolor{medium-green}{rgb}{0,0.75,0.25}

\newcommand{\manuscriptRevisions}[1]{\textcolor{black}{#1}} 

\newcommand{\figref}[1]{{Figure~\ref{#1}}}

\newcommand{\eref}[1]{Eq.~\eqref{#1}}
\newcommand{\secref}[1]{Section~\ref{#1}}
\newcommand{\algoref}[1]{Algorithm~\ref{#1}}
\newcommand{\algolineref}[1]{(line~\ref{#1})}
\newcommand{\algomultilineref}[2]{(lines~\ref{#1}$-$\ref{#2})}

\newcommand\tab[1][1cm]{\hspace*{#1}}

\newcommand{\norm}[1]{\left\lVert#1\right\rVert}

\newcommand{\dynamicsFn}{\mathbf{f}}
\newcommand{\stateVector}{\mathbf{x}}
\newcommand{\inputVector}{\mathbf{u}}
\newcommand{\configuration}{\bm{q}}

\newcommand{\stateSpace}{\mathbb{R}^n}
\newcommand{\funnel}{\mathcal{F}}
\newcommand{\ellipsoidalSet}{\boldsymbol{\mathcal{E}}}

\newcommand{\LyapunovFunction}{V(t,\stateVector)}
\newcommand{\LyapunovFunctionDerivative}{\Dot{V}(t,\stateVector)}
\newcommand{\levelSet}{\mathcal{B}}
\newcommand{\ellipsoid}{\mathcal{E}}
\newcommand{\funnelLibrary}{\mathfrak{L}}
\newcommand{\priorityQ}{\mathcal{Q}}

\newcommand{\config}{\mathcal{C}}
\newcommand{\configSpace}{$\mathcal{C}$-space}
\newcommand{\workSpace}{\mathcal{W}}
\newcommand{\obstacleSpace}{\mathcal{O}}

\newcommand{\searchFunnel}{\mathscr{F}}
\newcommand{\searchGraph}{\mathcal{G}}

\def\volumeyear{2026}

\begin{document}


\runninghead{M~Jaffar, Chen, Otte}

\title{PiP-X revisited: Online global feedback motion planning in dynamic workspaces using forward reachable funnels} 

\author{Mohamed Khalid~M Jaffar, Yi-Hsuan~Chen, Michael~Otte}

\affiliation{A preliminary version of this work was presented at the 15th International Workshop on the Algorithmic Foundations of Robotics (WAFR 2022).\\ The authors are affiliated with the Department of Aerospace Engineering, University of Maryland, College Park, MD, USA.}

\corrauth{Michael Otte, 3179 Glenn L. Martin Hall, 4298 Campus Drive, College Park, MD 20742, USA}
\email{\tt otte@umd.edu}


\begin{abstract}

Computing kinodynamically feasible motion plans and repairing them on-the-fly as the environment changes is a challenging, yet relevant problem in robot navigation. We propose an online sampling-based motion \textit{replanning} algorithm using finite-time invariant sets, commonly referred to as {`funnels'}. We combine concepts from dynamical systems analysis, sampling-based planning, and graph-search methods to create a single framework that enables long-horizon feedback motion planning with online replanning for robots with nonlinear dynamics in dynamic workspaces. 

\hspace{3mm} A \textit{volumetric} roadmap of funnel-edges is built in the configuration space using sampling-based methods and the optimal sequencing of funnel-edges --- funnel-path --- from robot configuration to a desired goal region is determined by computing the shortest-path subgraph (tree) in the constructed funnel roadmap. Formally certifying the stability of closed-loop trajectories using invariant set theory and Lyapunov sublevel sets ensures invariance of the set-based funnel-paths, hence providing collision-free safety guarantees. Though not required, our method uses a pre-computed library of motion primitives to speedup online computation of feedback motion plans that are volumetric in nature.

\hspace{3mm} We introduce a novel {directed-graph data structure} to represent the funnel roadmap and its inter-sequenceability, helping us leverage graph-based incremental search to quickly rewire kinodynamically feasible and controllable motion plans \textit{on-the-fly} in response to changes in the environment. We validate our approach in simulation on a unicycle, cart-pole, and a quadrotor system in a variety of scenarios within a maze, road, and a random forest environment. Using Monte Carlo trials, we evaluate the performance in terms of algorithm success, traversed trajectory length, and runtime.

\end{abstract}


\maketitle

\section{Introduction}
\label{sec:introduction}
The ability to replan is essential whenever a robot must explore an unknown or changing environment while using a limited sensor radius. In scenarios where the environment contains fast-moving obstacles or is densely cluttered with obstacles, a new motion plan must be quickly calculated whenever newly gathered information about obstacles invalidates the current plan. Likewise, it is also essential that any global motion plan (or replan) respects the kinodynamic constraints and controllability of the robot system. \textit{Feedback motion planning} (FMP) algorithms achieve such compatibility by considering this dual requirement of motion planning and control in tandem.


For robots that must react quickly to changes in the obstacle space, the computational complexity of \mbox{brute force} replanning---planning from scratch whenever the environment changes---is often impractical. In the case of feedback motion planning, the need to calculate \textit{controllable} motion plans further increases the computational burden of replanning (especially when the valid \mbox{state space} is \mbox{non-convex} due to obstacles and/or other system constraints). It is much more efficient to reuse the valid portions of previous plans, \textit{repairing} only the invalid parts to respect the new changes. Incremental search methods which utilize information up to the current time instance to plan/replan in the future can be adapted to achieve such quick replanning. However, the use of such methods in the replanning literature so far has been limited to discrete grids and graphs in which edges represent one-dimensional trajectories through \mbox{space-time}. 

This paper presents a sampling-based, \textit{long-horizon} online motion planning/replanning algorithm using trajectories with certified regions of stability, commonly referred to as \textit{funnels}. We extend sampling-based motion planners to nonlinear robot systems in dynamic workspaces. Using dynamical systems analysis and invariant set theory, we compute kinodynamically feasible and verified trajectories with formal stability guarantees. The use of sampling-based planning enables our algorithm to be computationally tractable for higher dimensional systems and configuration spaces. We extend the use of aforementioned incremental search techniques to the case of \textit{volumetric} \mbox{funnel-edges} by introducing a novel graph data structure to model a roadmap of funnels. Additionally, our method is capable of using a library of funnels to speedup online computation.

The algorithm that we present is called \textbf{PiP-X} (Planning/replanning in Pipes in dynamic or initially unknown environments), a novel kinodynamically-feasible, \textit{online} motion \textit{replanning} algorithm that is relevant in practical scenarios such as safely navigating a mobile robot through dynamic workspaces. 
Our method quickly computes and continuously updates kinodynamically feasible \mbox{motion plans} with \textit{formal} invariance guarantees that can be safely tracked by nonlinear robot systems despite changes in obstacle space. We recast the challenging problem of online feedback motion \mbox{replanning} as a discrete graph search by mapping the roadmap of volumetric funnels in the high dimensional state space to a bipartite graph data structure representation. 

\manuscriptRevisions{A traditional robot autonomy stack typically has a hierarchical architecture
with separate blocks for motion planning and control; in contrast,
\textit{feedback motion planning} reconciles the two into a tightly coupled framework for robust motion control. Funnels provide a concrete mechanism to achieve this coupling. 
The use of funnels \textit{in lieu} of one-dimensional trajectories through space-time for sampling-based replanning is advantageous because it serves as a bridge between discrete combinatorial methods (graph-based motion planning) and system analysis (controller design and verification).}  
In essence, we obtain a motion replanning algorithm that respects the closed-loop dynamics of the robot, computes minimum-cost long-horizon trajectories (with formal invariance guarantees) to the goal, and replans on-the-fly to avoid dynamic obstacles.

To the best of the authors' knowledge, this is the first work to propose techniques for funnel-based FMP using quick graph rewiring algorithms. Leveraging the rich literature in sampling-based planning, dynamical systems analysis, and discrete graph search, it sets the foundations for long-horizon online feedback motion replanning by introducing a new form of \textit{volumetric funnel roadmaps}. This paper does not suggest an improved way to compute funnels, but rather presents a new technique of using efficient methods of funnel computation to motion plan/replan for a general nonlinear robot system in dynamic workspaces.

\begin{figure}[h!]
    \centering
    \includegraphics[width=\columnwidth]{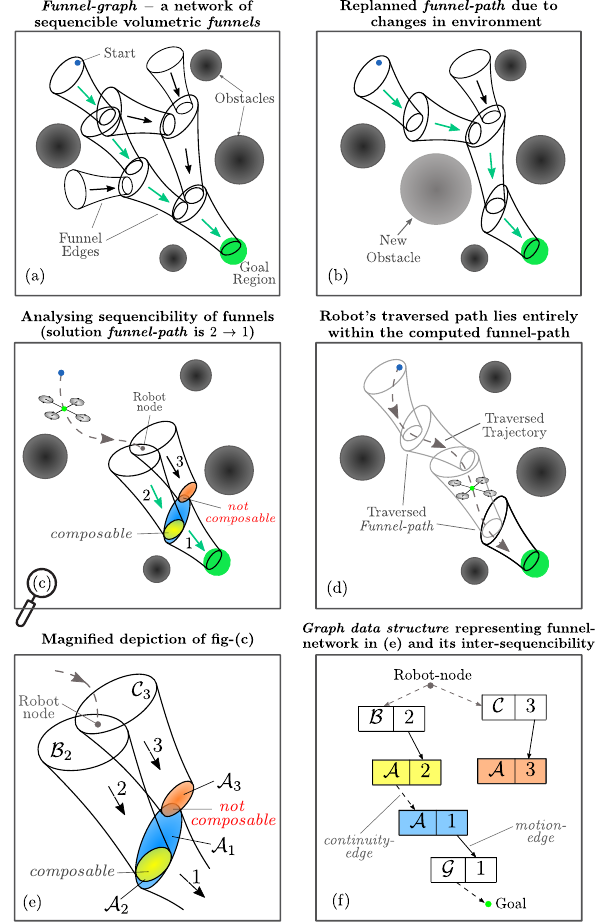}
    \caption{Online funnel-based replanning algorithm, \algName: (a) Funnel roadmap, a network of finite-time invariant sets --- \textit{funnels}, each ``flowing" into the subsequent funnel, finally into the goal region. (b) Rewiring of the \textit{funnel-path} when changes in the environment are sensed (c) Analyzing composability of funnels (d) Trajectory of the robot lies completely inside the traversed funnel-path (e) Labeled funnel-edges, inlets and outlets (f) Representing funnel connectivity (solid \textit{motion-edges}) and inter-composability (dashed \textit{continuity-edges}) as a \textit{graph data structure} to enable quick and efficient graph-based \mbox{replanning}. The solution path is $\mathcal{B}_2$$-$$\mathcal{A}_2$$-$$\mathcal{A}_1$$-$$\mathcal{G}_1$.}
    \label{fig:visual_abstract}
\end{figure}

\subsection{Statement of contributions}
The contributions of this work are three-fold.
\begin{enumerate}[noitemsep,topsep=5pt]
    \item \algName: \textit{Global} feedback motion replanning with funnels, using sampling-based roadmaps and incremental graph search.
    \item A novel technique to represent a roadmap of funnels and its inter-sequenceability using a bipartite graph data structure with \textit{augmented} vertices and edge-sets.
    \item Implicitly address the two-point boundary value problem (TP-BVP) during graph rewiring by using the system's stability analysis and funnel sequenceability.
\end{enumerate}

A preliminary version of this paper appeared in the conference proceedings of the International Workshop on the Algorithmic Foundations of Robotics (WAFR) \citep{Jaffar.Otte.WAFR22}. Major extensions in this journal version include: a more detailed technical background with visualizations in \secref{sec:preliminaries}; an in-depth description of our funnel computation method and funnel-based FMP algorithm in \secref{sec:approach}; validation in two additional platforms: \manuscriptRevisions{unicycle} (\secref{sec:numerical_results}) and \mbox{cart-pole} (\secref{sec:cart_pole_example}), and \manuscriptRevisions{performance and comparison analysis (\secref{subsec:discussions})
on a simulated quadrotor in two new environments: initially unknown forest 
and dynamically changing maze. We also release an open-source toolbox\footnote{\href{https://github.com/khalid2696/computeSOSFunnels}{\texttt{github.com/khalid2696/computeSOSFunnels}}} to compute funnels using SOS programming. This work also appears in the first author's doctoral dissertation~\citep{jaffarDissertation2026}.}

\manuscriptRevisions{\subsection{Authors' note}
An earlier paper (written by the first and third authors of the current paper) describing our work on this topic was previously accepted to IJRR but then subsequently retracted at authors' request~\citep{ijrr_retraction_notice}. Our reason for requesting retraction was the discovery of errors in our codebase by the (now) second author of the current paper. The second author discovered the errors while attempting to continue our lab's research on this topic. All three authors have worked together to ensure that the new codebase used for the experimental results of the current paper is robust and also easy to use. Indeed, we have released the codebase\footnote{\href{https://github.com/khalid2696/pipx-revisited}{\texttt{github.com/khalid2696/pipx-revisited}}} under an open source license so that other researchers can see all of the details and build on our ideas more easily. 
In the process of refining our code, we discovered that the funnel-based motion planning approach itself improves if we use forward-reachable invariant funnels, instead of backward reachable funnels. Therefore, the specific methods used to calculate funnels have changed between the retracted paper and this current work. All three authors stand behind the results published in the current version of the paper.}

\subsection{Outline}
The remainder of this paper is structured as follows. \secref{sec:related_work} outlines the related work, and \secref{sec:preliminaries} provides the necessary theoretical background while introducing the notation used in the paper. \secref{sec:problem_formulation} formalizes the problem setup, and \secref{sec:approach} describes our approach. Sections~\ref{sec:numerical_results}--\ref{sec:cart_pole_example} validate the method via numerical results, and \secref{sec:conclusion} concludes the paper with a summary of key takeaways.

\section{Related Work}
\label{sec:related_work}

\manuscriptRevisions{Our approach builds on existing literature in the fields of sampling-based motion planning, graph search-based fast replanning, and feedback motion planning. It differs from previous work in that it is one of the \textit{first} long-horizon online feedback motion replanning algorithms using funnels.}

\subsection{Sampling-based kinodynamic motion planning}

Geometric sampling-based motion planners such as probabilistic roadmaps (PRM) \citep{Kavraki.etal.PRM96} and rapidly exploring random trees (RRT) \citep{Kuffner.Lavalle.ICRA00} have proven to be effective and practical in high-dimensional configuration spaces. \citet{Karaman.Frazzoli.RRT*11} propose RRT$^*$ with theoretical proofs of asymptotic optimality. RRT$^\#$ algorithm presented by \citet{Arslan.Tsiotras.RRTSharp13} improves the convergence rate, making it suitable for online implementation. 
To address motion planning for differentially constrained robots, numerous researchers have extended such geometric planners to kinodynamic systems \citep{Hsu.etal.IJRR02, Karaman.Frazzoli.CDC10, Arteaga.etal.RAL21, Becerra.etal.TRO21}. 

Sampling-based kinodynamic variants ``steer" the vehicle by randomly sampling control inputs and forward simulating the trajectory based on the dynamics \citep{Lavalle2001Kinodynamic, Kleinbort.etal.RAL18}. SST and asymptotically optimal SST$^*$ \citep{Li.Littelfield.Bekris.IJRR16} are kinodynamic planners that do not rely on a steering function, and instead use selective propagation/pruning to maintain a sparse tree.
For complex systems with unstable dynamics, \citet{Kuwata.etal.ToC09} propose CL-RRT that uses closed-loop prediction for trajectory generation, growing a tree in the reference-trajectory space; \citet{Arslan.etal.ICRA17} present an asymptotically optimal extension to it. 

\manuscriptRevisions{Several other works use paths obtained from a geometric planner to seed an optimal control problem, solved via shooting methods~\citep{Hwan.Karaman.Frazzoli.CDC11} or closed-form solutions~\citep{Webb.Berg.ICRA13}. Alternatively, geometric paths are smoothed via splines or trajectory optimization~\citep{Ravankar.etal.PathSmoothening} and tracked using feedback controllers such as PID or receding-horizon control~\citep{Basescu.Moore.ICRA20}.}

\subsection{Graph-based motion replanning in dynamic environments}

Earlier work on graph replanning --- D$^*$~\citep{Stentz95.DStar}, LPA$^*$~\citep{Koenig.etal.AAAI04}, and \dStar Lite~\citep{Koenig.Likachev.AAAI02} were based on heuristic-guided shortest-path repairs on a discrete grid embedded in the robot's workspace. 
Such discretization assumes constant resolution, requires pre- or post-processing for kinodynamic feasibility, and scales exponentially with system dimension.
Nevertheless, they provide a strong algorithmic foundation for developing quick, efficient replanning algorithms that are useful in cases such as \textit{geometric} path planning, where robot's kinematics, dynamics, or control can be ignored.

Previous work on sampling-based replanning focused on the feasibility problem: ERRT \citep{bruce2002.ERRT}, DRRT \citep{Ferguson2006.DRRT} and multipartite RRT \citep{Zucker2007.MultipartiteRRT} completely prune the edges in collision, and attempt to rejoin the disconnected branches to the rooted tree. \rrtX proposed by \citet{Otte.Frazzoli.RRTX16} was the first \textit{asymptotically optimal} sampling-based replanning algorithm. It rewires the shortest-path tree from goal to exclude tree nodes and edges that are in collision, similar to \dStar Lite. The underlying search graph --- built iteratively through sampling and a rewiring-cascade step --- ensures quick repairs and is well-suited for motion replanning on-the-fly. Another technique is to resample configurations based on heuristics \citep{Gammell.etal.IJRR20} and leverage the rewiring step from \rrtStar to locally repair the solution branch around newly sensed obstacles \citep{Connell.La.SMC17, Adiyatov.etal.ICMA17}.

Completeness and optimality guarantees have been achieved for geometric path replanning, but incorporating robot dynamics without violating these guarantees remains an active area of research. Specifically, most of the optimal sampling-based and replanning algorithms require solving the two-point boundary value problem (TPBVP) which is generally difficult for non-holonomic robots, limiting their practical applicability to cases where such calculations are possible. Some techniques have been proposed to solve the kinodynamic replanning problem without using a two-point BVP solver \citep{Li.Littelfield.Bekris.IJRR16, Nayak2022}, achieving near-optimality. However, most previous works consider simple or linearized dynamics without considering uncertainties and unmodelled effects. Solving the intrinsic TPBVP for a nonlinear system remains challenging and computationally intractable for online implementation.

\manuscriptRevisions{A related use of graphs with set-valued vertices appears in the graphs of convex sets (GCS) framework~\citep{Marcucci2024}, which transcribes motion
planning around obstacles into a mixed-integer convex program (MICP) over a convex decomposition of the free space~\citep{Marcucci2023}. While GCS and our work share the notion of a graph whose elements are volumetric regions rather than points, GCS solves a single optimization over a \textit{static} workspace decomposition to compute one globally optimal trajectory, whereas we maintain a shortest-path tree over a volumetric roadmap of invariant sets (funnels) and continually rewire it as the obstacle space changes. Moreover, edges in GCS encode geometric overlap between free-space regions, rather than the closed-loop reachability and set invariance that our funnel-edges certify.}

\subsection{Feedback motion planning using funnels}

Historically, robot planning stacks have had a hierarchical structure: a high-level path planner computes an open-loop trajectory and a low-level controller stabilizes and tracks the trajectory. This decoupled approach is limiting in practice because the robot's kinodynamic constraints, actuator saturations, or modeling uncertainties might render the planned path infeasible to track. Tracking errors between the planned and actual trajectories can lead to critical failures such as collisions with obstacles. These shortcomings are addressed through \textit{feedback motion planning} (FMP), in which the motion planner explicitly considers the stabilizing feedback controller to formalize planning for dynamical systems. \citet{mason1985mechanics} introduced the `funnel' metaphor, later adopted to describe locally stabilized and verified trajectories. \citet{burridge1999sequential} presented an illustration of sequentially composed funnels reaching a goal region (similar to \figref{fig:visual_abstract}-d), motivating researchers to use such funnels for feedback motion planning.

\citet{Tedrake.etal.IJRR10} popularized the notion of LQR-trees, an algorithm that covers the robot's state space using a tree of trajectories, each locally stabilized by a time-varying LQR controller and certified by Lyapunov theory. \citet{Tobenkin.etal.IFAC11} presented a detailed approach on how to compute these regions of finite-time invariance using sum-of-squares (SOS) programming. 
Similar work by the same research group leverages the concepts of funnels to develop planning algorithms for UAV perching \citep{Moore.etal.BB14}, double pendulum \citep{Majumdar.Ahmadi.Tedrake.ICRA13}, and a cart-pole \citep{Reist.etal.IJRR16}.
However, these methods are computationally intensive and are not suitable for scenarios in which the obstacles are not known \textit{a priori}. \citet{Majumdar.Tedrake.IJRR17} computed funnel libraries offline and use them to plan online for flying a glider through a workspace with static obstacles.
\manuscriptRevisions{Our approach shares much in common with this line of work, but differs in that it uses a formal \textit{bipartite graph} to represent a volumetric roadmap of funnel-edges and rewires the optimal funnel-path on-the-fly, rather than planning once against \textit{a priori} known obstacles in a static environment.}

\manuscriptRevisions{An early precursor to composing certified tubes for motion planning is the work of
\citet{LeNy2012} that parametrized input-to-state-stability tubes around trajectories and sequentially composed them using an RRT-like planner.
More recently, funnel-based planning and control has seen renewed interest across a broad range of applications. For uncertain high-dimensional systems, \citet{Verginis.etal.WAFR20, Verginis.etal.TRO23} propose the KDF framework, which couples geometric sampling-based planners with funnel control to guarantee that tracking errors remain within user-prescribed limits around the planned path. 
\citet{Lapandic2024} extend KDF to underactuated surface vehicles subject to input saturation and unknown hydrodynamic disturbances. 
In the spirit of sequential composition, \citet{Durmaz2024} construct sparse trees of elliptical regions with associated nonlinear feedback control policies for feedback motion planning of unmanned surface vehicles.
} 

\manuscriptRevisions{A parallel line of work has focused on making funnel computation itself more tractable and less conservative~\citep{Seo2021,Jang2021}. 
\citet{Ahmadi2014} propose DSOS and SDSOS programming, which replace the semidefinite constraints of SOS with linear and second-order cone programs, respectively, trading conservatism in exchange for substantial gains in
computation time.
\citet{Reynolds2021} cast funnel synthesis for 6-DOF powered-descent guidance as a numerical optimal control problem.
\citet{Kim2023} compute controlled invariant sets for systems with Lipschitz nonlinearities by reformulating the underlying differential linear matrix inequality (DLMI), while \citet{Kim2024} jointly optimize the nominal trajectory and controlled invariant funnel, keeping the funnel valid under state and input constraints. 
Subsequent extensions provide funnel invariance certificates via LMI copositivity conditions \citep{Kim2025}. 
These works are complementary to ours: they improve the offline stage of computing individual funnels, whereas our contribution lies in the \textit{online} phase --- computing an optimal sequence of funnels and continually repairing solution funnel-paths as the obstacle space changes.  Indeed, the FMP algorithm that we propose could, in principle, use any of the aforementioned funnel synthesis methods to populate the pre-computed library of funnels instead of the SOS-based approach adopted in this paper.}

\manuscriptRevisions{Funnels are conceptually similar to the \textit{tubes} of robust model predictive control (MPC), first proposed by \citet{mayne2005robust}, where an ancillary feedback controller confines the system to an invariant tube around a nominal predicted trajectory. Dynamic tube MPC~\citep{Lopez2019} co-optimizes the tube geometry online; and \citet{Sasfi2023} construct the tube from a control contraction metric within a robust adaptive MPC scheme. Tube MPC, however, is a receding-horizon \textit{local} control technique: it presumes a reference to track and re-solves an optimization problem at every step. Our funnel-based FMP framework instead addresses the complementary \textit{global} problem of composing certified maneuvers into a minimum-cost path to the goal, and repairing that path combinatorially when the environment changes.} 

\manuscriptRevisions{Beyond optimization-based exact certificates, researchers have also explored learned and empirical alternatives to characterize funnels. 
\citet{Garimella2018} compute approximate disturbance invariant sets for nonlinear systems using dynamics rollouts. 
\citet{Manchester.Kuindersma.AuRo19} adopt direct transcription and \citet{Ravanbakhsh.etal.arXiv19} propose funnel generator functions to synthesize approximate funnels. \citet{Fan2020} approximate tube dynamics in a robust MPC with deep neural networks. \citet{Dawson2023} survey neural certificate methods that learn Lyapunov and barrier certificates jointly with the controller, and \citet{Sharma2023} learn a robust controller with neural networks that certify disturbance-rejection tubes around nominal trajectories. 
Such approximate or data-driven funnels trade the deterministic guarantees of convex-optimization-based funnel synthesis for tractability --- an approach philosophically similar to the simulation-based LQR-trees of \citet{Reist.etal.IJRR16}, and one that mirrors our own use of rollout-based statistical certificates for cart-pole swing maneuvers (Section~\ref{sec:cart_pole_example}).
}

\subsection{Other related work}
In parallel to Lyapunov theory-based analysis, researchers have proposed different techniques for reachability set-based trajectory planning \citep{Bajcsy.etal.CDC19, Kousik.etal.IJRR20}. FaSTrack \citep{Herbert.etal.CDC17} is an adversarial game-theoretical approach to generate worst-case tracking error bounds around trajectories using Hamilton-Jacobi reachability analysis. 
\manuscriptRevisions{More recently, \citet{Liu2024} compute control-parameterized zonotope reachable sets for real-time receding-horizon planning in autonomous vehicles.
}

Optimization-based approaches such as CHOMP \citep{Ratliff.etal.ICRA09,  Zucker.etal.IJRR13} and TrajOpt \citep{Schulman.etal.IJRR14} are also popular in the context of motion \mbox{replanning} in dynamic spaces. 
These methods pose collision avoidance as a receding-horizon trajectory optimization problem with smoothness and dynamics constraints \citep{Borrelli.etal.CDC04, Park.etal.ICAPS12}, and are solved numerically \citep{Richards.How.ACC02,Blackmore.etal.ToR11}.
An application of an optimization-based collision avoidance framework for autonomous parking is presented by \citet{Zhang.etal.ToCS20}.

\manuscriptRevisions{Relatedly, contraction theory~\citep{Lohmiller1998} certifies incremental stability (convergence between any two trajectories) through a differential analysis of the system dynamics. Control contraction metrics (CCMs)~\citep{Manchester2017} yield fixed-size invariant tubes valid around any nominal trajectory, enabling tube-guarded planning with off-the-shelf planners~\citep{Singh2023}. \citet{Sun2021} propose neural approximations of CCMs for real-time implementation; see \citet{Tsukamoto2021} for a tutorial overview. CCM certificates are trajectory-independent by construction, which is attractive for online planning but can be conservative and computationally demanding for high-dimensional systems. Our approach instead computes trajectory-specific invariance certificates offline and optimally sequences them at runtime.}

\manuscriptRevisions{We distinguish our use of the term `funnel' from that in funnel control \citep{Ilchmann2002, Berger2025} and prescribed performance control (PPC)
\citep{Bechlioulis2008, Bu2023}; those are model-free adaptive control techniques that force the tracking error to evolve within a user-prescribed time-varying performance envelope. In such works, the funnel is a design specification on
the error dynamics rather than a certified invariant set of the closed-loop system. The KDF line of work \citep{Verginis.etal.WAFR20, Verginis.etal.TRO23, Lapandic2024} leverages precisely this machinery for
kinodynamic motion planning.}

\manuscriptRevisions{
The \textbf{contributions} of our paper is extending previous work in funnel-based motion planning to \textit{\mbox{long-horizon} \mbox{on-the-fly} replanning} by using graph rewiring techniques. Our algorithm generates kinodynamically feasible closed-loop trajectories with associated invariance certificates for 
nonlinear robot systems. A key contribution of our work is that we introduce a novel \textit{bipartite graph} data structure 
to map a volumetric roadmap of funnels, helping us leverage efficient graph search algorithms to quickly rewire motion plans, while implicitly solving the two-point boundary value problem. Through a graph-based representation, we recast the challenging problem of feedback motion replanning for non-trivial systems as a discrete shortest-path problem, making it tractable for real-time replanning in obstacle-cluttered dynamic workspaces.}

\section{Preliminaries}
\label{sec:preliminaries}

Our approach combines concepts from invariant set analysis for dynamical systems, design of a library of verified motion primitives, and graph-based incremental replanning techniques. This section provides the requisite conceptual background while introducing the notation used in the rest of the paper.

\subsection{\manuscriptRevisions{Invariant set analysis via Lyapunov theory}}
\label{subsec:invariant_set_theory}

\begin{figure}[t]
    \centering
    \includegraphics[width=0.7\columnwidth]{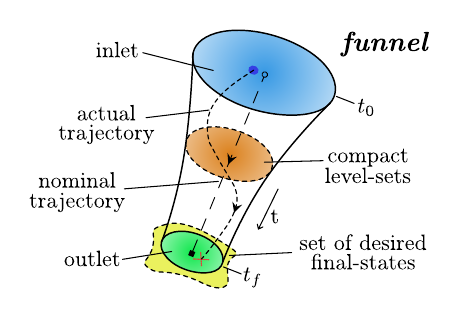}
    \caption{A sample funnel -- finite-time invariant set, backward-reachable to a compact region of desired final states, $\mathcal{X}_f$ (yellow).}
    \label{fig:sample_funnel}
\end{figure}

The notion of region of attraction of asymptotically stable fixed points can be extended to certifying time-varying trajectories. Such regions of finite-time invariance around a trajectory are referred to as \textit{funnels} \citep{Tobenkin.etal.IFAC11}. Consider a closed-loop nonlinear system,
\begin{equation}
    \label{eq:closed_loop_state_equation}
    \Dot{\stateVector}(t) = \dynamicsFn(t,\stateVector), \qquad \stateVector(t_0) = \stateVector_0,
\end{equation}
where state $\stateVector \in \stateSpace$ and $\dynamicsFn$ is Lipschitz continuous in $\stateVector$ and piecewise continuous in $t$, guaranteeing existence and uniqueness of a solution \citep{SlotineBook}. Considering a finite time interval $[t_0,\,t_f]$, a funnel is formally defined as,
\begin{definition}
\label{def:funnel}
\textbf{\textsc{Funnel}} --- A set $\funnel \subseteq [t_0 ,t_f] \times \stateSpace$, such that for each ($\tau,\stateVector_\tau$) $\in \funnel$, the solution to \eqref{eq:closed_loop_state_equation}, $\stateVector(t)$ with initial condition $\stateVector(\tau) = \stateVector_{\tau}$ lies entirely within $\funnel$ until the end of the finite-time horizon, i.e., $(t,\stateVector) \in \funnel$ $\forall$ $t \in$ $[\tau,t_f]$.
\end{definition} 

Intuitively, if the closed-loop system starts within the funnel, then the states evolving under the system dynamics~\eqref{eq:closed_loop_state_equation} remain within the funnel until the final time, assuming perfect model knowledge and no external disturbances. We leverage tools from Lyapunov theory to compute bounded, \manuscriptRevisions{inner (or outer)} approximations of the funnel. Consider compact sublevel sets of a positive definite time-varying Lyapunov function $\LyapunovFunction$,
\begin{equation}
    \levelSet(t) = \{\stateVector \mid \LyapunovFunction \leq \rho(t)\}, \quad t \in [t_0 ,t_f],
    \label{eq:Lyapunov_level_set}
\end{equation}
where $\rho(t) > 0$ is a real-valued function describing the time-varying boundary value of the level sets. Let $V$ and $\rho$ be continuously differentiable. A sufficient condition for invariance derived at the boundary of the sublevel sets $\partial\levelSet(t)$, formulated in terms of $\rho(t)$ is:
\begin{align}
\begin{split}
    &\LyapunovFunction = \rho(t) \implies \LyapunovFunctionDerivative \leq \Dot{\rho}(t) \\
    &\LyapunovFunctionDerivative = \diffp{\LyapunovFunction}{t} + \diffp{\LyapunovFunction}{\stateVector}\dynamicsFn(t,\stateVector) .
    \end{split}
    \label{eq:Lyapunov_invariance_condition}
\end{align}
\manuscriptRevisions{In other words, for invariance, rate of change of the Lyapunov function at boundary $\partial\levelSet(t)$ should be no greater than the rate of change of level set function $\rho(t)$.} Then the set defined as
\begin{equation}
    \funnel = \{(t, \stateVector) \mid t \in [t_0,\, t_f],\; \stateVector \in \levelSet(t)\},
    \label{eq:funnel_equation_general}
\end{equation}
satisfying the condition in \eqref{eq:Lyapunov_invariance_condition} along with $\nabla_{\stateVector} V \neq \mathbf{0}$ on $\partial\levelSet(t)$ is a funnel \citep{Tobenkin.etal.IFAC11, Moore.etal.BB14}. \manuscriptRevisions{We call $\mathcal{\levelSet}(t_0)$ the \textit{inlet} and $\mathcal{\levelSet}(t_f)$ the \textit{outlet}.}

\manuscriptRevisions{Primarily, there are two types of funnels: forward reachable sets (FRS) and backward reachable sets (BRS). 
For a compact set of possible initial states $\mathcal{X}_i \subseteq \stateSpace$, FRS are outer approximations of possible future states in the finite time horizon. FRS funnels are computed with the constraint: $\stateVector(t_0) \in \mathcal{X}_i \implies  (t_0,\stateVector(t_0)) \in \funnel$, or alternatively, $\mathcal{X}_i \subseteq \levelSet({t_0})$.
In contrast, backward reachable sets are funnels that end within a given compact set of desired final states $\mathcal{X}_f \subseteq \stateSpace$, i.e., $\levelSet({t_f}) \subseteq \mathcal{X}_f$.
A sample (BRS) funnel with its parts labeled can be found in \figref{fig:sample_funnel}.}

\manuscriptRevisions{In contrast to our prior work \citep{Jaffar.Otte.WAFR22} that considered backward reachable sets for funnel-based motion planning, this paper uses \textit{forward} reachable (invariant) sets. We believe FRS funnels are better suited for motion replanning, as also noted by \citet{Majumdar.Tedrake.IJRR17}. In FRS analysis we compute \textit{minimum-volume} outer approximations of the set reachable from a compact inlet --- precisely what must be collision-checked --- and tight funnels are more readily fitted through narrow gaps in cluttered workspaces. BRS computation instead \textit{maximizes} the volume flowing into a prescribed outlet, since the relevant question there is how large a set of initial states reaches the goal; a well-designed stabilizing controller therefore yields a small FRS and a large BRS. We remark that BRS computation is more relevant in control systems analysis that involves studying the convergence and asymptotic stability properties of the closed-loop system.}

\manuscriptRevisions{We minimize the volume of FRS funnel that `flows' from the set of initial states $\mathcal{X}_i$ using tools from numerical optimization --- {Sum-of-Squares} (SOS) programming to be specific. 
\secref{subsec:funnel_computation} describes how to compute such \textit{minimum volume} funnels parametrized by quadratic Lyapunov functions, for systems with piecewise polynomial-approximated dynamics.}

\subsection{\manuscriptRevisions{Motion primitive libraries}}
\label{subsec:trajectory_library_basics}

The idea of saving a pre-computed library of motion primitives for online planning has seen considerable research in the past. \citet{Dey.etal.AAAI12} provide an optimization-based approach to design the library, abstracting the information and sequence of trajectories. Maneuver Automaton by \citet{Frazzoli.Dahleh.Feron.TRO05} formalizes the relevant properties of trajectory libraries required for online sequencing, providing a theoretical foundation. 

The condition for sequencing trajectories presented by \citet{burridge1999sequential} can be extended to funnels by analyzing the compact invariant sets satisfying \eqref{eq:Lyapunov_level_set}--\eqref{eq:funnel_equation_general}, $\levelSet(t)$ at the final and initial time. An ordered pair of funnels, ($\mathcal{F}_i$, $\mathcal{F}_j$) is \textit{sequentially composable} if \mbox{$\levelSet_i(t_{f_i}) \subseteq \levelSet_j(t_{0_j})$}. However, this is often a strict condition, and is not necessary for composing motion plans. In order to analyze the sequenceability of trajectories (or funnels) for motion planning, we decompose the state vector into cyclic and non-cyclic states,
$\stateVector = [\stateVector_c^\top \; \stateVector_{nc}^\top]^\top$. 
Cyclic states are defined as (generalized) coordinates to which the open-loop dynamics of a system, $\Dot{\stateVector} = \dynamicsFn_{\,\mathrm{ol}}(t,\stateVector,\inputVector)$ are invariant. Or alternatively, the dynamics depend only on the non-cyclic states: 
\begin{equation}
    \Dot{\stateVector} = \dynamicsFn_{\,\mathrm{ol}}(t,\stateVector_{nc},\inputVector)\,.
    \label{eq:noncyclic_states}
\end{equation}
For instance, in a holonomic ground robot with double-integrator dynamics, position is the cyclic state, whereas velocity would be the non-cyclic counterpart. 

\begin{figure}[t]
    \centering    
    \includegraphics[width=0.9\columnwidth]{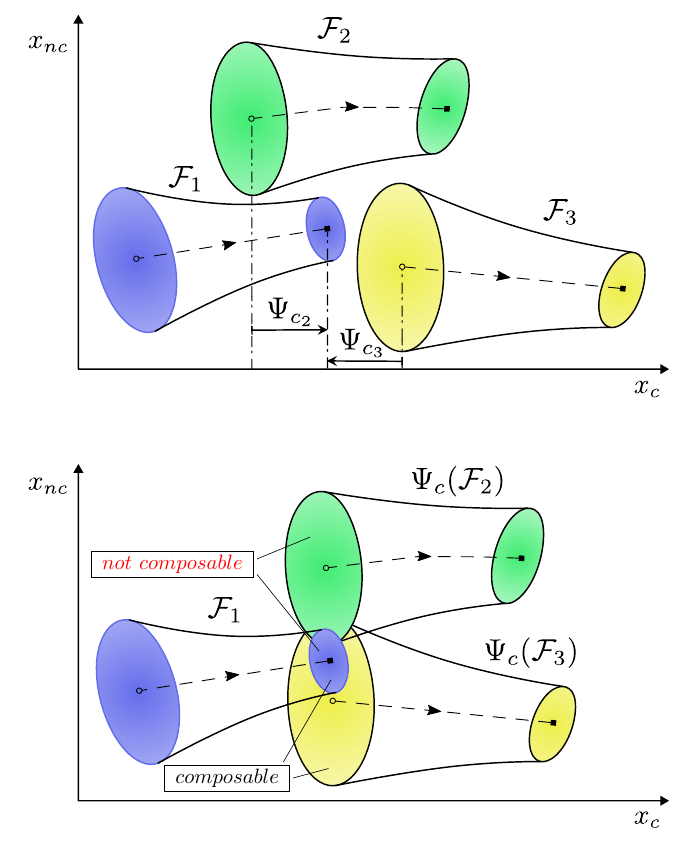}
    \caption{Composability of funnels from the library illustrating shifts, $\Psi_c(\cdot)$ along cyclic coordinates (invariant dynamics). \mbox{($\mathcal{F}_1$, $\mathcal{F}_3$)} is \textit{motion-plan composable}, whereas \mbox{($\mathcal{F}_1$, $\mathcal{F}_2$)} is not; i.e., outlet of $\mathcal{F}_1$ is completely contained within the inlet of $\mathcal{F}_3$ after an appropriate shift operation $\Psi_{c_3}$.} 
    \label{fig:composability_of_funnels}
\end{figure}

It is sufficient to verify whether the regions of invariance (funnel) projected onto a subspace formed by the non-cyclic state coordinates are sequentially composable \citep{Majumdar.Tedrake.WAFR13}. During runtime, one can shift the funnel along the cyclic coordinates so as to contain the outlet of the previous funnel, as illustrated in \figref{fig:composability_of_funnels}. Shift function $\Psi_c(\cdot)$ is a mapping from the space of funnels to itself that shifts (translates) the funnel along the cyclic coordinates while not transforming it about the \mbox{non-cyclic} coordinates. 

\begin{definition}
\label{def:motion_plan_composability}
\textbf{\textsc{motion-plan composability}} --- A funnel-pair ($\mathcal{F}_i$\:, $\mathcal{F}_j$) is said to be \textit{motion-plan composable} if
\begin{equation}
    \mathcal{P}^\mathcal{S}_{nc}(\levelSet_i(t_{f_i})) \subseteq \mathcal{P}^\mathcal{S}_{nc}(\levelSet_j(t_{0_j}))\,,
    \label{eq:runtime_composability}
\end{equation}
where $\mathcal{P}^\mathcal{S}_{nc}(\cdot)$ is the appropriate projection operator from the state space onto the subspace formed by non-cyclic coordinates. In addition to posing a less strict condition, the notion of motion-plan composability plays a significant role in designing the funnel library --- we can use a finite number of motion primitives to cover an infinite subspace of cyclic coordinates by shifting the trajectories appropriately. \secref{subsec:funnel_library_design} talks about projection operators and shift functions in detail for our specific case of funnels characterized by ellipsoidal level sets. 
\end{definition}

As an example, during online planning in a UAV, it suffices to check whether the linear and angular velocities and orientation at the start of a trajectory match with the current velocities and orientation. Funnels can be shifted along position (cyclic coordinates) to the current position of the UAV. \citet{Majumdar.Tedrake.IJRR17} discuss the various notions of composability in detail, providing methods to check the condition in \eqref{eq:runtime_composability} using SOS programming.

\subsection{Discrete graph search}
\label{subsec:discrete_graph_replanning}
An important theme throughout our work is the use of graphs to represent a roadmap of volumetric funnels in a way that respects their composability constraints \eqref{eq:runtime_composability}. 
To this effect, we present concepts from graph theory, and how we leverage the notions of discrete graph search to calculate the optimal sequencing of funnels to a goal region.
In the context of path planning, graphs serve a dual purpose: modeling the topology and traversability of the configuration space, and searching for a feasible or optimal path through it. 
A graph is defined by a set of vertices $V$ and edges $E$, formally denoted as \mbox{$\mathcal{G} = (V,E)$}, where \mbox{$E \subseteq \{(v,w) \mid v,w \in V, v \neq w \}$}.

Most search algorithms compute a connected acyclic subgraph (tree) within the graph such that each vertex has one, and only one parent. A path from given start to goal is readily found by backtracking parent pointers starting from the goal or start, respectively, depending on the search-direction. Discrete path planners like Dijkstra's algorithm or A$^\star$ find an optimal path with respect to a user-defined cost function.
Given an edge \mbox{$e = (v,w) \in E$}, the edge cost function $c(v,w)$ represents the cost to move from vertex $v$ to vertex $w$. The edge costs satisfy the property of a \textit{distance metric}: non-negativity, identity of indiscernibles, and triangle inequality.

\dStar Lite \citep{Koenig.Likachev.AAAI02} is a graph-based \textit{incremental search} method that reuses all valid current information to improve the solution path in the next iteration, resulting in faster replanning speeds than algorithms that replan from scratch.
It continually and efficiently repairs the shortest path-to-goal as edge costs change while robot traverses the solution path.
Our algorithm adapts this idea to similarly maintain a shortest-path tree of funnels rooted at the goal region.

For each node $v$, the algorithm maintains an estimate of \textit{cost-to-goal} value $g(v)$ defined as the sum of cost of all edges along the path from node $v$ to the goal, through the graph. In our work, the cost of a \textit{funnel-edge} is given by the length of the nominal trajectory within the funnel. 
Additionally, the algorithm computes an $lmc$ value (one-step lookahead minimum cost) for all nodes, defined as

\begin{equation}
    lmc(v) = \min_{v' \in N^+(v)} \{c(v,v') + g(v')\}\,,
    \label{eq:lmc_definition}
\end{equation}
where $N^+(v)$ is the set of out-neighbors of vertex $v$. For a directed edge \mbox{$e = (v,w) \in E$}, $w$ and $e$ are said to be the out-neighbor and out-edge of $v$, respectively. Similarly, $v$ and $e$ are referred to as the in-neighbor and in-edge of $w$, respectively. 
Based on the two cost values --- $g$ and $lmc$, we determine whether changes have occurred in the shortest path to the goal: $lmc$ is better informed because it gets updated based on changes in the out-neighbors' cost-to-goal. The key idea of \dStar Lite can be explained as follows.
\begin{enumerate}[noitemsep,topsep=5pt]
    \item $g(v) = lmc(v)$ $\implies$ $v$ is \textit{consistent} $\rightarrow$ no changes to shortest path from $v$ to goal
    \item $g(v) < lmc(v)$ $\implies$ $v$ is \textit{under-consistent} $\rightarrow$ cost of the path to goal has increased, and we have to repair the entire (reverse) subtree rooted at $v$
    \item $g(v) > lmc(v)$ $\implies$ $v$ is \textit{over-consistent} $\rightarrow$ a shorter path exists: update the parent and cost-to-goal of $v$, and propagate this cost-change to the in-neighbors of $v$
\end{enumerate}

In addition to incremental search, our algorithm uses heuristics to focus the reverse search to the robot location (start node).
\begin{definition}
\label{def:heuristic}
\textbf{\textsc{Heuristic value}}, $h: V \rightarrow \mathbb{R}^+$ is a non-negative estimate of the cost from start to a node satisfying
\begin{enumerate}[noitemsep,topsep=5pt]
    \item Non-negativity: $h(v) \geq 0$ $\,\forall$ $v \in V$; $h(v_{start}) = 0$
    \item Triangle inequality: $h(v) \leq h(v') + c(v,v')$ $\,\forall \, v,v' \in V$
    \item Admissibility: $h(v) \leq h^*(v)$ $\,\forall$ $v \in V$, where $h^*(v)$ is the optimal cost-from-start value
\end{enumerate}
\end{definition}

We do not repair all the nodes after every edge-cost change, instead only repair \textit{promising} nodes that have the `potential' to lie in the robot's shortest path to goal, determined using $g$, $lmc$ and $h$ values as in \eref{eq:priority_queue_key}. A minimum priority queue is utilized to maintain an order in which nodes need to be repaired. 
The inconsistent nodes, i.e., $v \in V$ such that \mbox{$g(v) \neq lmc(v)$} are pushed into the priority queue and sorted by ascending value of its key value: 
\begin{align}
    \begin{split}
      key(v) = [&\min\{g(v),lmc(v)\} + h_{\mathrm{start}}(v),\\ &\min\{g(v),lmc(v)\}] \,,
    \end{split}
\label{eq:priority_queue_key} 
\end{align}
where $h_{\mathrm{start}}(v)$ is an admissible heuristic for the estimate of cost to go from the start (robot-node) to node $v$. The key comparisons for priority queue-related operations are based on lexicographic order --- the second entry is considered only in case of a \mbox{tie-breaker} among the first entries.

In our work, graph vertices represent regions in state space: funnel inlets/outlets, and graph edges represent funnels `flowing' from inlets to outlets. We represent both, traversability and sequenceability, in the same directed graph. The aforementioned incremental search algorithm, \dStar Lite is used to calculate the shortest \textit{funnel-path} from robot configuration to a user-specified goal region, and recalculate it as the environment changes. This ensures there exists a safe, verified trajectory starting from the robot's current state in an {inlet-set} to an {outlet-set} that is contained within the goal region. 

\section{Problem Formulation}
\label{sec:problem_formulation}

\manuscriptRevisions{For a robot system with state $\stateVector \in \mathcal{S} \subseteq \mathbb{R}^n$, let the open-loop system dynamics be described by
\begin{equation}
     \dot{\stateVector} = \dynamicsFn(\stateVector,\inputVector),
     \label{eq:nonlinear_system_dynamics}
\end{equation}
where $\inputVector \in \mathbb{R}^m$ is the control input to the robot, $\mathcal{S}$ denotes the state space, and $\dynamicsFn$ is locally Lipschitz continuous.}

\begin{assumption}
For a compact set of initial states $\mathcal{X}_{init} \subseteq \mathcal{S}$ and desired states $\mathcal{X}_{des} \subseteq \mathcal{S}$, there exists a state-feedback control policy, \mbox{$\inputVector: [t_0,t_f] \times \mathcal{S} \rightarrow \mathcal{U}$,} which when input to the system \eqref{eq:nonlinear_system_dynamics} starting at $\stateVector(t_0) = \stateVector_0 \in \mathcal{X}_{init}$ ensures ${\stateVector(t_f) \in \mathcal{X}_{des}}$ for some finite \mbox{time $t_f \geq 0$}.
\end{assumption}

\manuscriptRevisions{We formally quantify the tracking or stabilizing performance of this given controller by computing outer-approximations of forward reachable invariant sets around the nominal trajectory.} 
Note that the assumed controller may not be able to handle (dynamic) obstacle spaces, and thus we require a motion planner along with this controller to safely navigate, avoiding collisions with obstacles.

\manuscriptRevisions{Let robot configuration $\configuration \in \config
\subseteq \mathbb{R}^{d}$ be the projection of the state onto the
configuration space $\config$, $\configuration = \mathcal{P}^{\mathcal{S}}_{\config}
(\stateVector)$, where $\mathcal{P}^A_B(\cdot)$ is the projection operator from space $A$ to a lower dimensional space $B$, and $d \in \mathbb{N}$ is the dimension of $\config$.} 
Consider the robot to operate in a workspace $\workSpace$ 
with a finite number of obstacles having locally Lipschitz-continuous boundaries occupying a subspace $\obstacleSpace \subset \workSpace$. Correspondingly, let $\config_{obs}$ be the open subset of configurations in which the robot is in-collision. Then $\config_{free} = \config \setminus \config_{obs}$ is a closed subset of \configSpace, in which the robot can safely operate without colliding with obstacles.

\begin{figure*}[t]
    \centering
    \includegraphics[width=0.9\textwidth]{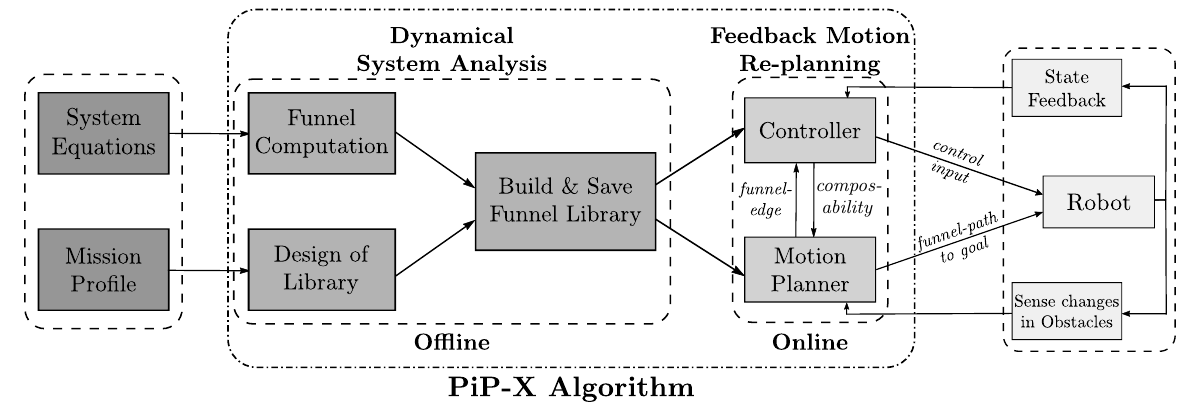}
    \caption{Overview of PiP-X. The algorithm consists of an offline stage of dynamical system analysis, and an online phase of sampling-based graph construction and incremental replanning in dynamic environments}
    \label{fig:algorithm_overview}
\end{figure*}

\begin{definition}
\label{def:funnel_edge}
\manuscriptRevisions{
\textbf{\textsc{Funnel-edge}} --- Given compact sets, ${\mathcal{X}_v \subseteq \config}$ and $\mathcal{X}_w \subseteq \config$ centered around configurations ${v \in \config}$ and $w \in \config$, respectively, and a finite time interval $[t_0, t_f]$, \textit{funnel-edge} $\phi(v,w) \subseteq \config$ is the projection of a funnel $\funnel$ satisfying \eqref{eq:Lyapunov_level_set}--\eqref{eq:funnel_equation_general}, such that $\mathcal{X}_v \subseteq \mathcal{P}^\mathcal{S}_\config(\levelSet(t_0))$ and  $\mathcal{P}^\mathcal{S}_\config(\levelSet(t_f)) \subseteq \mathcal{X}_w$.
} 

A funnel-edge is said to be \textbf{\textit{valid}}, if and only if $\mathcal{P}^\config_\workSpace(\phi(v,w)) \cap \obstacleSpace = \emptyset$; that is, it does not overlap with the obstacle set when projected down to the workspace. The cost of a funnel-edge is based on the length of the nominal trajectory within it, $\stateVector_{nom}(t)$ projected down to $\config$-space, $\Bar{\configuration}(t)$ 
\begin{equation}
     c_\phi(v,w) = \int_{t_0}^{t_f} ds(t)
\label{eq:funnel_edge_cost}
\end{equation}
where differential, $ds(t) = \norm{d\Bar{\configuration}(t)}_W$, $\Bar{\configuration}(t)$ satisfies \eqref{eq:nonlinear_system_dynamics}, and $\norm{\cdot}_W$ represents a weighted Euclidean norm, with appropriate weights based on the description of $\config$-space. 
\end{definition}


Note that since a \textit{valid} funnel-edge does not intersect with the obstacle set $\obstacleSpace$, the trajectory of robot's configuration
contained within the funnel-edge---due to set invariance---will not be in collision with obstacles. Thus, ${\configuration(t) \in \phi_{valid}(\cdot) \implies \configuration(t) \in \config_{free}}$ for \mbox{$t_0 \leq t \leq t_f$}.


\begin{definition}
\label{def:funnel_path}
\manuscriptRevisions{
\textbf{\textsc{Funnel-path}} --- For a configuration ${\configuration_1 \in \mathcal{X}_1 \subseteq \config_{free}}$ and a compact set $\mathcal{X}_n \subseteq \config_{free}$, funnel-path $\pi(\configuration_1,\mathcal{X}_n)$ is a finite sequence of \textit{valid} funnel-edges with inter motion-plan composability (Definition~\ref{def:motion_plan_composability}): $\pi(\configuration_1,\mathcal{X}_n) = \{\phi_1, \phi_2, \dots \phi_n\}$, such that $\configuration_1 \in \mathcal{X}_1 \subseteq \mathcal{P}^\mathcal{S}_\config(\levelSet_{\phi_1}(t_{0_1}))$ and $\mathcal{P}^\mathcal{S}_\config(\levelSet_{\phi_n}(t_{f_n})) \subseteq \mathcal{X}_n$. The cost of a funnel path is 
\begin{equation}
    c_\pi(\configuration_1,\mathcal{X}_n) := \sum_{i=1}^{n} c_{\phi_i} \,.
\label{eq:funnel_path_cost}
\end{equation}
}
\end{definition}

\begin{problem}
\manuscriptRevisions{ 
\textbf{Funnel-based feedback motion planning:} Given robot dynamics \eqref{eq:nonlinear_system_dynamics}, $\config_{free}$, and goal region ${\mathcal{X}_{goal} \subseteq \config_{free}}$, calculate the \textit{optimal funnel path} $\pi^*(\configuration_{robot},\mathcal{X}_{goal})$ for the robot at start configuration $\configuration_{robot} = \configuration_{start} \in \config_{free}$,
\begin{equation}
    \pi^*(\configuration_{robot},\mathcal{X}_{goal}) = \argmin_{\pi(\configuration_{robot},\mathcal{X}_{goal})} c_\pi(\configuration_{robot},\mathcal{X}_{goal})
\end{equation}
} 
\end{problem}

A dynamic environment has its obstacle space changing randomly with time and/or with robot configuration: \mbox{$\obstacleSpace(t) = \sigma(t,\configuration_{robot}(t))$}, described using a \textit{sensing} function \mbox{$\sigma: \{t\} \times \mathbb{R}^d \rightarrow \mathcal{O}$}. An environment can be modeled as static if $\sigma$ is known \textit{a priori} or can be deterministically computed. A trivial case of static environment is $\Delta\obstacleSpace(t) \equiv \emptyset$. We consider replanning in dynamic environments where $\Delta\obstacleSpace(t)$ is neither known \textit{a priori} nor possible to predict.

\begin{problem}
\manuscriptRevisions{
\textbf{Online replanning of funnel-paths:} Assuming that the robot has the ability to instantaneously sense changes in obstacle space $\Delta\obstacleSpace(t)$ using $\sigma(t,\configuration_{robot}(t))$, recursively solve Problem~1 to compute $\pi^*(\configuration_{robot}(t),\mathcal{X}_{goal})$ and move the robot until $\configuration_{robot}(t) \in \mathcal{X}_{goal}$.}
\end{problem} 

To solve both these above-mentioned problems, we propose PiP-X, a feedback motion planning/replanning algorithm that computes optimal funnel-paths and updates them \mbox{\textit{on-the-fly}}. 
The funnel-path is a sequence of maneuvers with formal guarantees of invariance associated with state-feedback control policies. The continuously updated motion plan with valid funnel-edges
ensures that the robot trajectory always lies within the funnel-path, avoids dynamic obstacle spaces, and ultimately reaches the user-specified goal region.

\section{Approach}
\label{sec:approach}
\manuscriptRevisions{This section details the various components of the approach: calculating forward reachable invariant sets and pre-computing a library of funnels, and the algorithmic aspects of our online feedback motion planner, \algName.}

\subsection{Outline}
\label{subsec:high_level_overview}

Our method (see \figref{fig:algorithm_overview}) has an offline stage of dynamical system analysis using Lyapunov theory, and an online phase of sampling-based motion replanning using discrete graph search.
Though not required by our replanning algorithm, we pre-construct a library of funnels to speedup online computation of optimal funnel-paths. 

Given a planning task, we design the funnel library considering various combinations of initial and final states, as described in \secref{subsec:funnel_library_design}. Design considerations include description of cyclic and non-cyclic coordinates of the state space for funnel composability, $\config$-space topology to ensure sampling coverage, and desired resolution of the \mbox{motion plans/replans}. 
%

\manuscriptRevisions{For given pairs of compact sets of possible initial states and desired final states, we pre-compute finite-time invariant funnels that are parametrized by ellipsoidal sublevel sets using Sum-of-Squares (SOS) programming (detailed in \secref{subsec:funnel_computation}).  
First, a nominal trajectory and associated feedforward inputs are calculated using trajectory optimization. Subsequently, a state feedback controller --- also referred to as ancillary controller in the literature --- is synthesized to stabilize the nominal trajectory. From the resulting closed-loop dynamics, we derive the state deviation dynamics about the nominal trajectory and approximate them with polynomial Taylor-series expansions. This polynomial approximation is required because SOS-based analysis can only handle polynomial dynamics and semi-algebraic sets (sets defined by polynomial equalities and inequalities).}

\begin{figure*}[t]
    \centering
    \includegraphics[trim=0.3cm 0.3cm 0.1cm 0cm, clip,width=0.9\textwidth]{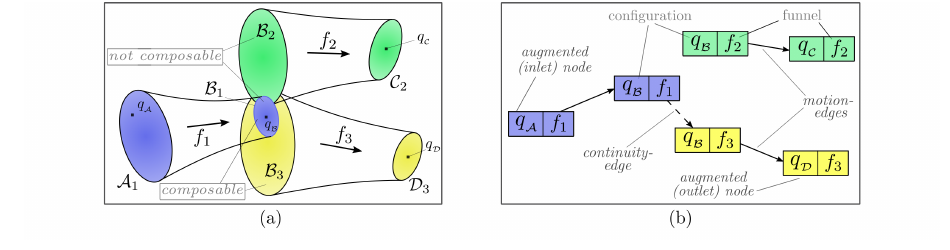}
    \includegraphics[trim=0.4cm 0.3cm 0cm 0cm, clip,width=0.95\textwidth]{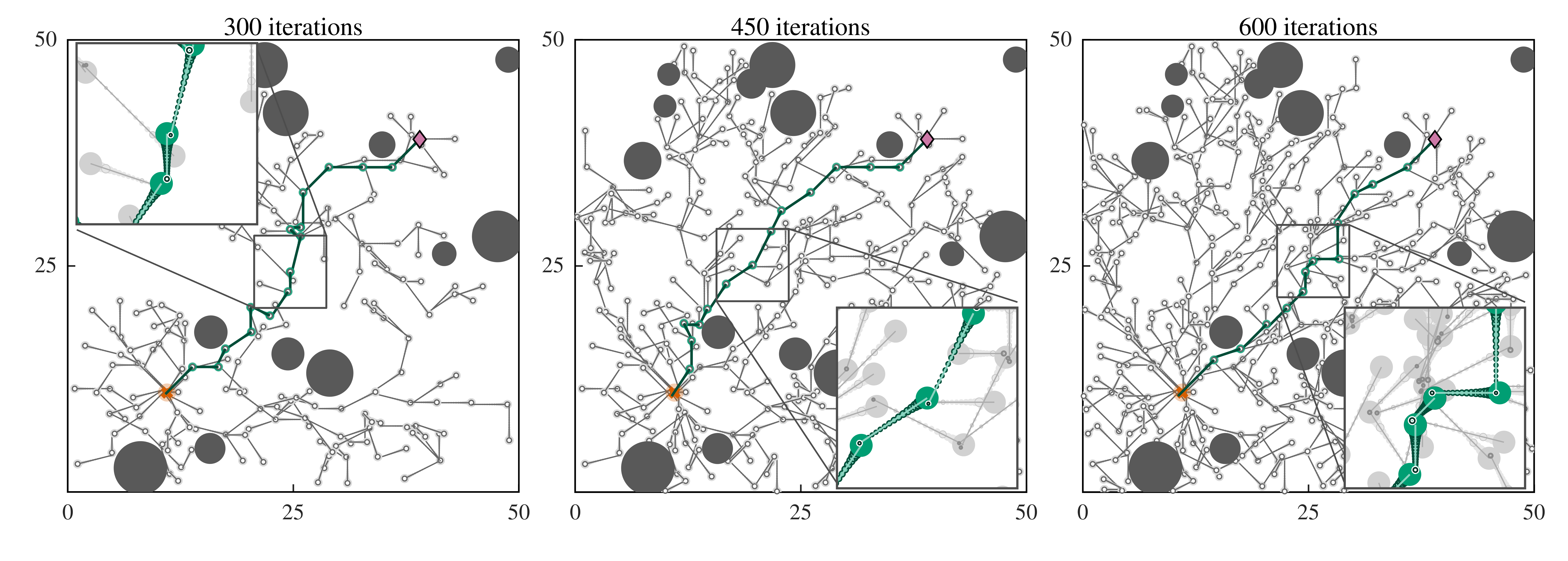}
    \caption{(a) Part of a roadmap of volumetric funnels. (b) Corresponding directed graph data structure representing the funnel roadmap. Motion-edges (solid arrows) representing traversability are finite cost, and \mbox{continuity-edges} (dashed arrows) are \mbox{\textit{zero cost}} that encode composability information --- whether or not trajectories ``flow'' into the subsequent funnel. \mbox{$\mathcal{A}_1$$-$$\mathcal{B}_1$$-$$\mathcal{B}_3$$-$$\mathcal{D}_3$} is a feasible funnel-path, whereas going from $\mathcal{A}_1$ to $\mathcal{C}_2$ is infeasible. \manuscriptRevisions{(Bottom) A sample funnel roadmap growth in a random forest environment after 300, 450, and 600 iterations (left to right). The minimum-cost tree of funnel-edges (light gray) rooted at the goal (orange cross) avoids the obstacles (dark gray). The solution funnel-path (green) from robot's start configuration (magenta diamond) to the goal shortens as iterations increase. Insets magnify the solution funnel-path --- notice that each funnel outlet lies within the inlet of the subsequent funnel.}} 
    \label{fig:graph_representation_of_funnel_network}
\end{figure*}

During the online phase, we iteratively build a network (or roadmap) of funnels using sampling-based techniques --- an RRG \citep{Arslan.Tsiotras.RRTSharp13} with \textit{volumetric} funnel-edges (Definition~\ref{def:funnel_edge}). We represent this funnel roadmap and inter-composability using a directed graph data structure (see \figref{fig:graph_representation_of_funnel_network} and \secref{subsec:augmented_graph}). Graph vertices represent inlet/outlet regions in state space and graph edges denote funnels. Additionally, the edge-set of the graph is \textit{augmented} to include the information of motion-plan composability (Definition~\ref{def:motion_plan_composability}) among funnel pairs. On this graph, we use incremental search (outlined in \secref{subsec:discrete_graph_replanning})
to keep updating the shortest-path subgraph rooted at goal --- translating to optimal funnel-paths (Definition~\ref{def:funnel_path}) from any configuration in an inlet-region (graph \!vertex) to the goal region. 

Continual repairs to the subgraph (tree) ensure that controllable motion plans are quickly recomputed in the event of changes in obstacle space $\Delta \obstacleSpace$, either due to robot sensing new obstacles or the obstacles being dynamic themselves. The solution funnel-path to goal region and the corresponding sequence of control inputs are input to the robot, with  obstacle sensor(s) closing the planning feedback loop. \secref{subsec:main_algorithm} describes our feedback motion planning/replanning algorithm in-depth.

It is worth mentioning that the funnels computed based on Lyapunov theory offer a sufficient but not a necessary condition for invariance (see \figref{fig:invariance_illustration}). Trajectories starting inside the funnel will remain in the funnel for the entire finite time-horizon. However, trajectories starting outside the funnel may or may not terminate within the defined terminal set. Nevertheless, this analysis provides formal guarantees about robustness to initial-state deviations within the inlet, pertinent in sampling-based motion planning/replanning of kinodynamic systems.

\subsection{Graph data structure representing the volumetric funnel roadmap}
\label{subsec:augmented_graph}

We represent the roadmap of volumetric funnels using a \mbox{directed graph}, augmented with the additional information of funnel-composability (see \figref{fig:graph_representation_of_funnel_network}). Such a graph data structure representation enables the use of incremental graph replanning methods to quickly rewire funnel-paths to the goal region. Our method essentially constructs `\textit{links}' between regions of state space with funnels having an implicit notion of time. Traversability of the robot system and sequenceability of trajectories is represented through \textit{motion-edges} and \textit{continuity-edges}, respectively, in the \textit{augmented} graph $\searchGraph$.
\manuscriptRevisions{The edge set of this graph $E = E_m \cup E_c$, where $E_m$ is the set of motion-edges and $E_c$ is the set of continuity-edges.} 
Vertices of the graph are tuples consisting of a configuration and the respective funnel-edge, \mbox{$v$ -- \compositeNode{q}{f}}. The graph \manuscriptRevisions{vertices} exhibit certain relations amongst the \mbox{vertex set} $V$, outlined as follows.

\begin{itemize}[noitemsep,topsep=5pt]
    \item \compositeNode{q_a}{f} \& \compositeNode{q_b}{f} --- Represents the case of two vertices sharing the funnel-edge $f$. By construction, a directed \textit{motion-edge} $e_m$ exists \manuscriptRevisions{between them}, having a cost as defined in \eref{eq:funnel_edge_cost}.
    \item \compositeNode{q}{f_1} \& \compositeNode{q}{f_2} --- Having the same first element (configuration) implies there will be a directed \mbox{`zero-cost'} \textit{continuity edge} $e_c$ between the two \manuscriptRevisions{vertices}, if and only if the funnel-pair \mbox{($f_1$, $f_2$)} is motion-plan composable (see Definition~\ref{def:motion_plan_composability}).
    \item \compositeNode{q_a}{f_1} \& \compositeNode{q_b}{f_2} --- These vertices do not have a common entry. In such cases, there will be \textit{no} edge between the two graph \manuscriptRevisions{vertices}. 
\end{itemize}


It is worth mentioning that continuity-edges (dashed arrows in \figref{fig:graph_representation_of_funnel_network}-b) are zero-cost, and have no bearing on the cost of the solution path to goal or the optimality guaranteed by the graph search algorithm. As illustrated in \figref{fig:graph_representation_of_funnel_network}-b, there are two types of graph-vertices: \textit{inlet-nodes} and \textit{outlet-nodes}, \mbox{$V = \{V_I,V_O\}$}. \manuscriptRevisions{By construction, all inlet-nodes have one, and only one solid (motion) \textit{out-edge} --- might have zero or more dashed (continuity) in-edges, such as \compositeNode{q_\mathcal{B}}{f_3}.} All outlet nodes have only one solid (motion) in-edge, and any number of dashed (continuity) out-edges, e.g. \compositeNode{q_\mathcal{B}}{f_1} and \compositeNode{q_\mathcal{C}}{f_2}. For any node, the set of in-edges consists of either \textit{only} \mbox{continuity-edges}, or \textit{one} \mbox{motion-edge}. The same is true for out-edge set of each node.

With these properties and observations, the authors would like to point out that the augmented graph is indeed \textit{bipartite} with (disjoint) sets of inlet-nodes and outlet-nodes. \mbox{Motion-edges} go from $V_I$ to $V_O$, and continuity-edges from $V_O$ to $V_I$. Hence, any path from a configuration to the goal region will have alternating (solid) motion-edges and (dashed) continuity-edges, similar to the one in \figref{fig:visual_abstract}-f. 


\subsection{Online motion replanning algorithm: \algName}
\label{subsec:main_algorithm}


A reverse-search graph is more effective in scenarios that require online replanning, such as a robot navigating through an unknown environment perceiving obstacles within a finite sensor horizon. It is efficient because it suffices to alter the motion plans locally near the robot location, saving us the cost of rewiring the bulk of the search tree. The `inconsistent' nodes are locally repaired in such a way that preserves the global optimality of the funnel-path cost defined in \eqref{eq:funnel_path_cost}.

We incrementally build a \textit{roadmap of funnels} and continually calculate the optimal \mbox{funnel-path} (Definition~\ref{def:funnel_path}) through this roadmap using the routine: \subroutine{plan()} (\algoref{algo:planning}), outlined on a high-level below. $\searchFunnel$ denotes the funnel roadmap, and the graph data structure representing it is denoted by $\searchGraph$.
\begin{enumerate}[noitemsep,topsep=5pt]
    \item Sample a configuration $q_{rand}$ \algolineref{algoline:sample} and extend an \mbox{$\epsilon$-distance} \algolineref{algoline:extend} from the nearest node in the existing funnel roadmap to determine a new configuration $q_{new}$.
    \item Determine the set of nearest neighbors \algolineref{algoline:nearest_neighbors} in the shrinking $r$-ball\footnote{Although the shrinking radius of the r-ball given by \citet{Karaman.Frazzoli.RRT*11} is found to have practical success historically, recent work by \citet{Solovey.etal.ICRA20} states that there is a logical gap in the optimality proof. They propose an amendment by increasing the r-ball to incorporate the additional dimension of time that dictates the samples’ ordering: \mbox{$r' = r_0(log|V|/|V|)^{1/(d+1)}$}. Our work uses the tighter bound of $1/d$ due to its empirical success and widespread adoption in literature. 
    The (correct) relaxed bound of $1/(d+1)$ can also be used, with not much change to the rest of our approach.}:
    $r = \min\{r_0(log|V|/|V|)^{1/d},\epsilon\}$,
    where $|V|$ is cardinality of the vertex set, $d$ is the dimensionality of $\config$, and $r_0$ is a user-specified parameter.
    \item \manuscriptRevisions{For each neighbor $n$ in the nearest neighbors' set, calculate a funnel or choose from the pre-computed funnel library, that steers 
    the robot from $n$ to $q_{new}$ as well as the return funnel from $q_{new}$ to $n$.} 
    \item Once we get the \textit{valid} funnel-edges $\phi$ \mbox{(Definition~\ref{def:funnel_edge})}, check for composability among the funnels. Represent the projections of inlets $\mathcal{X}_i$ and outlets $\mathcal{X}_o$ as vertices, $\phi$ as a \textit{motion-edge}, and zero-cost \textit{continuity-edges} indicating composability. Hence, the \mbox{search graph} is iteratively constructed \algolineref{algoline:constructGraph}. 
    \item An incremental search \algolineref{algoline:computeInitialPath}
    on the constructed sampling-based graph keeps updating the shortest-path tree of funnels rooted at the goal region. 
\end{enumerate}

\begin{algorithm}
 \caption{$(\searchFunnel, \searchGraph) \gets \subroutine{plan}()$}
  \label{algo:planning}
 \begin{algorithmic}[1]
    \State $q_{rand} \gets \subroutine{sampleFree}()$ \label{algoline:sample} 
    \State $q_{new} \gets \subroutine{extend}(\searchGraph,q_{rand}, \epsilon$) \Comment{geodesic-distance} \label{algoline:extend}
    
    \State $r \gets \subroutine{rBall}()$
    \State $\mathcal{N} \gets \subroutine{findNearestNeighbors}(q_{new},r,\searchGraph)$ \label{algoline:nearest_neighbors}
    \State $(\searchFunnel, \searchGraph) \gets \subroutine{constructSearchGraph}(q_{new},\mathcal{N})$ \label{algoline:constructGraph}
    
    \State $\subroutine{computeShortestPathTree}()$ \label{algoline:computeInitialPath}
    \State \textbf{return} $(\searchFunnel, \searchGraph)$
 \end{algorithmic} 
\end{algorithm}

After each update in line \ref{algoline:computeInitialPath}, all the \textit{promising} nodes in the graph know their best parent 
that would minimize their one-step lookahead cost ($lmc$), 
enabling the planner to backtrack the solution-path using parent pointers. The search is focused towards the robot location using an admissible heuristic $h$ (Definition~\ref{def:heuristic}), thereby enabling quick rewiring of the optimal path whenever the heuristic provides useful information.

\algoref{algo:main_algorithm} outlines the sketch of our feedback motion planner, PiP-X.
The offline phase (lines \ref{algoline:offline}$-$\ref{algoline:end_offline}) of the algorithm,
continues until the start configuration lies within one of the funnel-inlets and the funnel roadmap is dense enough to have covered a sufficient volume of the \mbox{\configSpace}. A solution funnel path exists if the robot configuration lies within one of the inlet-nodes and has a \textit{finite} cost-to-goal value. Consequently, we \manuscriptRevisions{obtain} a sequence of closed-loop control policies to transition from one region of state space to another, ultimately terminating at the goal region. The entire trajectory is guaranteed to lie within the solution funnel branch by virtue of set invariance, \manuscriptRevisions{provided the considered equations of motion of the system closely resembles the actual system dynamics.}

\begin{algorithm}
 \caption{\algName}
  \label{algo:main_algorithm}
 \begin{algorithmic}[1]
    \Require $ \! q_{start}$, $ \! \mathcal{X}_{goal}$, $\config_{free}$,  $\obstacleSpace$, $\funnelLibrary$ \Comment{Start, Goal region, Free- \tab[2.6cm] space, obstacle-space, Funnel library}
    \Ensure $\searchFunnel, \searchGraph$  \Comment{Funnel roadmap, Graph representation}\smallskip
    \\ \textbf{\textit{Parameters}}: $\epsilon$, $r_0$, $T_P$, $T_I$ \label{algoline:initialise} \Comment{extend distance, $r$-ball, \tab[2.8cm] pre-planning time, idleness timeout}
    \\ \textbf{\textit{Initialisation}}: $t \gets 0$, $startFound \gets 0$ \\ \tab[2cm] $\searchGraph$.\subroutine{add}($\mathcal{X}_{goal}$), $\searchFunnel$ $\gets$ $\emptyset$, $\mathcal{T}_k$ $\gets$ $\emptyset$, $\mathcal{Q}$ $\gets$ $\emptyset$ 
     \label{algoline:end_initialise}
    \vspace{1mm}
    \While{$t < T_P \; \mathbf{or} \; \neg startFound$} \label{algoline:offline}
        \State $(\searchFunnel, \searchGraph) \gets \subroutine{plan}()$
        \If{$\subroutine{inFunnel}(q_{start},\searchFunnel)$} \label{algoline:inFunnel_check} 
            \State $startFound \gets 1$ \Comment{end of \textbf{Offline} phase}
        \EndIf \label{algoline:end_offline}
    \EndWhile 
    \State $j \gets 0$, $q_{robot} \gets q_{start}$, $q_{prev} \gets q_{start}$ %
    \vspace{1mm}
    \While{$j < T_I \: \mathbf{and} \: q_{robot} \notin \mathcal{X}_{goal}$} \label{algoline:online_phase_start} \Comment{\textbf{Online} phase}
        
    \State \textbf{at} \textit{sensingFrequency} \textbf{do} \label{algoline:sensing_start} \Comment{sense obstacle-changes}
            \State \tab[0.4cm] $\Delta \obstacleSpace \gets \subroutine{senseObstacles}()$
            \State \tab[0.4cm] \subroutine{modifyEdgeCosts($\Delta \obstacleSpace$)}
    \State \textbf{end} \label{algoline:sensing_end} \vspace{1mm}
        
        \State $(\searchFunnel, \searchGraph) \gets \subroutine{plan}()$ \Comment{\textit{Repairing} the motion-plan} \label{algoline:replanning}
        \vspace{1mm}
        \State \textbf{at} \textit{robotMotionFrequency} \textbf{do} \Comment{Robot movement} \label{algoline:motion_start}
        \Indent \vspace{-1mm}
            \State $q_{robot} \gets \subroutine{robotMove}(q_{robot},q_{goal})$ \label{algoline:robot_move}
            \If{$g(q_{robot}) \neq \infty$} \Comment{a \textit{funnel-path} exists}
                \State \hspace{-2.5mm} $k_m \! \gets \! k_m \! + \subroutine{computeHeuristic}(q_{prev},q_{robot})$\label{algoline:km_update}
            \State \hspace{-2.5mm} $q_{prev} \gets q_{robot}$; $j \gets 0$ \Comment{reset \textit{idleness} count}
             \Else 
             \State \hspace{-2.5mm} $q_{robot} \gets q_{prev}$ \Comment{stay at current location}
             \State \hspace{-2.5mm} $j \gets j+1$ \Comment{update \textit{idleness} count} 
            \EndIf
        \EndIndent \vspace{-1mm}
        \State \textbf{end} \label{algoline:motion_end}
        \vspace{1mm}
        
        \If{$q_{robot} \in \mathcal{X}_{goal}$}
            \State \textbf{return} $\texttt{SUCCESS}$ \label{algoline:online_phase_end} \Comment{Algorithm success}
        \EndIf
    \EndWhile
    
    \State \textbf{return} $\texttt{NULL}$ \Comment{Algorithm failure}
    
 \end{algorithmic}
\end{algorithm}

The various routines of PiP-X (\algoref{algo:main_algorithm}) providing low-level implementation details are explained as follows. We first specify the algorithm parameters and inputs, and initialise the required data structures: search graph $\mathcal{G}$, funnel roadmap $\searchFunnel$, kdTree $\mathcal{T}_k$, priority queue $\mathcal{Q}$ (lines \ref{algoline:initialise}$-$\ref{algoline:end_initialise}). The planning parameters are minimum path-resolution $\epsilon$, shrinking $r$-ball parameters $r_0$ and $d$, pre-planning time $T_P$, and idleness limit $T_I$. The inputs to the algorithm are start configuration $q_{start}$, goal region $\mathcal{X}_{goal}$, the pre-computed funnel library $\funnelLibrary$, and the initial environment --- characterized through $\config_{free}$ and list of obstacles known \textit{a priori}, $\obstacleSpace$. The obstacle space will be updated when any changes $\Delta \obstacleSpace(t)$ are discovered on-the-fly. 

\subsubsection{\textbf{Sampling configurations:}}
\label{subsec:sampling}
\subroutine{sampleFree}() --- The configurations $q_{rand}$ are independently and identically (i.i.d.) drawn from the free-space, $\config_{free}$ at random. When the robot starts moving and senses obstacles, the sampling is directed towards the sensed region where changes are certain to have occurred. This helps to rewire the parent edges near the robot, ensuring the robot has a choice of safe alternate plans around the new-found obstacles. However, configurations are continued to be drawn uniformly random from $\config_{free}$ at regular frequency even after the robot starts moving --- to improve coverage in case a replan is eventually required.

\subsubsection{\textbf{Exploration:}}
The $\config$-space is explored using the \subroutine{extend}($\searchGraph$, $q_{rand}$, $\epsilon$) routine. It determines the nearest configuration in the existing search graph, based on geodesic distance, and aims to extend to $q_{rand}$ by at most an $\epsilon$-distance to obtain the new configuration, $q_{new}$. If this configuration is already in the funnel roadmap $\searchFunnel$, we discard it and continue with the next sampling, because we are guaranteed to find a set of maneuvers which would drive the robot-system from this configuration to the goal region. 

\subroutine{findNearestNeighbors}($q_{new}$, $r$, $\searchGraph$) determines the neighbors within a $r$-ball around the new configuration, $q_{new}$. It is implemented through a k-d tree, $\mathcal{T}_k$ built using configurations. The radius of the ball decreases at a shrinking rate derived using percolation theory \citep{Penrose.RRG.2003}.

\begin{algorithm}
 \caption{$\funnel \gets \subroutine{steer}(q_1,q_2)$}
 \begin{algorithmic}[1]
    \State $\funnel' \gets \subroutine{findFunnel}(q_1,q_2,\funnelLibrary)$
    \State $\funnel \gets \subroutine{shiftFunnel}(q_2,\funnel')$ \Comment{shifts funnel} \vspace{0.5mm}
    \If{$\! q_1 \! \notin \! \funnel.ellipsoid(\subroutine{start}) \mathbf{or} \neg \subroutine{collisionFree}(\funnel\!, \obstacleSpace)$} \label{algoline:funnel_collision_check}
        \vspace{-4mm} \State \textbf{return} $\emptyset$
    \EndIf
    \State \textbf{return} $\funnel$ 
 \end{algorithmic} 
 \label{algo:steering}
\end{algorithm}

\subsubsection{\textbf{Steering (\algoref{algo:steering}):}}
\label{subsec:steering}
From the funnel library $\funnelLibrary$, \subroutine{findFunnel}() determines the appropriate funnel that closely drives the system from configuration $q_1$ to $q_2$. We use \subroutine{shiftFunnel}() subroutine to shift the funnel along the cyclic coordinates and time using appropriate shift-operators, $\Psi_c(\cdot)$ and $\Psi_t(\cdot)$, respectively.

The funnel is projected down to the workspace for checking any overlaps with the obstacle set $\obstacleSpace$. If the funnel is \textit{in-collision} 
or the target configuration does not lie in the inlet of the funnel projected down to $\config$ \algolineref{algoline:funnel_collision_check}, the subroutine \subroutine{steer}() returns a null set. Otherwise, we return the funnel $\funnel$ along with its cost: length of the nominal trajectory within the funnel, computed according to \eqref{eq:funnel_edge_cost}.

\begin{algorithm}
 \caption{$(\searchFunnel, \searchGraph) \gets \subroutine{constructSearchGraph}(q_{new}, \mathcal{N}$)}
   \label{algo:constructRRG}
 \begin{algorithmic}[1]
    \ForAll{$n \in \mathcal{N}$}
        
        \State  $\funnel^-_n \gets \subroutine{steer}(q_{new},n)$ \Comment{funnels \textit{out} of $q_{new}$} \label{algoline:graph_steer_1}
        \State  $\funnel^+_n \gets \subroutine{steer}(n,q_{new})$ \Comment{funnels \textit{into} $q_{new}$} \label{algoline:graph_steer_2}
        \vspace{0.5mm}
        \If {$\funnel^-_n \neq \emptyset$}
            \State $\{\mathcal{X}_i,\mathcal{X}_o\} \! \gets \! \subroutine{getNode}(\funnel^-_n)$ \Comment{\textit{inlet-outlet nodes}} \label{algoline:composite_node_1}
            
            \ForAll{$\funnel_o \in outFunnels(n) \cup \{\funnel^+_n\}$} \label{algoline:outFunnel_composability_start}
            \If{$\subroutine{composable}(\funnel^-_n,\funnel_o)$}
                \State $\mathcal{N}_i \gets inletNode(\funnel_o)$ 
                \State $E_c \gets E_c \cup {(\mathcal{X}_o,\mathcal{N}_i)}$ \Comment{\textit{continuity-edge}} \label{algoline:add_continuity_edges_1}
                \EndIf
            \EndFor \label{algoline:outFunnel_composability_end}
            
            \State $V \gets V \cup \{\mathcal{X}_i,\mathcal{X}_o\}$; $E_m \gets E_m \cup (\mathcal{X}_i,\mathcal{X}_o)$ \label{algoline:add_vertices_and_motion_edges_1}
            \State $\subroutine{updateVertex}(\mathcal{X}_o)$ \label{algoline:propagation}
        \EndIf
        \vspace{0.5mm}
        \If {$\funnel^+_n \neq \emptyset$}
            \State $\{\mathcal{X}_i,\mathcal{X}_o\} \! \gets \! \subroutine{getNode}(\funnel^+_n)$ \Comment{\textit{inlet-outlet nodes}} \label{algoline:composite_node_2}
            
            \ForAll{$\funnel_i \in inFunnels(n) \cup \{\funnel^-_n\}$} \label{algoline:inFunnel_composability_start}
            \If{$\subroutine{composable}(\funnel_i,\funnel^+_n)$}
                \State $\mathcal{N}_o \gets outletNode(\funnel_i)$ 
                \State $E_c \gets E_c \cup {(\mathcal{N}_o,\mathcal{X}_i)}$ \Comment{\textit{continuity-edge}} \label{algoline:add_continuity_edges_2}
                \EndIf
            \EndFor \label{algoline:inFunnel_composability_end}
            
            \State $V \gets V \cup \{\mathcal{X}_i,\mathcal{X}_o\}$; $E_m \gets E_m \cup (\mathcal{X}_i,\mathcal{X}_o)$ \label{algoline:add_vertices_and_motion_edges_2}
        \EndIf
        \State $\searchFunnel \gets \searchFunnel \cup \{\funnel^-_n, \funnel^+_n\}$ \Comment{adding to funnel-edges set} \label{algoline:update_funnel_set}
    \EndFor
    
    \ForAll{$\funnel_i \in inFunnels(q_{new})$} \label{algoline:existing_funnels_composability_start}
        \ForAll{$\funnel_o \in outFunnels(q_{new})$}
            \If{$\subroutine{composable}(\funnel_i,\funnel_o)$}
                \State $\mathcal{X}_o \gets outletNode(\funnel_i)$ 
                \State $\mathcal{X}_i \gets inletNode(\funnel_o)$ 
                \State $E_c \gets E_c \cup {(\mathcal{X}_o,\mathcal{X}_i)}$ \Comment{\textit{continuity-edge}} \label{algoline:add_continuity_edges_3}
            \EndIf
        \EndFor
    \EndFor \label{algoline:existing_funnels_composability_end}
    \State \textbf{return} $\searchFunnel$, $\searchGraph = (V, E_m \cup E_c)$ 
  \end{algorithmic}
\end{algorithm}

\subsubsection{\manuscriptRevisions{\textbf{Constructing the funnel roadmap and its associated graph representation (\algoref{algo:constructRRG}):}}}
\label{subsec:constructRRG}
We attempt to construct funnels between the new configuration $q_{new}$ and all of the neighbor nodes $n$ in the neighbor-set $\mathcal{N}$ \algomultilineref{algoline:graph_steer_1}{algoline:graph_steer_2}. Valid (not \textit{in-collision}) funnels flowing into a $\delta_o$-ball around $q_{new}$ are referred to as its $inFunnels$, $\funnel^-_q \equiv \funnel^+_n$ and funnels flowing out of a $\delta_i$-ball around $q_{new}$ as its $outFunnels$, $\funnel^+_q \equiv \funnel^-_n$, $\forall$ $n \in \mathcal{N}$. 

\subroutine{getNode}($\funnel$) in lines \ref{algoline:composite_node_1} and \ref{algoline:composite_node_2} determines the node sets: $\mathcal{X}_i$ and $\mathcal{X}_o$, corresponding to the inlet and outlet of the funnel $\funnel$, projected down to \configSpace. These nodes are added to the graph vertex set $V$ and the directed edge ($\mathcal{X}_i$, $\mathcal{X}_o$) is added to the set of \textit{motion-edges}, $E_m$ (lines \ref{algoline:add_vertices_and_motion_edges_1} and \ref{algoline:add_vertices_and_motion_edges_2}). The newly constructed funnels are added to the funnel roadmap $\searchFunnel$ \algolineref{algoline:update_funnel_set}. 

All the pairs of $inFunnels$ and $outFunnels$ at $q_{new}$ are checked for \manuscriptRevisions{composability} (lines \ref{algoline:outFunnel_composability_start}$-$\ref{algoline:outFunnel_composability_end} and lines \ref{algoline:inFunnel_composability_start}$-$\ref{algoline:inFunnel_composability_end}) using \subroutine{composable}() (\algoref{algo:composability_check}). If composable, a \mbox{zero-cost} directed edge from outlet node to inlet node is added to the set of \textit{continuity-edges} $E_c$ (lines \ref{algoline:add_continuity_edges_1} and \ref{algoline:add_continuity_edges_2}). Additionally, the existing $inFunnels$ and $outFunnels$ \manuscriptRevisions{at each neighbor node $n \in \mathcal{N}$} are checked for composability with the newly constructed funnels to/from $n$ \algomultilineref{algoline:existing_funnels_composability_start}{algoline:existing_funnels_composability_end}. If composable, continuity-edges between outlet-nodes and inlet-nodes at $n$ are also added to $E_c$ \algolineref{algoline:add_continuity_edges_3}. 

Invoking \subroutine{updateVertex}() (\algoref{algo:update_vertex}) in line \ref{algoline:propagation} ensures propagation of cost changes and possible rewiring of the shortest-path subgraph (tree) due to the new sample. The cost-to-goal value of all the new nodes, $g(v)$ is initialised to be infinite by default. By the virtue of all new nodes being inconsistent (specifically overconsistent), they are pushed into the priority queue $\priorityQ$ with key computed \manuscriptRevisions{according to} \eref{eq:priority_queue_key}, and will be repaired if they have the \manuscriptRevisions{possibility} to lie in the solution path to goal.

\begin{algorithm}
 \caption{\subroutine{composable}($\funnel_1,\funnel_2$)}
 \begin{algorithmic}[1]
    \State $\ellipsoid_i \gets \funnel_2(\subroutine{start}).ellipsoid$ \Comment{inlet of $\funnel_2$}
    \State $\ellipsoid_o \gets \funnel_1(\subroutine{end}).ellipsoid$  \Comment{outlet of $\funnel_1$}
    \If{$\ellipsoid_i$ $\supseteq$ $\ellipsoid_o$} \Comment{inlet completely contains outlet} \label{algoline:ellipsoid_in_ellipsoid_check}
        \State \textbf{return} \subroutine{TRUE}
    \EndIf
    \State \textbf{return} \subroutine{FALSE}   
  \end{algorithmic} 
  \label{algo:composability_check}
\end{algorithm}

\subsubsection{\textbf{Funnel-related subroutines:}}
\label{subsec:funnel_related_subroutines}
The replanning algorithm makes use of minor subroutines specific to funnels. \subroutine{inFunnel}($q$, $\searchFunnel$) returns a boolean value, based on whether the configuration $q$ lies in any of the inlets of the funnel-edges in funnel roadmap $\searchFunnel$. This is useful while checking whether a path exists from start to goal region (\algoref{algo:main_algorithm}, line \ref{algoline:inFunnel_check}) and during sampling too. The check is performed based on \eref{eq:ellipsoid_interior}, with ellipsoidal inlet regions of funnels projected down to $\config$-space. For $\mathbf{M} \in S_{++}^d$, set of $d \times d$ symmetric positive definite matrices, and $\configuration_c \in \config$, \eqref{eq:ellipsoid_interior} represents the interior of an ellipsoid centered at $\configuration_c$,
\begin{equation}
    (\configuration-\configuration_c)^\top \mathbf{M} (\configuration-\configuration_c) < 1.
    \label{eq:ellipsoid_interior}
\end{equation}

\subroutine{composable}() (\algoref{algo:composability_check}) checks whether a pair of funnels is motion-plan composable as defined in Defintion \ref{def:motion_plan_composability}. The \mbox{ellipsoid-in-ellipsoid} check in line \ref{algoline:ellipsoid_in_ellipsoid_check} is by approximating the outlet-ellipsoid into a convex hull by sampling points on the boundary of the ellipsoid, $\partial\ellipsoidalSet_o$. The extreme-points are chosen based on singular value decomposition of the ellipsoid matrix $M_o$, and checked whether it lies in the interior of $\ellipsoidalSet_i$ using \eref{eq:ellipsoid_interior}. 

\begin{algorithm}
 \caption{\subroutine{computeShortestPathTree}()}
   \label{algo:computeShortestPath}
 \begin{algorithmic}[1]
    \State $k_{start} \gets \subroutine{computeKey}(q_{start})$
    \While{$ \priorityQ.\subroutine{topKey}() \! < \! k_{start} \! \lor lmc(q_{start}) \! \neq \! g(q_{start}) \! $}\label{algoline:compute_shortest_path_while_loop}
    \State $v \gets \priorityQ.\subroutine{pop}()$; \hspace{1mm} $k_{old} \gets key(v)$ \label{algoline:repair_nodes_begin}
        \State $k_{new} \gets \subroutine{computeKey}(v)$
        \vspace{0.5mm} \If{$k_{new} > k_{old}$} \label{algoline:key_comparison} \Comment{check \& update key}
            \State $\priorityQ.\subroutine{push}(v,k_{new})$ 
        \vspace{0.5mm} \ElsIf{$g(v) > lmc(v)$} \Comment{\textit{over-consistent}}
            \State $g(v) \gets lmc(v)$
            \State \textbf{for all} {$u \in Pred(v)$} \textbf{do} \subroutine{updateVertex}($u$)
        \Else \Comment{\textit{under-consistent}}
            \State $g(v) \gets \infty$
            \State \subroutine{updateVertex}($v$)
            \State \textbf{for all} {$u \in Pred(v)$} \textbf{do} \subroutine{updateVertex}($u$)
        \EndIf \label{algoline:repair_nodes_end}
    \EndWhile
  \end{algorithmic}
\end{algorithm}

\subsubsection{\textbf{Computing the shortest-path subgraph (tree) (\algoref{algo:computeShortestPath}):}}
\label{subsec:computeShortestPath}

\manuscriptRevisions{Using the constructed} graph, a tree rooted at the goal with minimum cost-to-goal is calculated using \manuscriptRevisions{graph search} techniques outlined in \secref{subsec:discrete_graph_replanning}. Invoking \subroutine{computeShortestPathTree}() ensures that the robot node (start) becomes consistent, and also all the nodes with key value lower than that of the start node \algolineref{algoline:compute_shortest_path_while_loop}. So in effect, the shortest path to goal from each \textit{promising} node in the search graph---based on cost-to-goal and heuristic values---is continually updated. 

Inconsistent nodes are popped out of the priority queue $\priorityQ$ and repaired \algomultilineref{algoline:repair_nodes_begin}{algoline:repair_nodes_end}, i.e., made consistent until the robot or start node becomes consistent or the queue becomes empty (usually encountered during the offline phase). The key comparisons in lines \ref{algoline:compute_shortest_path_while_loop} and \ref{algoline:key_comparison} are based on lexicographic comparison: the second entry becomes relevant only during tie-breaker among first entries \citep{Koenig.Likachev.AAAI02}. 



\begin{algorithm}
 \caption{\subroutine{updateVertex}($v$)}
 \begin{algorithmic}[1]
    \State $lmc(v) \gets \subroutine{computeLMC}(v)$ \label{algoline:computeLMC}
    \State $parent(v) \gets \subroutine{findParent}(v)$ \label{algoline:find_parent}
    \If{$v \in \priorityQ$} \label{algoline:remove_from_queue_begin}
    \State $\priorityQ.\subroutine{remove}(v)$ 
    \EndIf \label{algoline:remove_from_queue_end}
    \If{$g(v) \neq lmc(v)$} \Comment{inconsistent} \label{algoline:push_to_queue_begin}
    \State $key(v) \gets \subroutine{computeKey}(v)$
    \State $\priorityQ.\subroutine{push}(v,key(v))$
    \EndIf \label{algoline:push_to_queue_end}
  \end{algorithmic} 
  \label{algo:update_vertex}
\end{algorithm}

\subroutine{updateVertex}($v$) (\algoref{algo:update_vertex}) computes $lmc$ of vertex $v$ \algolineref{algoline:computeLMC} based on \eref{eq:lmc_definition}. The node $v$ is removed from the priority queue \algomultilineref{algoline:remove_from_queue_begin}{algoline:remove_from_queue_end} and added to the priority queue with the updated key value only if it is inconsistent \algomultilineref{algoline:push_to_queue_begin}{algoline:push_to_queue_end}. The priority key value given by \subroutine{computeKey}() is computed using \eref{eq:priority_queue_key}. 
$h_{\mathrm{start}}(v)$ is an admissible heuristic value: taken to be the Euclidean distance from $v$ to $q_{start}$, calculated by the subroutine \subroutine{computeHeuristic}($v$).
\subroutine{findParent}($v$) \algolineref{algoline:find_parent} determines the best parent of the node $v$ by analyzing its outNeighbors $N^+(v)$,
\begin{equation}
    parent(v) \leftarrow \argmin_{v' \in N^+(v)} \{c(v,v') + g(v')\}.
    \label{eq:determine_parent_node}
\end{equation}

The priority queue is implemented using a binary heap. The queue operations are briefly described as follows: $\priorityQ.\subroutine{push}(v,key)$ inserts the element $v$ into the queue at the appropriate place based on key value. $\priorityQ.\subroutine{pop}()$ removes the top element of the queue and returns it. $\priorityQ.\subroutine{remove}(v)$ removes the entry $v$ and rebalances the heap. Lastly, $\priorityQ.\subroutine{topKey}()$ returns the key value of the top-most element in the queue.

\subsubsection{\textbf{Robot motion:}}
\label{subsec:robot_motion}
The various modules of the online phase \algomultilineref{algoline:online_phase_start}{algoline:online_phase_end} in \algoref{algo:main_algorithm} --- sensing \algomultilineref{algoline:sensing_start}{algoline:sensing_end}, planning \algolineref{algoline:replanning} and robot motion \algomultilineref{algoline:motion_start}{algoline:motion_end} have different operating frequencies. 
\subroutine{robotMove}($q_1$, $q_2$) in line \ref{algoline:robot_move} determines, and applies the corresponding control policy to move from $q_{1}$ to $q_{2}$. The changes to the obstacle set $\Delta \obstacleSpace$ are determined using sensors on the robot, and the cost of affected edges are updated using \subroutine{modifyEdgeCosts}($\Delta \obstacleSpace$) (\algoref{algo:modify_edge_costs}). The `head' of the modified edges, i.e., $v$ in an edge $e = (v,w)$ are checked for inconsistencies and added to the priority queue if inconsistent using \subroutine{updateVertex}() (in lines \ref{algoline:update_vertex_1} and \ref{algoline:update_vertex_2}).

\begin{algorithm}
 \caption{\subroutine{modifyEdgeCosts}($\Delta \obstacleSpace$)}
 \begin{algorithmic}[1]
    \ForAll{$e = (v,w) \in E_m$} \Comment{\textit{\textbf{motion-edges}} set}
        \If{$\neg \subroutine{collisionFree}(e,\Delta \obstacleSpace$)}
            \State $c(v,w) \gets \infty$
            \State \subroutine{updateVertex}($v$) \label{algoline:update_vertex_1}
        \Else \Comment{if edges become free}
            \State $c(v,w) \gets c_{prev}$
            \State \subroutine{updateVertex}($v$) \label{algoline:update_vertex_2}
        \EndIf
    \EndFor
  \end{algorithmic} 
  \label{algo:modify_edge_costs}
\end{algorithm}




\subsubsection{\textbf{Dynamic collision avoidance:}}
\label{subsec:collision_checking}

Rather than solving constrained optimization problems for collision checking, we exploit the geometry of ellipsoid-parametrized funnels and the obstacles to detect collisions through set-containment tests. At collision-check time $t$, a funnel $\funnel$ is said to be \mbox{\textit{in-collision}} if $\mathcal{P}^\mathcal{S}_\workSpace(\funnel) \cap \obstacleSpace(t) \neq \emptyset$, where $\mathcal{P}^\mathcal{S}_\workSpace(\funnel)$ is the projection of the funnel onto the workspace $\workSpace$.

\manuscriptRevisions{The subroutine \mbox{\subroutine{collisionFree}($\funnel$, $\obstacleSpace$)} proceeds in two passes. First, a bounding sphere enclosing the entire projected funnel is tested against each obstacle; if it is disjoint from $\obstacleSpace$, the funnel is certified collision-free and no further checks are required. When the bounding volume check fails, that is, the bounding sphere overlaps with an obstacle, we perform a finer check: testing individual projected level-sets $\mathcal{P}^\mathcal{S}_\workSpace(\levelSet(t_k))$ at discrete time instances $t_k$ against that obstacle. The level-sets are checked in the order given by a Van der Corput sequence \citep{LavalleBook} rather than sequentially in $k$: this low-discrepancy (quasirandom) ordering spreads the tests along the time-horizon of the funnel, so that an overlap anywhere along the funnel is detected after examining only a few cross-sections, at which point the routine terminates.}

\manuscriptRevisions{Due to the considered geometric properties, each finer check during runtime reduces to a sequence of ellipsoid--hypersphere overlap tests. We sample points on each obstacle boundary $\partial
\obstacleSpace_j$ and evaluate whether any sample lies within the projected ellipsoidal level-set. Note that this sampled test is an approximation: it may miss instances in which the obstacle boundary clips the ellipsoid between sampled points, and the resolution of boundary sampling governs the trade-off between accuracy and computational efficiency. In 2D workspaces, non-circular obstacles are first enclosed by a bounding circle, so that polygonal geometry is handled conservatively.} For a general class of obstacle geometries, one can instead use off-the-shelf collision-detection software such as \citet{RoboDK} or MPK~\citep{Gipson.MPK}.

\begin{center}
\begin{tabular}{|c|c|}
\hline \textbf{Space} & \textbf{Features $-$ elements, routines, operations} \\
\hline \hline $\mathbb{R}^+$ $\times$ $\stateSpace$ &  funnels, steering, \textit{composability-check} \\
\hline \configSpace &  configurations, sampling, \textit{replanning}\\
\hline Workspace & robot, obstacles, \textit{collision-checking} \\
\hline
\end{tabular}
\end{center}

\subsection{Computing regions of finite-time invariance --- funnels}
\label{subsec:funnel_computation}

\manuscriptRevisions{We characterize the stability of the closed-loop control system using Lyapunov theory and compute invariance certificates using sum-of-squares (SOS) optimization. SOS framework is a powerful mathematical technique to verify non-negativity of polynomials; it reformulates hard-to-solve non-convex semialgebraic programs into semidefinite programs (SDPs), allowing them to be efficiently solved using convex optimization algorithms \citep{parrilo2000structured}.}

\manuscriptRevisions{By certifying forward-reachable invariance of the closed-loop system starting from a set of initial states, we characterize the system's robustness against perturbations to the nominal initial state. The invariance guarantees are further strengthened by specifying a set of desired final states and ensuring the computed invariance certificates at final time satisfy the user-specified terminal set as well.}

\manuscriptRevisions{For a given pair of compact sets of possible initial states $\mathcal{X}_i$ and desired final states $\mathcal{X}_f$, our method computes finite-time invariant funnels parametrized by ellipsoidal sublevel sets --- that are derived from quadratic Lyapunov functions --- at discrete time instances (knot points). Following an approach similar to \citet{Majumdar.Tedrake.IJRR17}, the sequential steps for computing these funnels are outlined below.}

\manuscriptRevisions{
\begin{enumerate}[itemsep=-0.2em]
    \item \textit{Nominal Trajectory Generation:} Computes a nominal trajectory between specified initial and final states along with the associated feedforward control inputs.
    \item \textit{Feedback Controller Synthesis:} Designs a local feedback control law using time-varying LQR to track the nominal trajectory.
    \item \textit{Dynamics Polynomialization:} Approximates the closed-loop deviation dynamics using polynomial functions --- a prerequisite for SOS programming.
    \item \textit{Invariance certification:} Calculates tight (in volume) outer-approximations of forward-reachable funnels using Lyapunov theory, polynomial S-procedure, and SOS optimization.
\end{enumerate}
}

\manuscriptRevisions{\paragraph{Step 1: Trajectory optimization.}
We solve a nonlinear program (NLP) to compute nominal trajectory $\mathbf{x}_{nom}$ and feedforward input tape $\mathbf{u}_{nom}$ that drive the system from a specified initial state $\stateVector_i$ to final state $\stateVector_f$. We implement a direct collocation-based approach with trapezoidal integration constraints to solve the optimization problem \citep{kelly2017introduction}.
Let $t_k \triangleq k\,\Delta T$ denote the time at knot point $k \in \mathcal{K} \triangleq \{0, \dots, K\}$ where $K$ is user-specified, so that $t_0 = 0$ and $t_f \equiv t_K$. Let the input be held constant over each interval, $\inputVector(t) = \inputVector_k$ for
$t \in [t_k, t_{k+1})$. The nominal trajectory is obtained by solving
\begingroup
\fontsize{8.5}{10.5}\selectfont
\begin{subequations}
\label{eq:nominal_trajectory_optimization}
\begin{align}
  \underset{\stateVector_{0:K},\,\inputVector_{0:K-1},\,\Delta T}{\text{minimize}}
    \quad & \sum_{k=0}^{K-1} \inputVector_k^\top \mathbf{R}_{\mathrm{nom}}\,
            \inputVector_k + w_t\, t_K
      \label{eq:traj_opt_cost} \\
  \text{subject to} \:\:\: \quad \quad
    & \stateVector_{k+1} \!= \stateVector_k
      \!+\! \tfrac{\Delta T}{2}\big(\boldsymbol{\kappa}_1 \!+\! \boldsymbol{\kappa}_2\big),
      \, k \in \mathcal{K} \!\setminus\! \{K\},
      \label{eq:traj_opt_trapezoidal} \\
    & \stateVector_0 = \stateVector_i, \quad \stateVector_K = \stateVector_f,
      \label{eq:traj_opt_bc} \\
    & \inputVector_k \in \mathcal{U}_{\mathrm{feas}}, \;\, k \in \mathcal{K} \setminus \{K\},
      \label{eq:traj_opt_feas_input} \\
    & 0 < \Delta T \le \Delta T_{\max},
      \label{eq:traj_opt_dt}
\end{align}
\end{subequations}
\endgroup
where $\boldsymbol{\kappa}_1 = \mathbf{f}(\stateVector_k, \inputVector_k)$ and $\boldsymbol{\kappa}_2 = \mathbf{f}\big(\stateVector_{k+1},\, \inputVector_k\big)$ in \eqref{eq:traj_opt_trapezoidal}, and $\mathcal{U}_{\mathrm{feas}}$ characterizes input limits. $\mathbf{R}_{\mathrm{nom}} \succ 0$ penalizes control effort, weight coefficient $w_t > 0$ trades off
control effort against trajectory duration $t_K = K \Delta T$. Since $K$ is fixed and $\Delta T$ is a decision variable, \eqref{eq:nominal_trajectory_optimization} is a free final-time problem. 
%
%
The solution to \eqref{eq:nominal_trajectory_optimization} yields the nominal trajectory $\stateVector_{nom} = \{\stateVector_k\}_{k=0}^{K}$ and the feedforward inputs $\inputVector_{nom} = \{\inputVector_k\}_{k=0}^{K-1}$.
}



\manuscriptRevisions{
\paragraph{Step 2: Feedback controller design.}
To reject deviations from the nominal trajectory, we augment the feedforward input with a time-varying linear quadratic regulator (TVLQR). We linearize system dynamics \eqref{eq:nonlinear_system_dynamics} at each knot point $k$, $\mathbf{A}_k \triangleq \partial \mathbf{f}/\partial \stateVector$ and $\mathbf{B}_k \triangleq \partial \mathbf{f}/\partial \inputVector$ evaluated at $({\stateVector_{nom}}_k, {\inputVector_{nom}}_k)$, and interpolate linearly in time to obtain $\mathbf{A}(t)$ and $\mathbf{B}(t)$ on $[t_0, t_f]$. With state and input weights $\mathbf{Q} \succeq 0$, $\mathbf{R} \succ 0$ and terminal weight $\mathbf{Q}_f \succeq 0$, the cost-to-go matrix $\mathbf{S}(t)$ solves the Riccati differential equation
\begingroup
\fontsize{9.5}{11.5}\selectfont
\begin{equation}
    -\dot{\mathbf{S}} = \mathbf{A}^\top\mathbf{S} + \mathbf{S}\mathbf{A} - \mathbf{S}\mathbf{B}\mathbf{R}^{-1}\mathbf{B}^\top\mathbf{S} + \mathbf{Q} , \;\; \mathbf{S}(t_f) = \mathbf{Q}_f,
    \label{eq:riccati_ode}
\end{equation}
\endgroup
which we numerically integrate backward. The continuous-time formulation avoids sensitivity of the Riccati equation solution to the sampling time. The feedback gain is $\mathbf{K}(t) = \mathbf{R}^{-1}\mathbf{B}^\top(t)\mathbf{S}(t)$, and we extract the matrix values at the knot points: $\mathbf{S}_k \triangleq \mathbf{S}(t_k)$ and $\mathbf{K}_k \triangleq \mathbf{K}(t_k)$. The closed-loop control law is 
\begingroup
\fontsize{9.5}{11.5}\selectfont
\begin{equation}
    \inputVector_k = {\inputVector_{nom}}_k - \mathbf{K}_k(\stateVector - {\stateVector_{nom}}_k), \; \forall k \in \{0, \dots, K-1\},
    \label{eq:tvlqr_control_law}
\end{equation}
\endgroup
with $\inputVector_K \triangleq \inputVector_{K-1}$ so that control law is defined at every knot.}

\manuscriptRevisions{
\paragraph{Step 3: Deviation dynamics polynomialization.}
Let the state deviation from the nominal trajectory be $\bar{\mathbf{x}} \triangleq \mathbf{x} - \mathbf{x}_{nom}$. The deviation dynamics of the closed-loop system locally at $t = t_k$ (omitting the subscript $k$ for brevity) is
\begin{align}
\begin{split}
    \dot{\bar{\mathbf{x}}} &= \mathbf{f}(\mathbf{x}_{nom} + \bar{\mathbf{x}}, \mathbf{u}_{nom} - \mathbf{K}\bar{\mathbf{x}}) - \mathbf{f}(\mathbf{x}_{nom}, \mathbf{u}_{nom}) \\  
    & \triangleq \bar{\mathbf{f}}(\bar{\mathbf{x}}, \mathbf{x}_{nom}, \mathbf{u}_{nom}) \triangleq \bar{\mathbf{f}}_k(\bar{\mathbf{x}}) \,. %
\end{split}
\label{eq:deviation_dynamics}
\end{align}
Because SOS programming requires the dynamics to be in polynomial form, following \citet{Majumdar.Tedrake.IJRR17} we perform a third-order Taylor expansion of the above dynamics locally at each knot point $k$:
\begin{equation}
    \dot{\bar{\mathbf{x}}} \approx \widetilde{\mathbf{f}}_k(\bar{\stateVector}), \quad \forall k \in \{0, \dots, K\},
    \label{eq:deviation_dynamics_approximated}
\end{equation}
where $\widetilde{\mathbf{f}}_k$ is polynomial approximation of $\bar{\mathbf{f}}_k$ about $\bar{\stateVector} = \mathbf{0}$. 
}

\manuscriptRevisions{\paragraph{Step 4: SOS-based invariance certification.}
Considering the deviation dynamics \eqref{eq:deviation_dynamics}--\eqref{eq:deviation_dynamics_approximated}, we seek time-discretized polynomial Lyapunov function certificates $V_k(\bar{\mathbf{x}})$ and scalar $\rho_k > 0$ such that set $\mathcal{B}_k \triangleq \{ \bar{\mathbf{x}} \mid V_k(\bar{\mathbf{x}}) \leq \rho_k \}$ is invariant locally at each knot point $k \in \{1, \dots, K\}$. Deriving the condition for invariance from \eqref{eq:Lyapunov_invariance_condition} with derivatives at knot points approximated by backward differences,
\begin{align}
\begin{split}
    &V_k(\bar{\mathbf{x}}) = \rho_k \implies \dot{V}_k(\bar{\mathbf{x}}) \leq \Dot{\rho}_k, \\
    &\dot{V}_k(\bar{\stateVector}) \approx \frac{V_{k}(\bar{\stateVector}) - V_{k-1}(\bar{\stateVector})}{t_{k}-t_{k-1}} + \nabla_{\bar{\stateVector}}^\top V_k(\bar{\stateVector})\widetilde{\mathbf{f}}_k(\bar{\stateVector}), \\
    &\dot{\rho}_k \approx \frac{\rho_{k} - \rho_{k-1}}{t_{k}-t_{k-1}}. 
    \end{split}   \label{eq:Lyapunov_invariance_condition_discretized}
\end{align}
}

\begin{figure*}[t]
    \centering
    \includegraphics[width=0.99\textwidth]{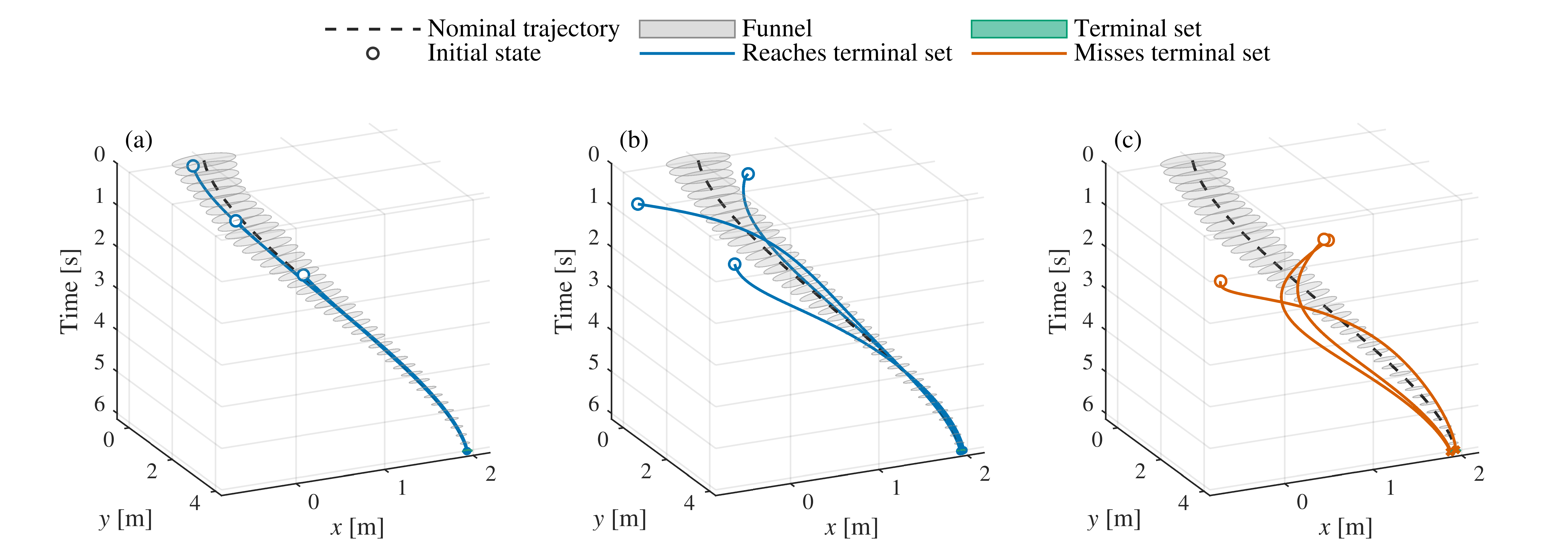}
    \caption{\manuscriptRevisions{Funnel invariance certified based on Lyapunov theory is sufficient but not necessary for reaching the terminal set (green). Illustration of closed-loop rollouts of unicycle dynamics starting at different times along the horizon. (a) Trajectories starting inside the funnel are guaranteed to stay within the funnel. We cannot conclusively comment about trajectories starting outside the funnel: it may (b), or may not (c) terminate within the terminal set.}}
    \label{fig:invariance_illustration}
\end{figure*}

\manuscriptRevisions{Define the time-parametrized funnel $\mathcal{F}$ such that its cross-section at $t_k$,  $\mathcal{F}_k \triangleq {\stateVector_{nom}}_k \oplus \mathcal{B}_k$.
For our choice of quadratic Lyapunov function candidates, the problem of certifying invariance \eqref{eq:Lyapunov_invariance_condition_discretized} can be formulated as an SOS program (searching for non-negative polynomials: Positivstellensatz) \citep{parrilo2000structured}, and solved using numerically efficient SDP solvers. 
We use polynomial S-procedure to dual-ize the implication invariance condition \eqref{eq:Lyapunov_invariance_condition_discretized} --- finding polynomial Lagrange multipliers $\lambda_k(\bar{\mathbf{x}})$ such that:
\begin{equation}
     \dot{\rho}_k -\dot{V}_k(\bar{\mathbf{x}}) - \lambda_k(\bar{\mathbf{x}}) (\rho_k - V_k(\bar{\mathbf{x}})) \in \Sigma[\bar{\mathbf{x}}], 
\label{eq:S_procedure_invariance_constraint}
\end{equation}
where $\Sigma[\bar{\mathbf{x}}]$ denotes the cone of sum-of-squares polynomials in $\bar{\mathbf{x}}$, a subset of the space of non-negative polynomials. Note that condition \eqref{eq:S_procedure_invariance_constraint} is sufficient but not necessary, bringing in conservativeness to the funnel computation method.}


\manuscriptRevisions{
Recall $\mathcal{K} = \{0,\dots,K\}$. For brevity, omitting arguments $\bar{\stateVector}$ wherever unambiguous and
$\Sigma \triangleq \Sigma[\bar{\stateVector}]$, the overall SOS optimization program for computing \textit{minimum volume} forward-reachable funnel is:
\begingroup
\fontsize{8.5}{10.5}\selectfont
\begin{subequations}
\label{eq:SOS_optimization_problem}
\begin{align}
  \min_{\substack{V_{0:K},\;\rho_{0:K},\\ \lambda_{1:K},\;\mu_I,\;\mu_T}} \;\;
    & \sum_{k=0}^{K} \rho_k \label{eq:sos_cost} \\
  \text{s.t.} \qquad \,
    & V_k - \epsilon\,\bar{\stateVector}^\top \bar{\stateVector} \in \Sigma, \;\;
      V_k(\mathbf{0}) = 0, \;\; k \in \mathcal{K}, \label{eq:sos_pd} \\
    & \rho_k > 0, \;\; k \in \mathcal{K} \label{eq:sos_rho_pos} \\
    & \text{invariance condition \eqref{eq:S_procedure_invariance_constraint}}, \;\;
      k \in \mathcal{K} \setminus \{0\}, \label{eq:sos_invariance} \\
    & (\rho_0 - V_0) - \mu_I\, \big(1 - \bar{\stateVector}^\top \mathbf{M}_I \bar{\stateVector}\big) \in \Sigma, \; \mu_I \in \Sigma,
      \label{eq:sos_initial} \\
    & \big(1 - \bar{\stateVector}^\top \mathbf{M}_T \bar{\stateVector}\big) - \mu_T\,(\rho_K \!-\! V_K) \!\in \Sigma, \; \mu_T \!\in \Sigma,
      \label{eq:sos_terminal} \\
    & V_k(\mathbf{1}_n) = V_{\mathrm{guess}}(\mathbf{1}_n), \;\; k \in \mathcal{K}\,. \label{eq:sos_normalization}
\end{align}
\end{subequations}
\endgroup
}

\manuscriptRevisions{Constraint \eqref{eq:sos_pd} enforces positive definiteness of each $V_k$ for a
small $\epsilon > 0$. 
Constraint \eqref{eq:sos_initial} ensures
$\ellipsoidalSet_I \subseteq \mathcal{F}_0$ and \eqref{eq:sos_terminal} ensures
$\mathcal{F}_K \subseteq \ellipsoidalSet_T$, where user-specified initial/terminal sets $\ellipsoidalSet_\star \triangleq \{\bar{\stateVector} : \bar{\stateVector}^\top \mathbf{M}_\star \bar{\stateVector} \le 1\}$ with $\mathbf{M}_I, \mathbf{M}_T \in \mathbb{S}^n_{++}$, the set of $n \times n$ symmetric positive definite matrices. For any $\mathbf{M} \in \mathbb{S}^n_{++}$ and $\mathbf{c} \in \mathbb{R}^n$, the set
$\{\stateVector : (\stateVector - \mathbf{c})^\top \mathbf{M}(\stateVector - \mathbf{c}) \le 1\}$ is a solid ellipsoid centered at
$\mathbf{c}$. Together with constraints~\eqref{eq:sos_invariance}, these establish by induction over $k$ that the
reachable set from $\ellipsoidalSet_I$ is contained in $\bigcup_k \mathcal{F}_k$ and terminates inside $\ellipsoidalSet_T$ --- certifying time-sampled forward-reachable invariance for the approximate dynamics $\widetilde{\mathbf{f}}_k$.}

\manuscriptRevisions{The multipliers $\mu_I$ and $\mu_T$ are constrained to be SOS polynomials because \eqref{eq:sos_initial}--\eqref{eq:sos_terminal} encode set inclusions; in contrast, $\lambda_k$ in \eqref{eq:S_procedure_invariance_constraint} is a
free polynomial, since the implication being dualized is required only on the level set $\{V_k = \rho_k\}$, where the multiplier term vanishes identically.}
\manuscriptRevisions{The normalization \eqref{eq:sos_normalization} removes the scaling degeneracy $(V_k, \rho_k) \mapsto (c V_k, c \rho_k)$, $c > 0$, without which, the objective function \eqref{eq:sos_cost} is ill-posed.} 
\manuscriptRevisions{Note that the true funnel volume is $\sum_k \mathrm{vol}(\mathcal{F}_k)$, for which a closed-form expression may not be available for a general degree polynomial $V_k$. With the scale fixed by \eqref{eq:sos_normalization}, we adopt $\sum_k \rho_k$ as a simpler surrogate, a heuristic proxy for volume as used in prior work \citep{Tobenkin.etal.IFAC11, Majumdar.Ahmadi.Tedrake.ICRA13}.}

\manuscriptRevisions{The SOS program~\eqref{eq:SOS_optimization_problem} is bilinear (non-convex) in the decision variables through the products $\lambda_k V_k$, $\lambda_k \rho_k$, $\mu_T V_K$, and
$\mu_T \rho_K$. We therefore deploy \textit{bilinear alternation}, solving a (convex) semidefinite program at each step:
\begin{enumerate}[itemsep=-0.25em]
    \item \textit{L-Step (Feasibility):} Fix $\rho_k$ and $V_k(\bar{\mathbf{x}})$, then search for multipliers $\lambda_k$, $\mu_I$ and $\mu_T$, subject to \eqref{eq:sos_invariance}--\eqref{eq:sos_terminal}.
    \item \textit{V-Step (Optimization):} Fix $\lambda_k$, $\mu_I$ and $\mu_T$ obtained from \mbox{L-step} to find $V_k(\bar{\mathbf{x}})$ and $\rho_k$ that minimize objective \eqref{eq:sos_cost}, subject to all constraints \eqref{eq:sos_pd}--\eqref{eq:sos_normalization}.
    \item \textit{Iterate:} Repeat L-step and V-step until convergence.
\end{enumerate}
}


\manuscriptRevisions{Choosing quadratic Lyapunov function candidates (polynomial degree = 2, chosen for simplicity) allows us to parametrize them using positive definite matrix $\mathbf{P} \in S_{++}^n$, 
\begin{equation}
    V_k(\bar{\mathbf{x}}) = \bar{\stateVector}^\top\mathbf{P}_k\bar{\stateVector}, \quad \forall k \in \{0, \dots, K\}.
    \label{eq:quadratic_Lyapunov_function}
\end{equation} 
So invariant set certificates $\mathcal{B}_k$ corresponding to the quadratic Lyapunov functions $V_k$ and sublevel set boundary values $\rho_k$ obtained by solving \eqref{eq:SOS_optimization_problem} are time-sampled ellipsoids centered around nominal trajectory $\stateVector_{nom}$, parametrized as 
\begin{equation}
    \bar{\stateVector}^\top \ellipsoidalSet_k \bar{\stateVector} \leq 1, \quad \ellipsoidalSet_k = \mathbf{P}_k/\rho_k \,.
    \label{eq:invariant_set_certificates}
\end{equation}
}

\begin{figure*}[t]
  \centering
  \captionsetup[subfigure]{justification=centering}
  \begin{subfigure}[b]{0.4\textwidth}\centering
    \includegraphics[trim=0.05cm 0.02cm 0.4cm 0.5cm, clip, height=0.81\textwidth]{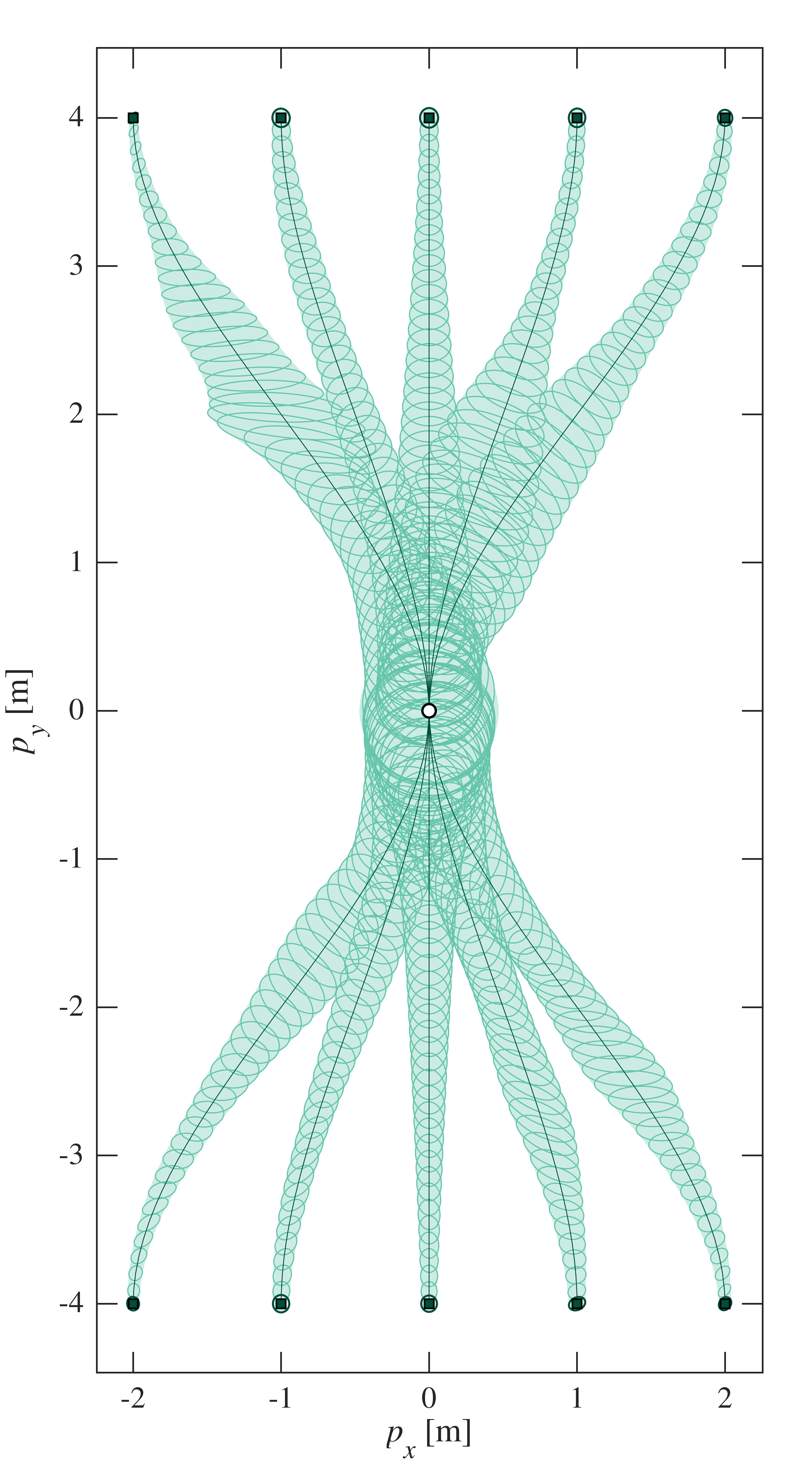}
    \includegraphics[trim=0.05cm 0.32cm 0.4cm 0.6cm, clip, height=0.81\textwidth]{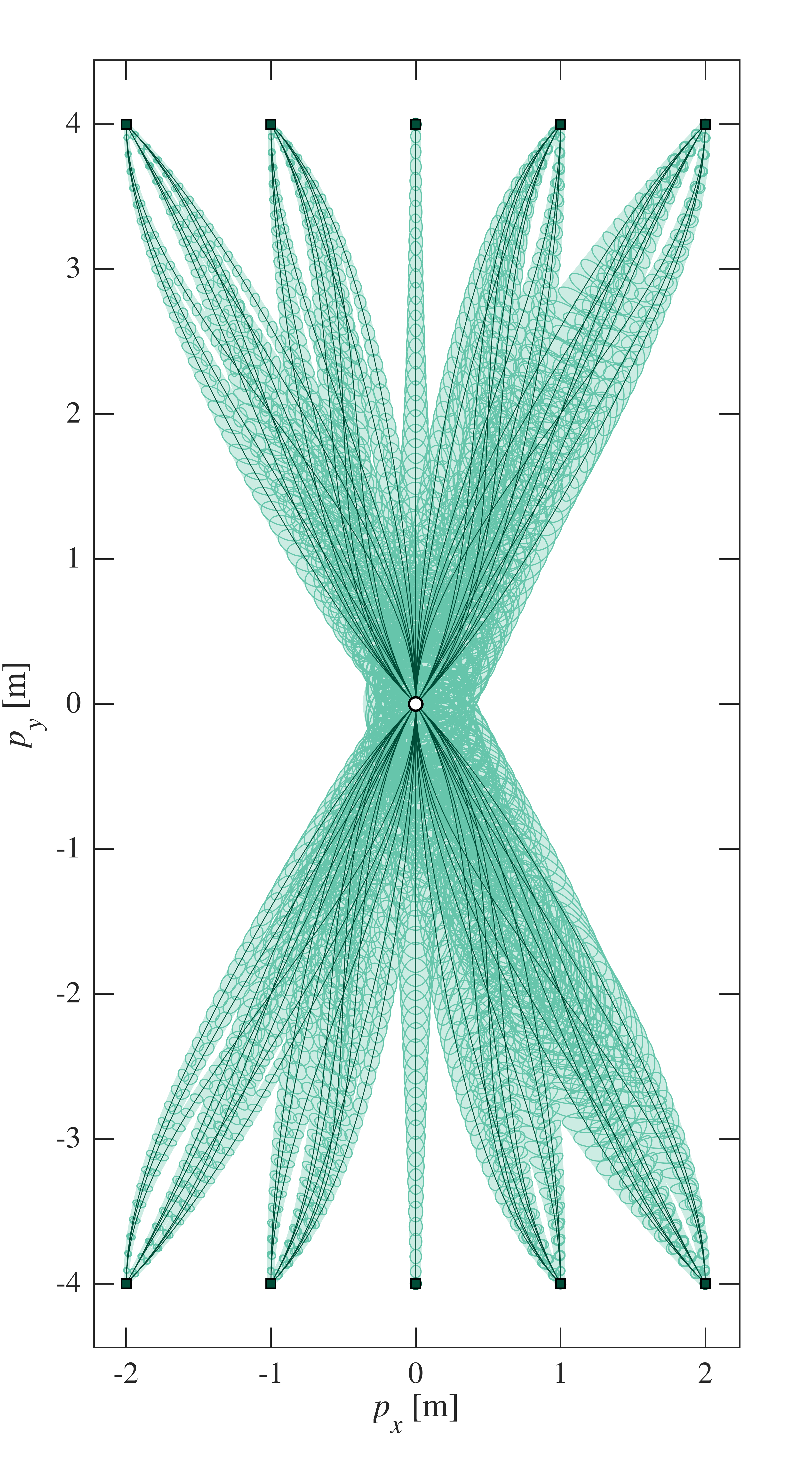}
    \caption{Unicycle (left: a library that has funnels with only North-facing heading at initial and terminal states, while right shows a library with multiple heading directions allowed at funnel inlets and outlets)}\label{fig:library_unicycle}
  \end{subfigure}\hfill
  \begin{subfigure}[b]{0.3\textwidth}\centering
    \includegraphics[width=0.93\textwidth]{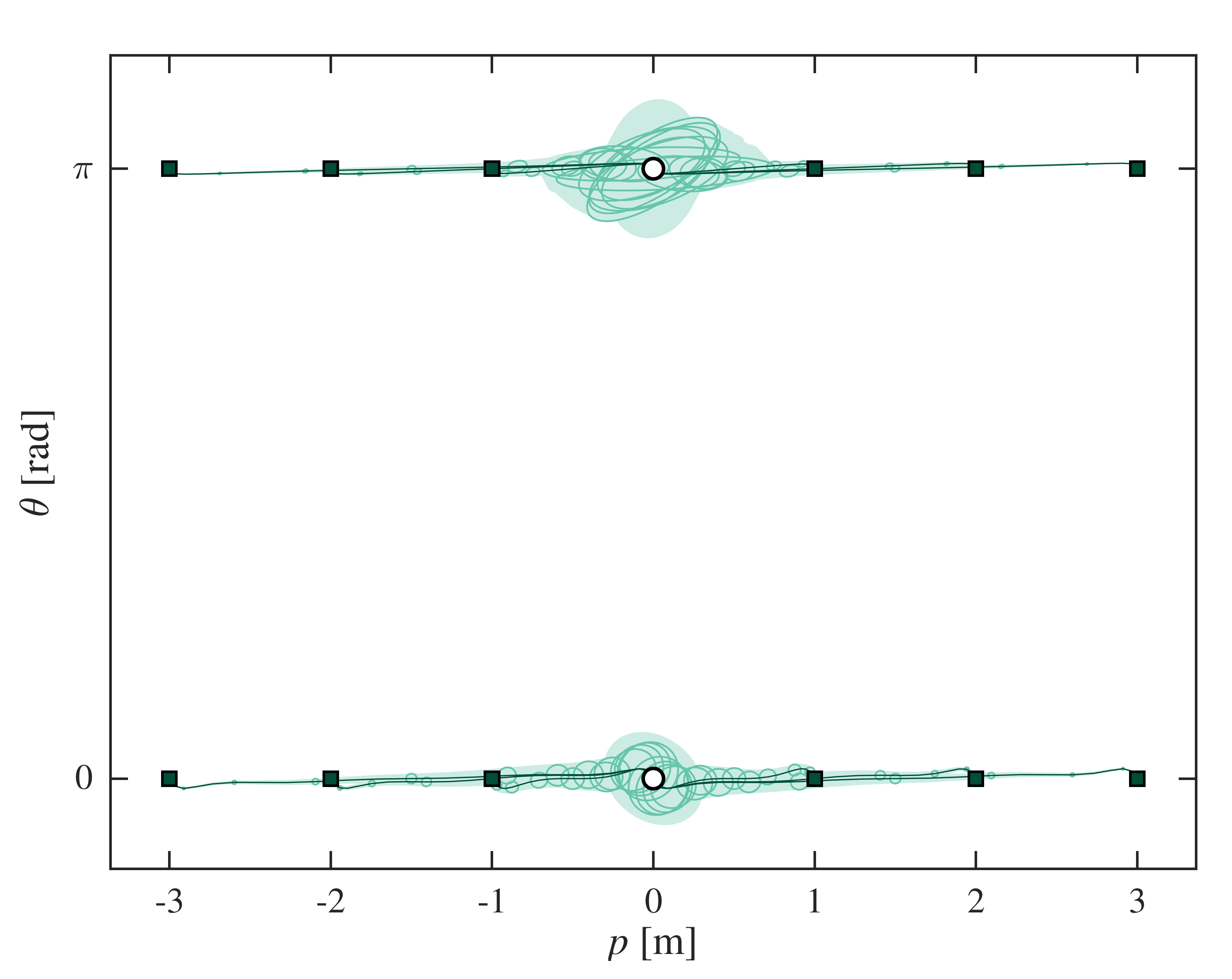}
  \includegraphics[trim=0.2cm 0.15cm 0.2cm 0.05cm, clip, height=0.57\textwidth]{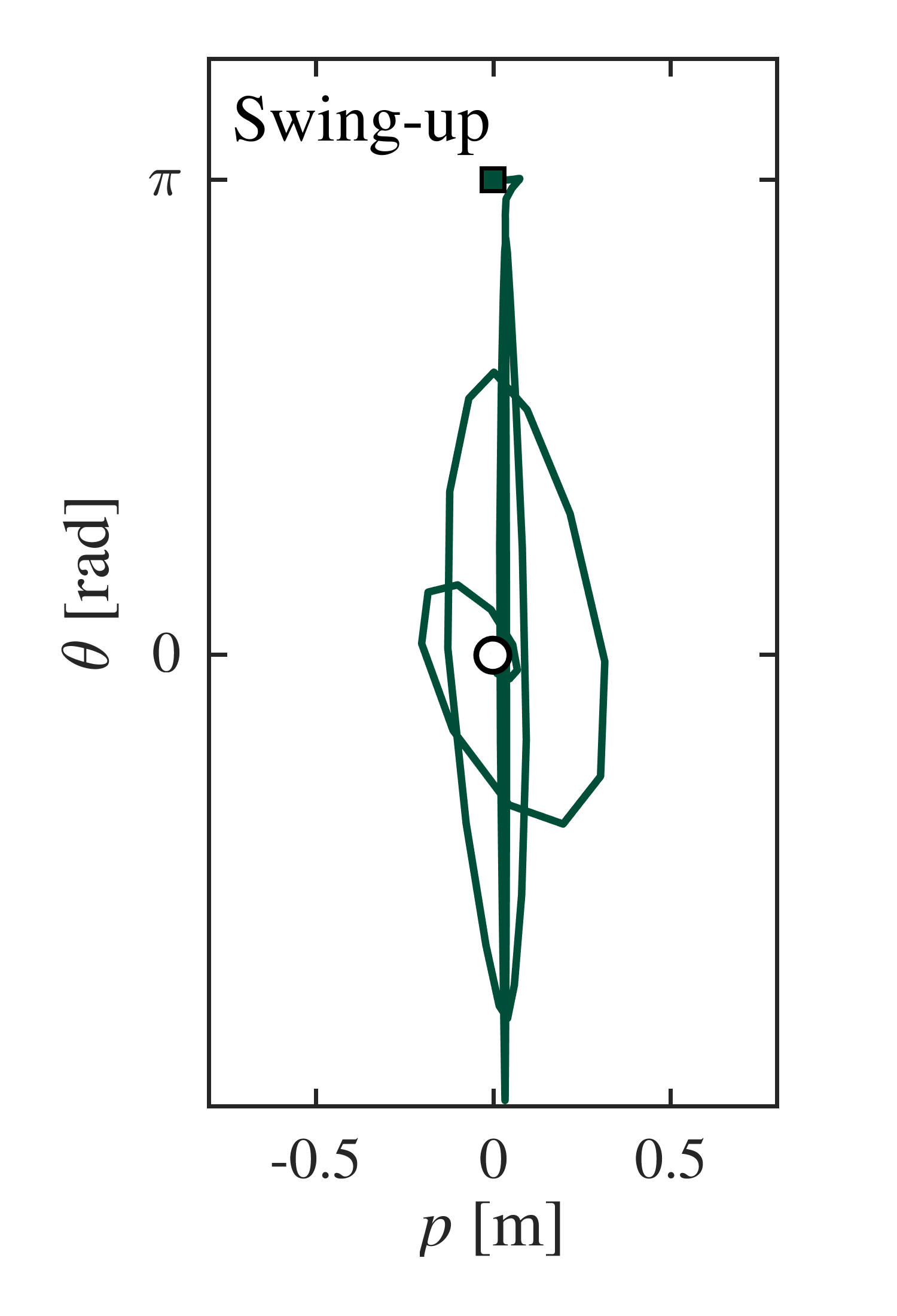}\hspace{1em}
  \includegraphics[trim=0.2cm 0.15cm 0.2cm 0.05cm, clip, height=0.57\textwidth]{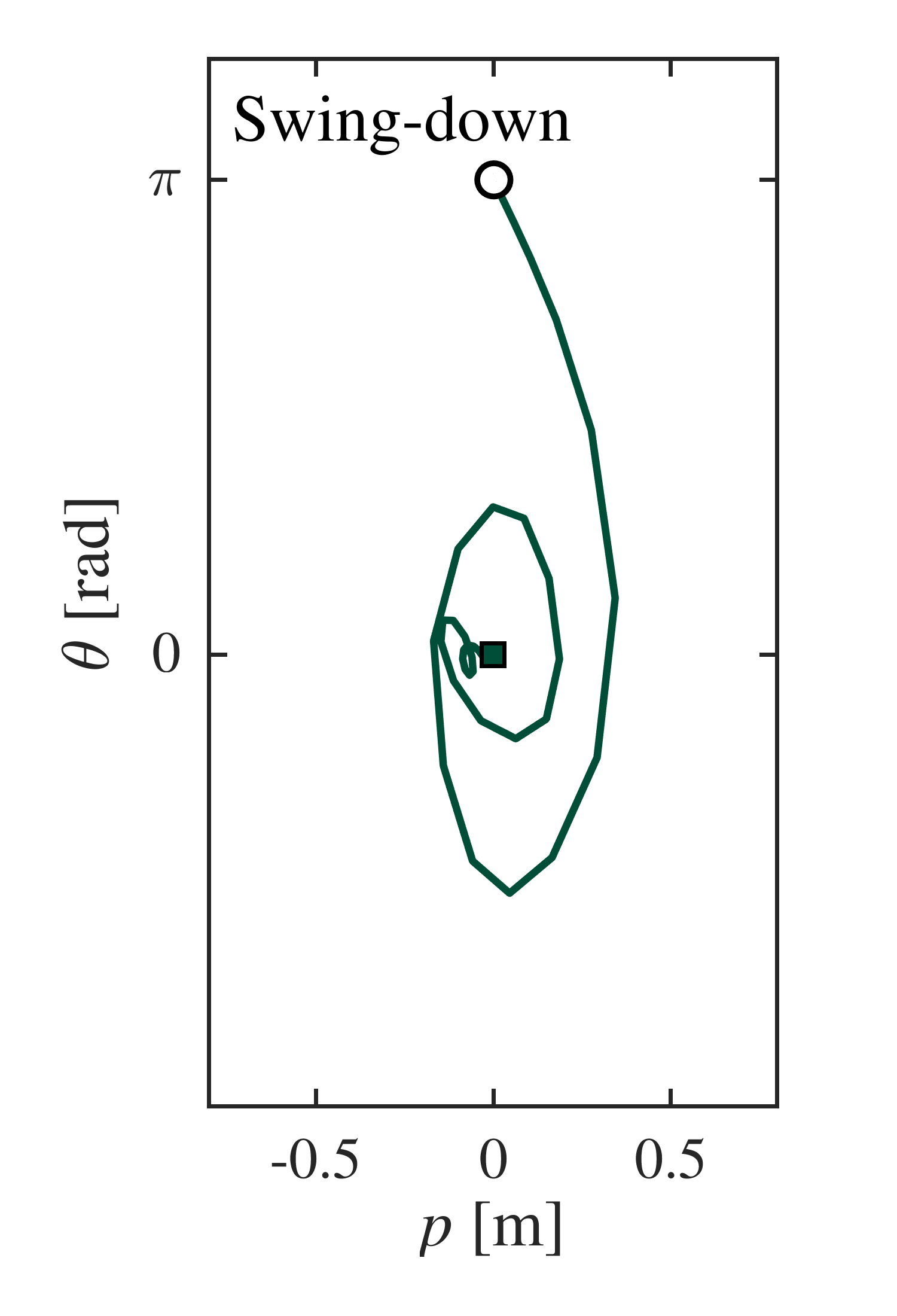}
  \caption{Cart-pole}\label{fig:library_cartpole}
  \end{subfigure}\hfill
  \begin{subfigure}[b]{0.3\textwidth}\centering
    \includegraphics[trim=0.05cm 0.25cm 0.3cm 0.1cm, clip,width=\textwidth]{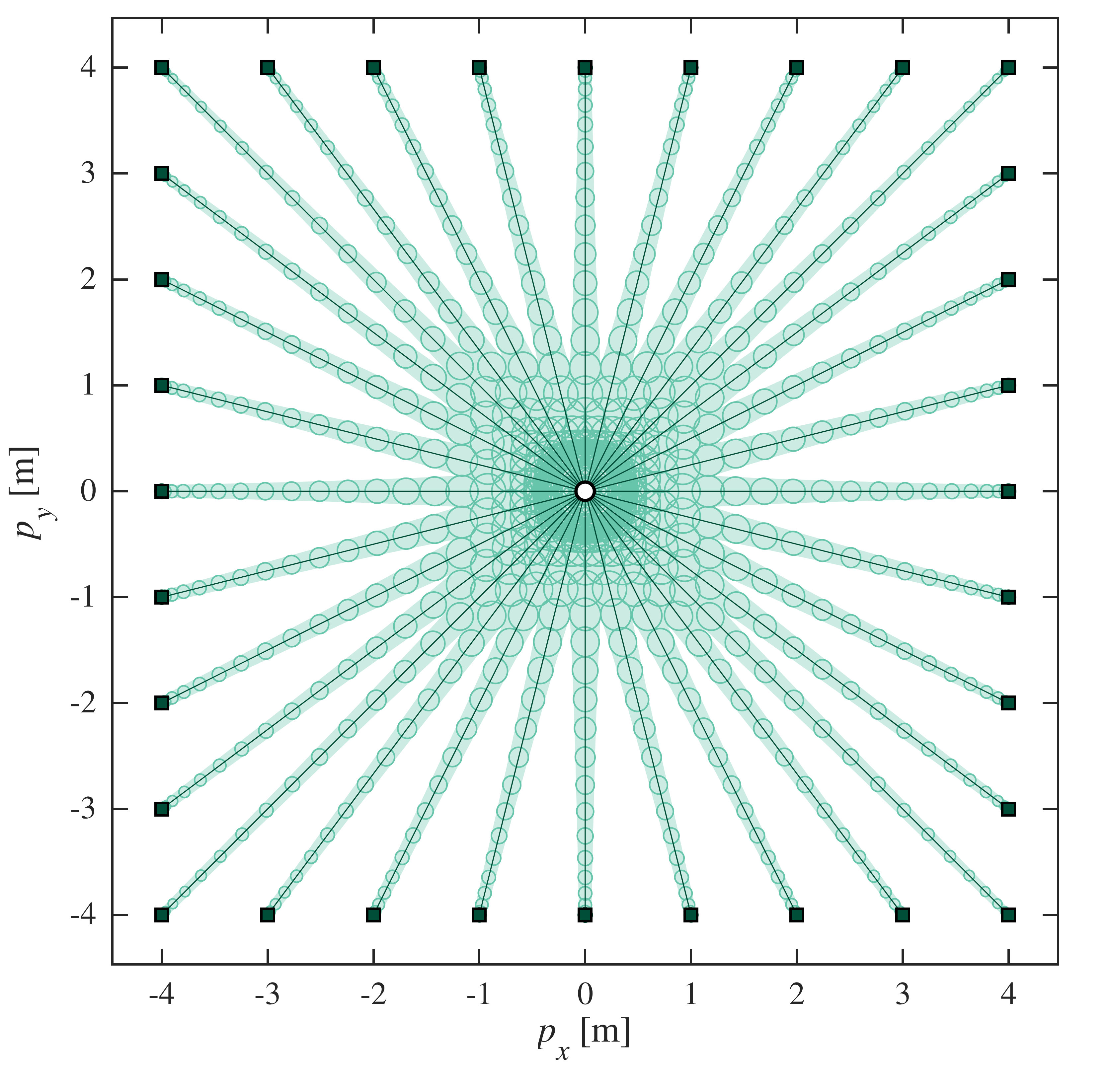}
    \caption{Quadrotor}\label{fig:library_quadrotor}
  \end{subfigure}
  \caption{\manuscriptRevisions{Samples of pre-computed funnel libraries (partial). Legend: light green fill -- swept funnel; outlines -- projected ellipsoidal cross-sections; solid line -- nominal trajectory; circle -- initial state; square -- terminal state. Funnels are projected onto the $(p_x, p_y)$ plane in (a) unicycle and (c) quadrotor, and onto $(p, \theta)$ subspace in (b) cart-pole. For the cart-pole system, motion primitive library also consists of swing-up and swing-down (transition) trajectories, which connect the funnels at the top ($\theta = \pi$) and down ($\theta = 0$) levels; see \secref{sec:cart_pole_example}.}}
  \label{fig:funnel_library}
\end{figure*}

\manuscriptRevisions{
\begin{remark}[\textsc{Initial Guess for $V$ and $\rho$}]
    To initialize the bilinear alternation procedure, we must specify an \textit{initial guess} for the Lyapunov candidate function $V_k(\bar{\mathbf{x}})$ and the level set value $\rho_k$ at all $k \in \{0, \dots, K\}$. We use the following guesses \citep{Tobenkin.etal.IFAC11}:
    \begin{align}
    \begin{split}
        &{V_{\mathrm{guess}}}_k(\bar{\mathbf{x}}) = \bar{\mathbf{x}}^\top \mathbf{S}_k \bar{\mathbf{x}}\:, \\
        &{\rho_{\mathrm{guess}}}_k = \rho_{\mathrm{g}} e^{c(t_k - t_K)/(t_0 - t_K)}.
    \end{split}
    \label{eq:V_and_rho_initial_guess}
    \end{align}
    Here, $\mathbf{S}_k$ is the cost-to-go matrix obtained by solving the Riccati differential equation \eqref{eq:riccati_ode} in TVLQR synthesis, while $\rho_{\mathrm{g}}$ and $c$ are tunable hyperparameters. To ensure the guesses are good for initial feasibility, we prioritize obtaining numerically well-conditioned $\mathbf{S}_k$. We use Bryson's rule for coarse-tuning $\mathbf{Q}$ and $\mathbf{R}$ matrices \citep{bryson2018applied}, followed by trial-and-error fine-tuning based on condition number of $\mathbf{S}_k$. We target $\mathrm{cond}(\mathbf{S}_k) < 10^3$, an empirical ideal threshold. 
\end{remark}
}

\manuscriptRevisions{
\begin{remark}[\textsc{Convergent funnels for motion-plan composability}]
    To ensure the computed funnels can be sequenced together during the online replanning phase, we specify initial and terminal sets such that $\mathbf{M}_I \preceq \mathbf{M}_T$, i.e., $\ellipsoidalSet_T \subseteq \ellipsoidalSet_I$. Additionally, we provide a convergent-shaped initial guess funnel to the alternation scheme, selecting $(\rho_{\mathrm{g}}, c > 0)$ in \eqref{eq:V_and_rho_initial_guess} by a hyperparameter sweep over initial feasibility. Note that a decreasing $\rho_{\mathrm{guess}}$ does not by itself imply decreasing volume, since $\mathbf{S}_k$ also varies along the trajectory; the containment constraints \eqref{eq:sos_initial}--\eqref{eq:sos_terminal} are what enforce shrinking volume behavior. See \citep{jaffar2026funnelcomputation} for further discussion.
\end{remark}
}

\manuscriptRevisions{One last note about the adopted funnel computation method: time-discretized analysis does not provide an exact continuous-time invariance certificate (as in Definition~\ref{def:funnel}) and may be subject to inter-sample constraint violation. In principle, a fine sampling in time could recover the continuous-time guarantee; \citet{Tobenkin.etal.IFAC11} present partial results in this direction, along with numerical evidence that loss of accuracy from sampling approximation is small in practice.}

\manuscriptRevisions{A sample funnel computed for unicycle dynamics is illustrated in \figref{fig:invariance_illustration}. Note that the funnels have been projected from $\mathbb{R}^2 \times \mathbb{S}^1$ to lower dimensional space $\mathbb{R}^2$ and visualized at time steps $t \in \mathbb{R}^+$.}

\subsection{\manuscriptRevisions{Constructing funnel libraries}}
\label{subsec:funnel_library_design}

Though not required by our online replanning algorithm, we make use of a \textit{pre-computed} library of funnels to speedup computation of optimal funnel-paths. 
The authors remark that this exercise is necessitated because SOS-based methods to compute funnels are computationally intensive, and impractical for real-time funnel-based replanning.
\mbox{Pre-constructing} such a library is optional, and instead, any method capable of calculating \manuscriptRevisions{invariant reachable sets} in real-time can be used.

A funnel library $\funnelLibrary$ consists of finite number of verified trajectories, \manuscriptRevisions{encapsulating the information of invariance certificates around the finite-time nominal trajectories. Each funnel $\funnel^i \in \funnelLibrary$ is parametrized by discretized time horizon $\{\mathcal{\tau}_k\}^i$ indexed by $k \in \mathbb{Z}_{\geq 0}$, the nominal trajectory $\{{\stateVector_{nom}}_k\}^i$ with associated feedforward inputs $\{{\inputVector_{nom}}_k\}^i$, TVLQR feedback gains $\{\mathbf{K}_k\}^i$, and ellipsoidal sublevel sets $\{\ellipsoidalSet_k\}^i$ that certify forward invariance of the closed-loop system from a user-defined initial set; sample indices $k \in \{0,1, \dots, K\}$ with $K$ being user-specified.}

The trajectories and \manuscriptRevisions{associated} ellipsoids are projected from the state space $\mathcal{S}$ onto $\config$-space using an appropriate projection operator, $\mathcal{P}^\mathcal{S}_\config(\cdot): \stateSpace \rightarrow \config$. \manuscriptRevisions{The resultant projections of ellipsoidal invariant sets are also ellipsoids,} in the \mbox{$d$-dimensional} Euclidean subspace of robot configurations \citep{Karl.Ellipsoid.1994}: $\ellipsoidalSet_c = (B^\top\ellipsoidalSet^{-1}B)^{-1}$, where $B$ is a $n \times d$ matrix consisting of the basis vectors of the coordinates of the $\config$-space in state space. \manuscriptRevisions{Additionally as a pre-processing step, funnels in the library are projected down to the robot's workspace using a suitable $\mathcal{P}^\mathcal{S}_\workSpace(\cdot)$} to speedup collision checking with obstacles during runtime.

The funnel library reduces the amount of computation required online, and acts as a bridge between the offline stage of invariant set computation and the online phase of motion \mbox{replanning}.
So certain parameters of the motion planner (\algoref{algo:main_algorithm}) such as extend-distance $\epsilon$ and resolution of the planner are considered while constructing the library. 
\manuscriptRevisions{\figref{fig:funnel_library} illustrates parts of funnel libraries computed for unicycle, cart-pole, and quadrotor systems. Recall that} these funnels can be shifted along the cyclic coordinates and time to ensure motion-plan composability (see \secref{subsec:trajectory_library_basics}).

\manuscriptRevisions{Note that due to the use of a pre-computed motion primitive library for the experiments, our implementation of the online motion planning algorithm can only achieve resolution completeness. In principle, we could generate more funnels offline to ensure a finer discretization resolution, thereby accelerating the rate of probabilistic state-space coverage and narrowing the gap between resolution optimality and global optimality.}

\section{\manuscriptRevisions{Validation in Example Systems}}
\label{sec:numerical_results}

\manuscriptRevisions{
In this section, we validate our algorithm, PiP-X on two example systems: a unicycle robot (\secref{subsec:unicycle_results}) and a 6DOF quadrotor (\secref{subsec:quadrotor_results}) in simulation. We empirically evaluate algorithm performance (success rate) through repeated Monte Carlo trials in both the example systems using different workspace scenarios with dynamic obstacle space. In \secref{subsec:discussions}, we discuss computation times and baseline comparison studies of our approach from numerical experiments on the quadrotor system.}

\subsection{\manuscriptRevisions{Unicycle}}
\label{subsec:unicycle_results}

\manuscriptRevisions{In this example we consider a ground vehicle with unicycle dynamics navigating through an initially unknown workspace, (i)~road highway and (ii)~forest, with a finite sensing horizon. 
The planning problem is to calculate optimal funnel-paths from vehicle's start pose to a given goal region, and keep updating the motion plans to avoid obstacles or other vehicles as perceived by the robot's sensor.
The state space of the system is 3D consisting of translational position and orientation, $\stateVector := [p_x \; p_y \; \theta]^\top \in \mathbb{R}^2 \times \mathbb{S}^1$. The inputs to the system are linear and angular velocities, $\inputVector := [v \; \omega]^\top \in \mathbb{R}^2$. The nonlinear unicycle dynamics are given by
}

\manuscriptRevisions{
\begin{equation}
  \begin{bmatrix} \dot{p}_x \\ \dot{p}_y \\ \dot{\theta} \end{bmatrix} = \begin{bmatrix} v \cos \theta \\ v \sin \theta \\ \omega \end{bmatrix} .
    \label{eq:unicycle_dynamics}
\end{equation}
}

\begin{figure}[t]
  \centering
  \begin{subfigure}[t]{0.32\columnwidth}
    \centering
    \includegraphics{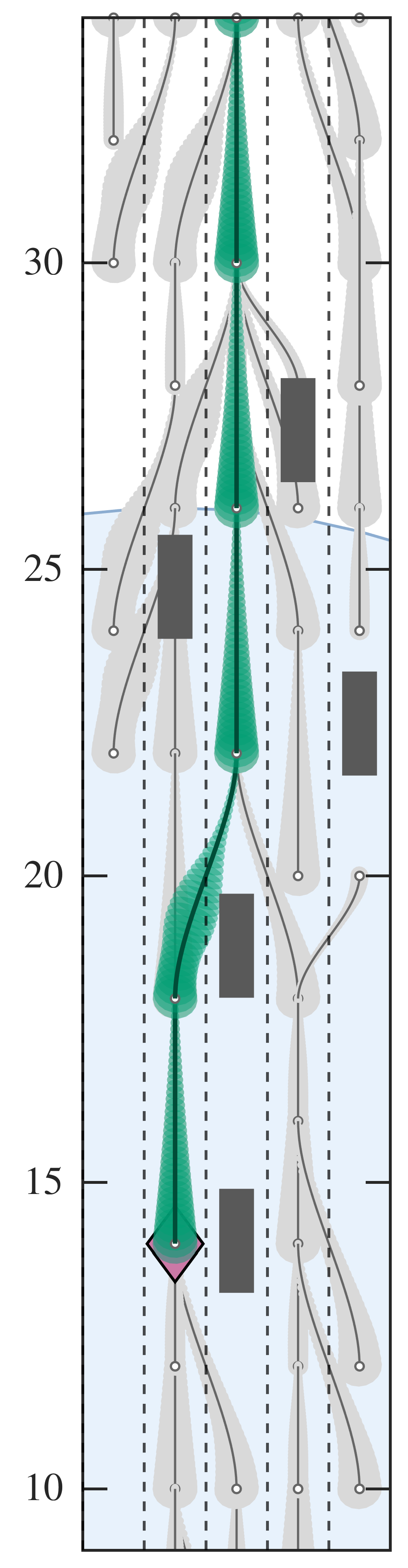}
    \label{fig:road_t1}
  \end{subfigure}\hfill
  \begin{subfigure}[t]{0.32\columnwidth}
    \centering
    \includegraphics{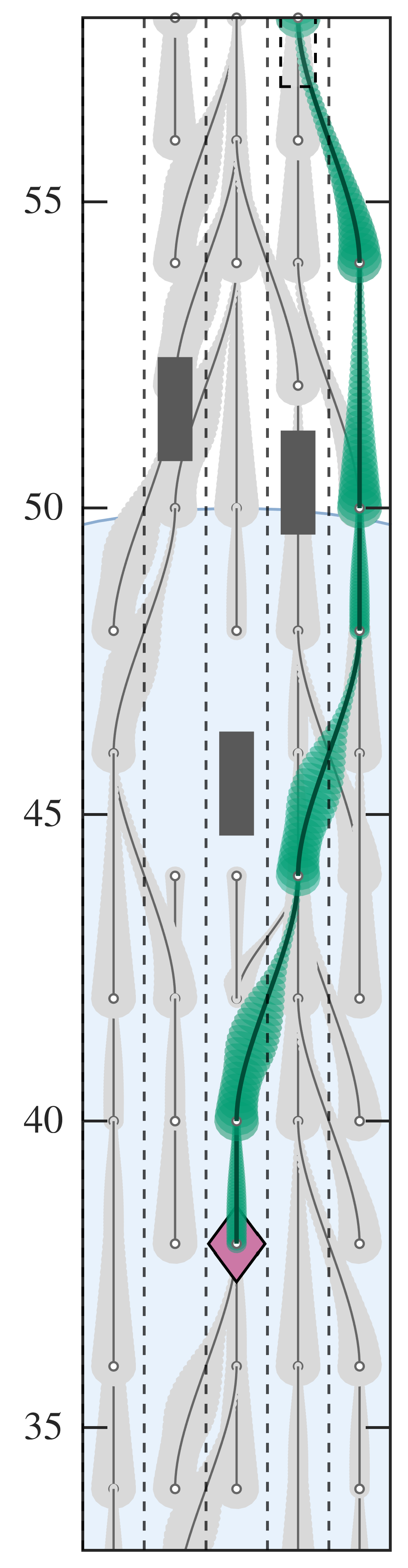}
    \label{fig:road_t2}
  \end{subfigure}\hfill
  \begin{subfigure}[t]{0.32\columnwidth}
    \centering
    \includegraphics{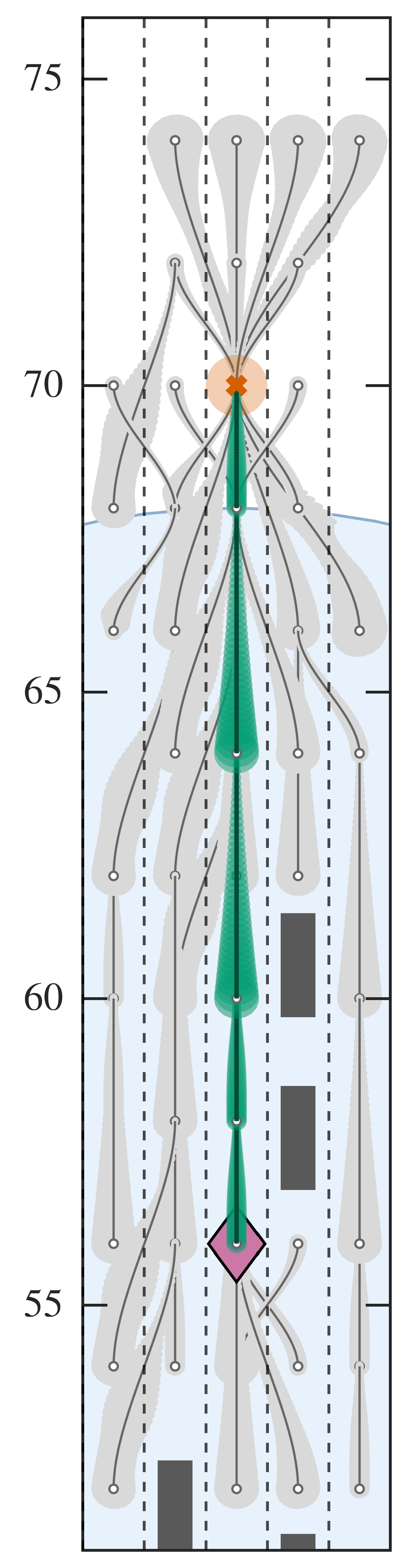}
    \label{fig:road_t3}
  \end{subfigure}
  \caption{\manuscriptRevisions{Snapshots of ground vehicle running PiP-X on a $5$-lane road, cropped to a $25$\,m window around the robot (diamond); the goal (cross) lies at the top of the rightmost frame. Time progresses from left to right; axes in meters. The solution funnel-path (green) is rewired as obstacles (dark gray) enter the sensor footprint (light blue); the shortest-path tree of funnels is shown in gray. Vertical dashed lines represent the lane markings.}} 
  \label{fig:unicycle_results_road}
\end{figure}

\manuscriptRevisions{We consider the orientation to be constrained, \mbox{$\theta \in [0, \: \pi]$ rad}, and input velocities to be bounded as: \mbox{$|v| \leq 2$ m/s} and \mbox{$|\omega| \leq 1.25$ rad/s}.}
\manuscriptRevisions{From \eqref{eq:unicycle_dynamics}, note that planar position, $p_x$ and $p_y$ are cyclic states and non-cyclic state $\stateVector_{nc} = \theta$. We shift the funnels along position during online planning before checking motion-plan composability (see Definition~\ref{def:motion_plan_composability}) among the funnels.}

\manuscriptRevisions{We pre-compute a library of funnels with various \mbox{($p_x$, \,$p_y$)} combinations for final position and ($\theta_i,\, \theta_f$) combinations for initial and final heading angle; we consider $\theta_i, \, \theta_f \in \{\pi/4,\, \pi/3,\, \pi/2,\, 2\pi/3,\, 3\pi/4 \}$\,rad. \figref{fig:library_unicycle} illustrates a part of the constructed funnel library. Each funnel is computed using the methods described in \secref{subsec:funnel_computation}. For the motion planning problem, we consider the configuration space \mbox{$\config \subseteq \mathbb{R}^2 \times \mathbb{S}^1$} to consist of the robot state $(p_x, \: p_y, \: \theta)$. Both the workspaces (road highway and forest) are 2D --- $\mathcal{W} \subseteq \mathbb{R}^2$.}

\begin{figure*}[t]
  \centering
  \begin{subfigure}[t]{0.245\textwidth}
    \centering
    \includegraphics[trim=1cm 1cm 1cm 0.65cm, clip, width=\textwidth]{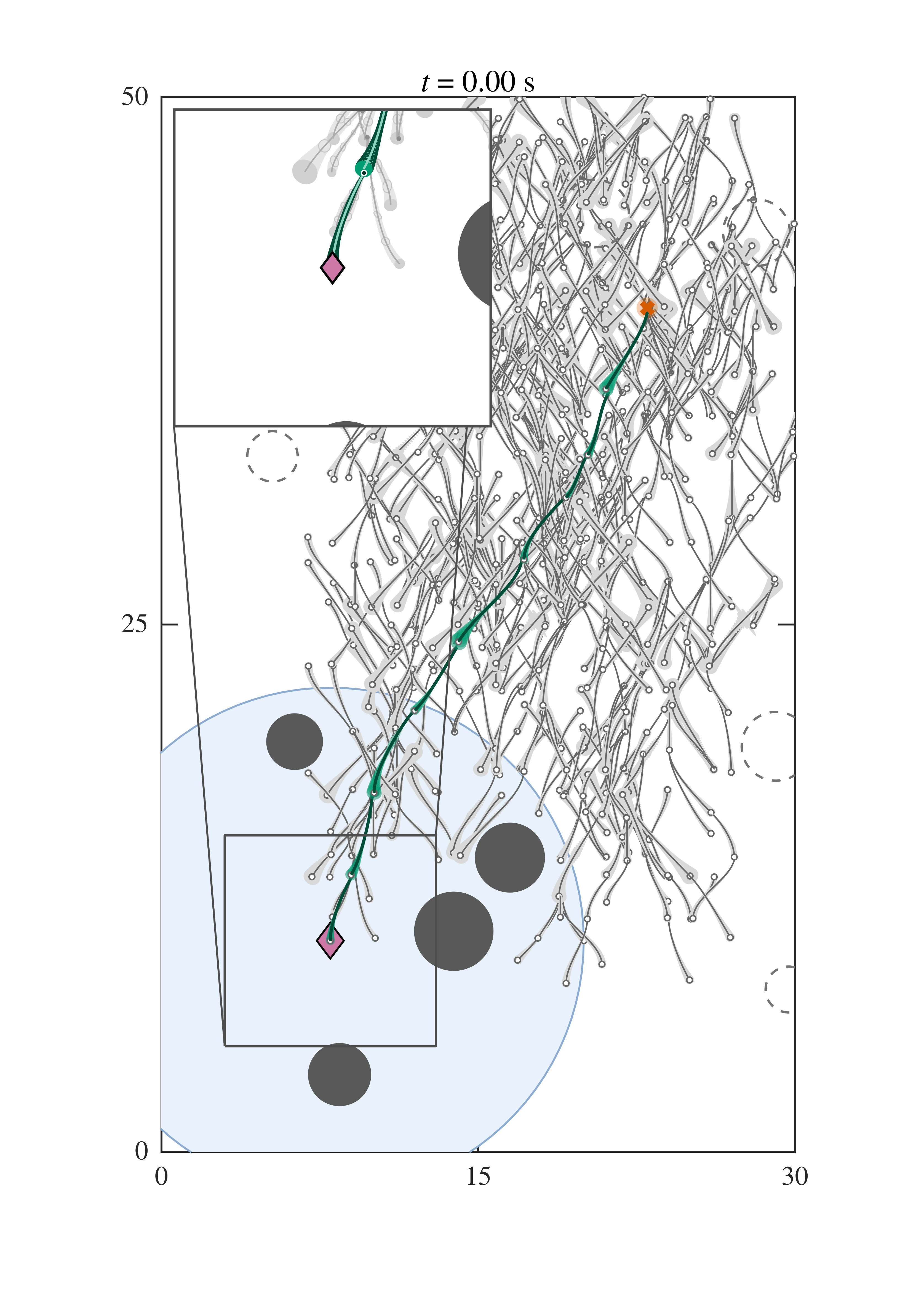}
    \label{fig:forest_t1}
  \end{subfigure}\hfill
  \begin{subfigure}[t]{0.245\textwidth}
    \centering
    \includegraphics[trim=1cm 1cm 1cm 0.65cm, clip, width=\textwidth]{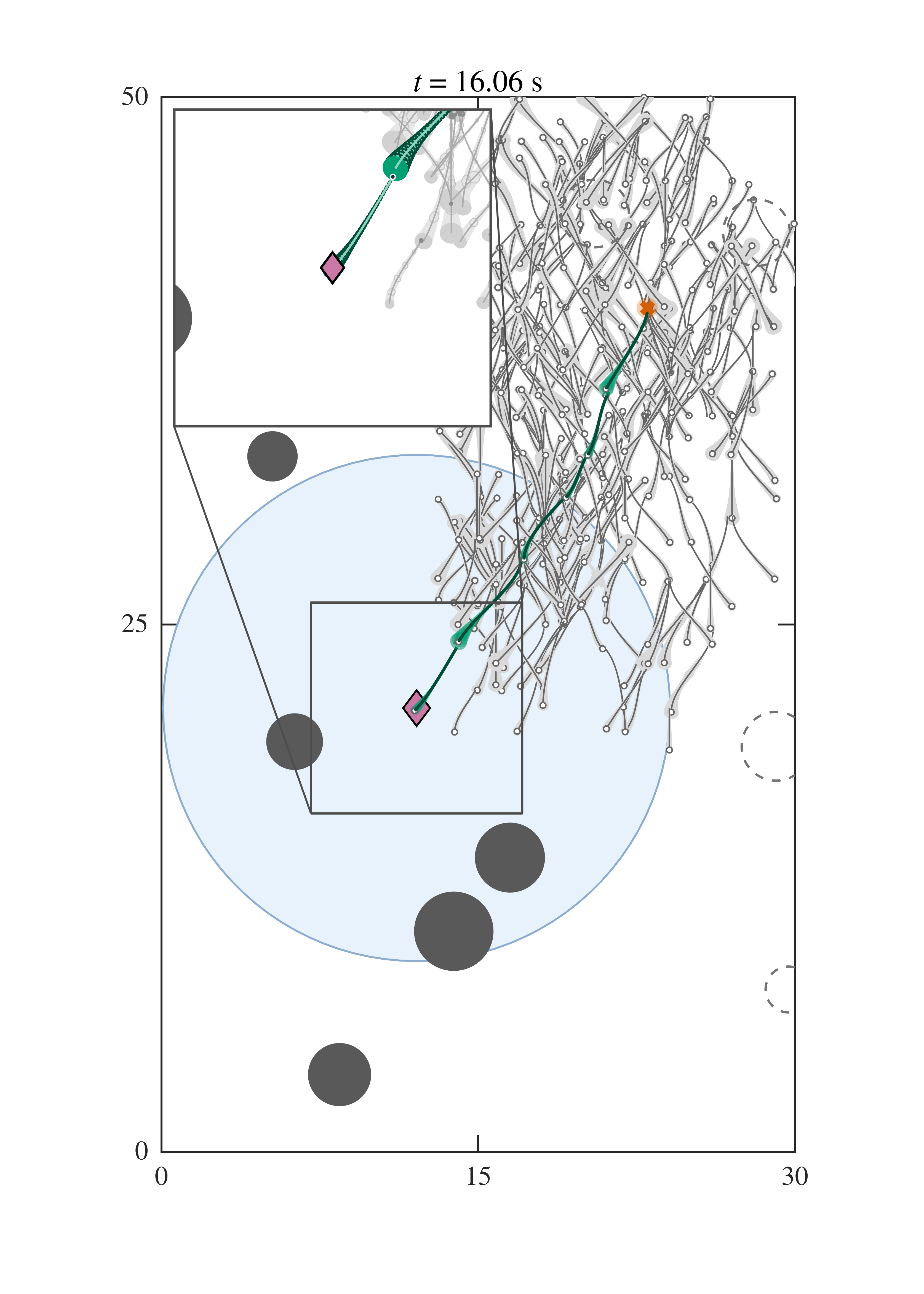}
    \label{fig:forest_t2}
  \end{subfigure}\hfill
  \begin{subfigure}[t]{0.245\textwidth}
    \centering
    \includegraphics[trim=1cm 1cm 1cm 0.65cm, clip, width=\textwidth]{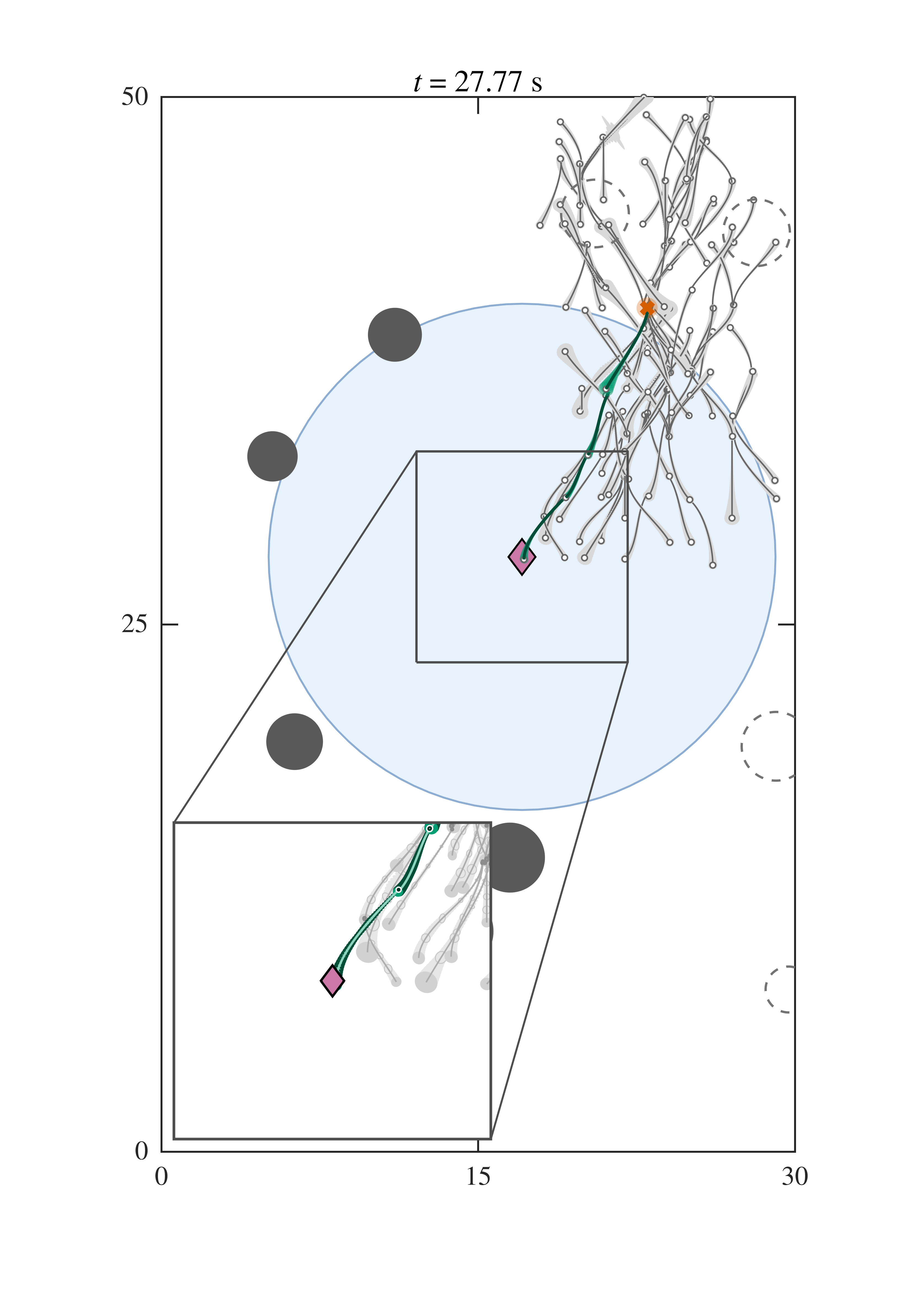}
    \label{fig:forest_t3}
  \end{subfigure}\hfill
  \begin{subfigure}[t]{0.245\textwidth}
    \centering
    \includegraphics[trim=1cm 1cm 1cm 0.65cm, clip, width=\textwidth]{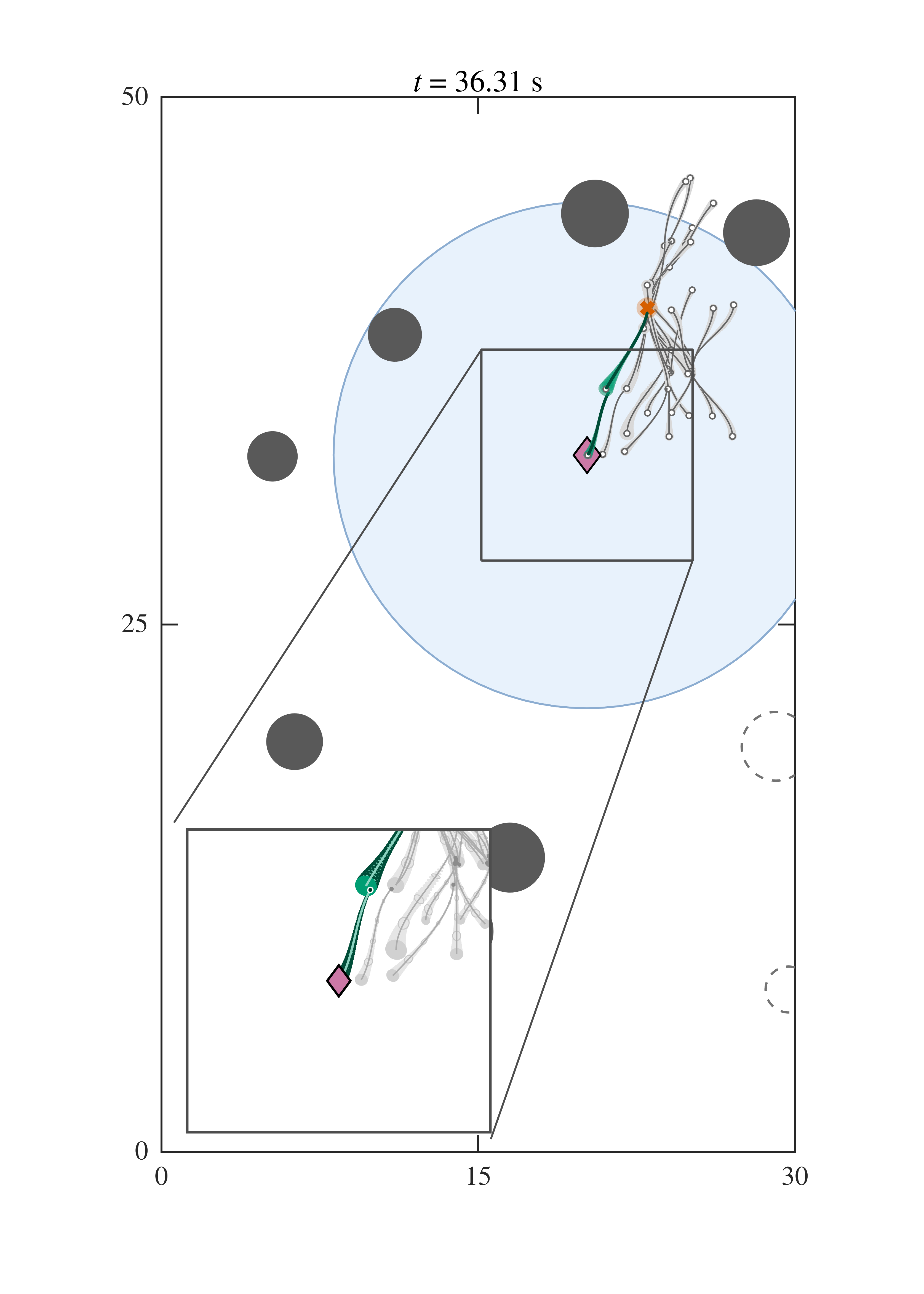}
    \label{fig:forest_t4}
  \end{subfigure}
  \caption{\manuscriptRevisions{Time instances (progressing left to right) of a robot (diamond) with unicycle dynamics and finite sensing horizon (light blue) running Algorithm~\ref{algo:main_algorithm} in a $30$\,m\,$\times$\,$50$\,m forest environment. Perceived obstacles are in dark gray, whereas dashed outlines mark obstacles not yet sensed. The solution funnel-path to the goal (cross) is shown in green and the minimum-cost tree of funnels rooted at goal is represented in light gray. Note that the funnels are projected down to $p_x$--\,$p_y$ subspace for visualization.}}
  \label{fig:unicycle_results_forest}
\end{figure*}

\textbf{\manuscriptRevisions{1. Road environment:}}
\manuscriptRevisions{We consider a $5$-lane road as shown in Figure \ref{fig:unicycle_results_road}. The motion planning task is to traverse $65$\,m along $y$-direction while avoiding collision with other vehicles on the road. The number of vehicle-obstacles within that stretch of the road are varied from values $\{5, 7, 9, 11\}$ and are spawned at random. The ego vehicle (our robot system) senses other vehicles when they are within its sensing radius of $12$\,m. Starting from a random lane, the ego vehicle needs to shift lanes to avoid other vehicles in order to reach its goal.} 

\manuscriptRevisions{For this planning task we used funnels from the precomputed library in \figref{fig:library_unicycle}--left that had initial and final orientations as $\theta_i = \theta_f = \pi/2$, that is, robot (vehicle) facing North at initial and final state. We ran $400$ trials of \algoref{algo:main_algorithm}, and found our motion planner to successfully navigate the ground vehicle to the goal in $378$ runs ($94.50\%$ success rate). \figref{fig:unicycle_results_road} shows time-instances of motion plan executed by the vehicle in one such successful trial.}


\textbf{\manuscriptRevisions{2. Forest workspace:}}
\manuscriptRevisions{We consider a workspace of dimensions $30$\,m\,$\times$\,$50$\,m with circular obstacles of diameters in the range of [$2$,\,$4$]\,m and at random locations (see \figref{fig:unicycle_results_forest}). We vary the number of obstacles from values: $\{5, 10, 15\}$ and set the robot-sensing radius to be $12$\,m. The robot starts at the bottom of the workspace and has to move northbound towards the goal location at the top. 
%
Goal region is defined to be a ball of radius $0.2$\,m centered at the goal position. The start and goal orientations are both $\pi/2.$} 

\manuscriptRevisions{We used funnels from the library in \figref{fig:library_unicycle}--right to run $300$ trials of PiP-X (\algoref{algo:main_algorithm}) with randomized obstacle locations and sizes in each trial, and found the algorithm to successfully navigate the ground vehicle to the goal region in $279$ runs ($93.0\%$ success rate). We empirically remark that our proposed motion replanner is able to rewire funnel-paths on-the-fly while avoiding obstacles and mostly succeeds in navigating to the goal region. One such successful trial is illustrated in \figref{fig:unicycle_results_forest}.}




\subsection{Quadrotor}
\label{subsec:quadrotor_results}
We test our approach on a simulated quadrotor UAV flying through environments with dynamically varying obstacle-space. We demonstrate the relevance of invariant sets, and empirically validate completeness and correctness of the algorithm. This subsection begins by describing the dynamics model of a quadrotor, and later discusses the simulation experiments with implementation details.

\subsubsection{System Dynamics \& Planning Task:}
\label{subsec:quad_dynamics}
The equations of motion of the quadrotor UAV are derived using Newton-Euler formulation \citep{Garcia.etal.Springer06, Jaffar.etal.ICC19}. \manuscriptRevisions{The system states are considered to be translational position and velocities, orientation in terms of Euler angles, and body angular rates: $\stateVector = [p_x,\, p_y,\, p_z,\, v_x,\, v_y,\, v_z,\, \phi,\, \theta,\, \psi,\, p,\, q,\, r]^{\top} \in \mathbb{R}^{12}$. Inputs to the quadrotor are total thrust $T$ and moments about the three axes, $\inputVector = [T,\, M_p,\, M_q,\, M_r]^{\top}$. The system dynamics are given by}
\manuscriptRevisions{
\begingroup
\fontsize{9.5}{11.5}\selectfont
\renewcommand{\arraystretch}{1.4}
\begin{equation}
    \dot{\stateVector} =\!
\begin{bmatrix}
\dot{p}_x \\
\dot{p}_y \\
\dot{p}_z \\
\dot{v}_x \\
\dot{v}_y \\
\dot{v}_z \\
\dot{\phi} \\
\dot{\theta} \\
\dot{\psi} \\
\dot{p} \\
\dot{q} \\
\dot{r}
\end{bmatrix}
=
\begin{bmatrix}
v_x \\
v_y \\
v_z \\
\frac{T}{m}\left(\cos\phi\,\sin\theta\,\cos\psi + \sin\phi\,\sin\psi\right) \\
\frac{T}{m}\left(\cos\phi\,\sin\theta\,\sin\psi - \sin\phi\,\cos\psi\right) \\
\frac{T}{m}\cos\phi\,\cos\theta - g \\
p + q\,\sin\phi\,\tan\theta + r\,\cos\phi\,\tan\theta \\
q\,\cos\phi - r\,\sin\phi \\
\frac{q\,\sin\phi + r\,\cos\phi}{\cos\theta} \\
\frac{M_p + (J_{yy} - J_{zz})\,q\,r}{J_{xx}} \\
\frac{M_q + (J_{zz} - J_{xx})\,p\,r}{J_{yy}} \\
\frac{M_r + (J_{xx} - J_{yy})\,p\,q}{J_{zz}}
\end{bmatrix}\!,
\label{eq:quad_dynamics}
\end{equation}
\endgroup
where $m$ is the quadrotor mass and $\mathbf{J} = \text{diag}(J_{xx}, J_{yy}, J_{zz})$ is the inertia matrix.}

\begin{figure*}[t]
  \centering
  \begin{subfigure}[t]{0.32\textwidth}
    \centering
    \includegraphics[trim=0.65cm 0.6cm 0.6cm 0.55cm, clip, width=\textwidth]{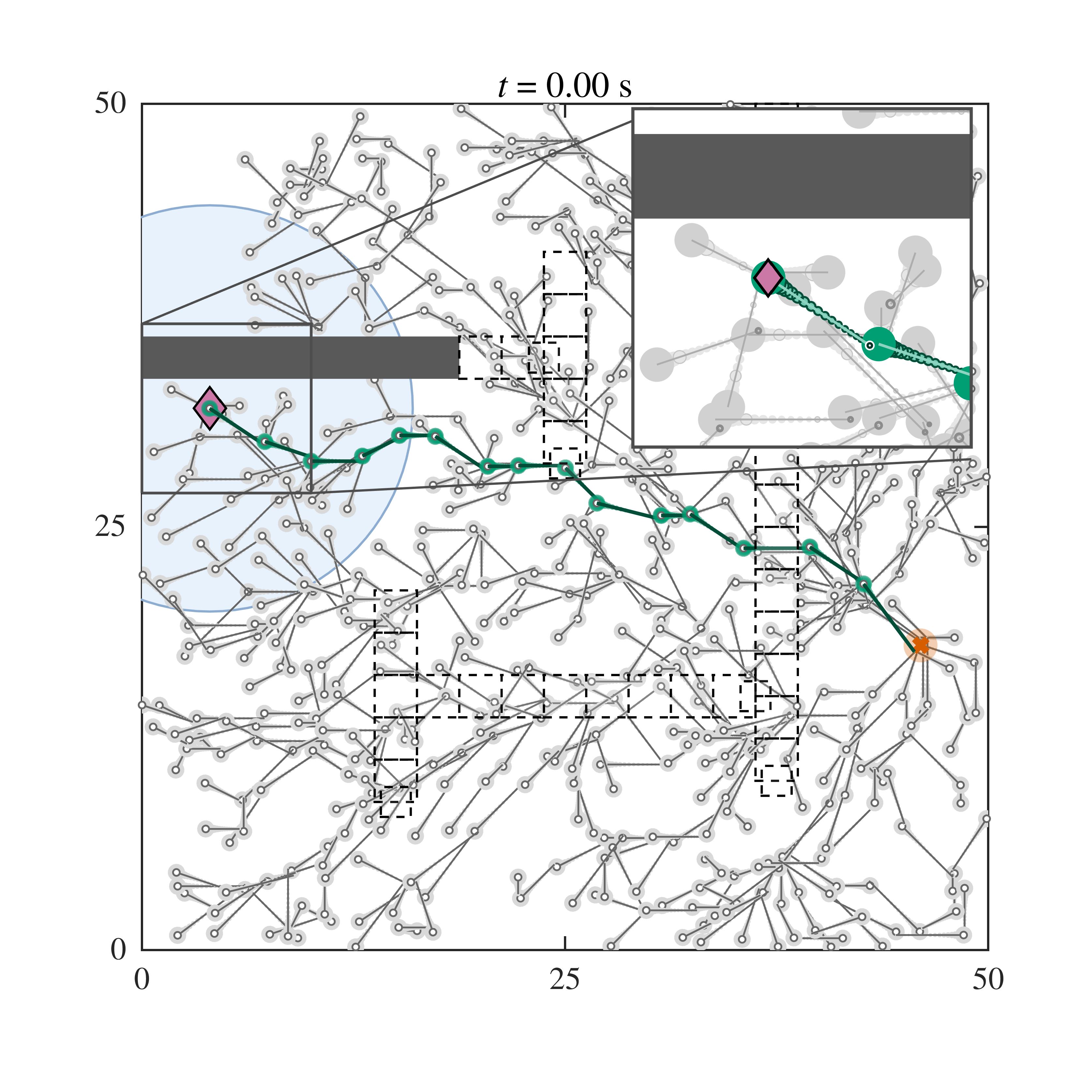}
  \end{subfigure}\hfill
  \begin{subfigure}[t]{0.32\textwidth}
    \centering
    \includegraphics[trim=0.65cm 0.6cm 0.6cm 0.55cm, clip, width=\textwidth]{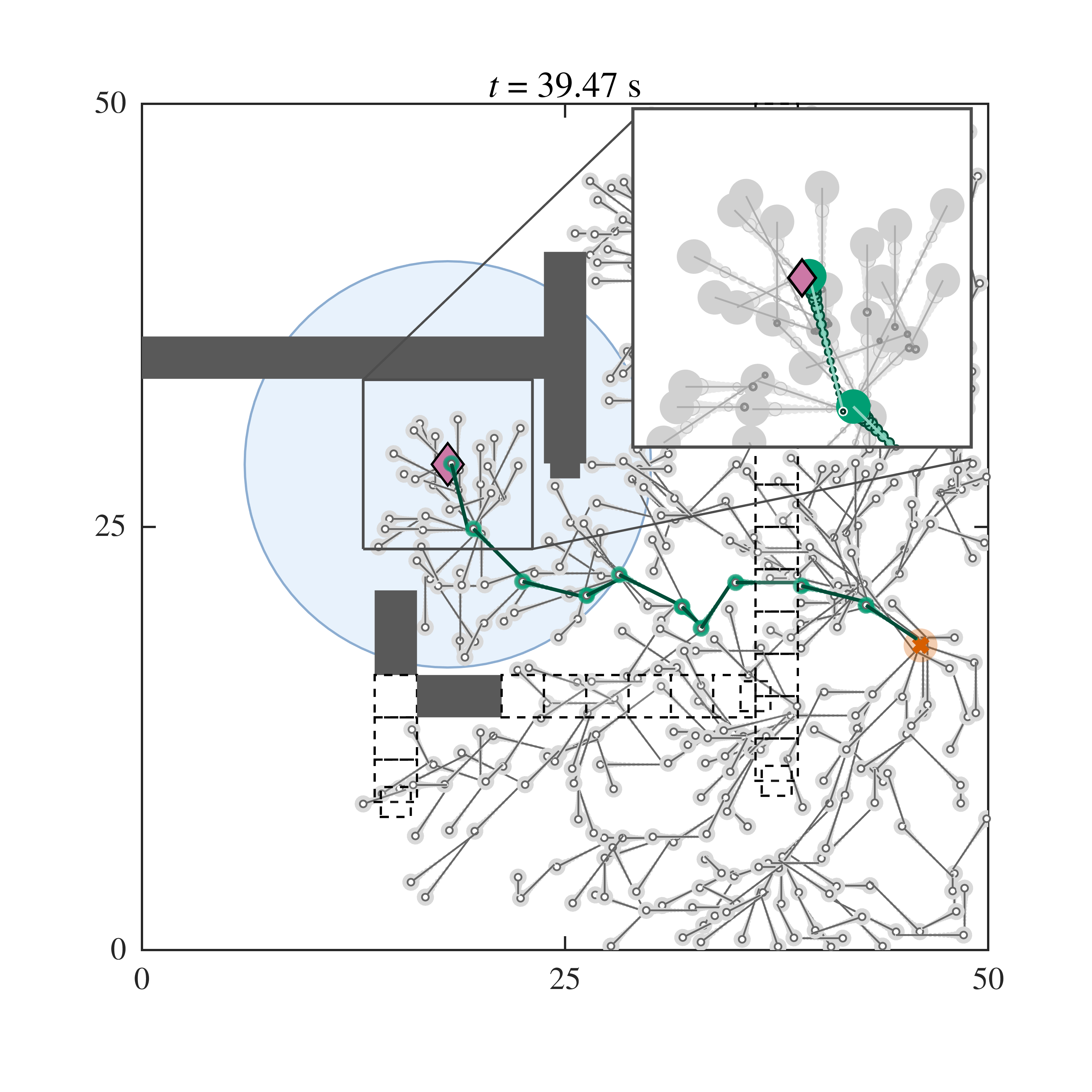}
  \end{subfigure}\hfill
  \begin{subfigure}[t]{0.32\textwidth}
    \centering
    \includegraphics[trim=0.65cm 0.6cm 0.6cm 0.55cm, clip, width=\textwidth]{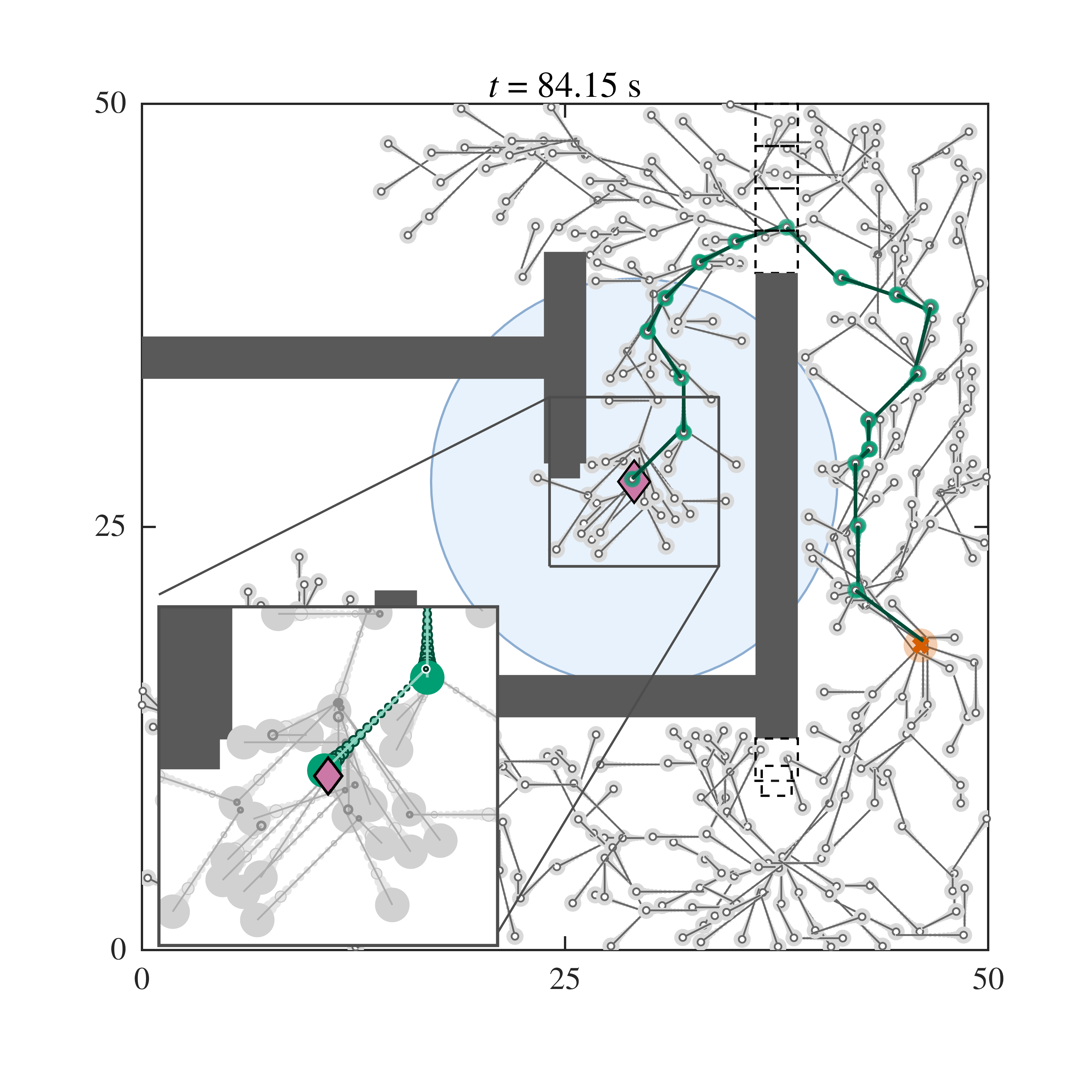}
  \end{subfigure}

  \medskip
  \begin{subfigure}[t]{0.32\textwidth}
    \centering
    \includegraphics[trim=0.65cm 0.6cm 0.6cm 0.55cm, clip, width=\textwidth]{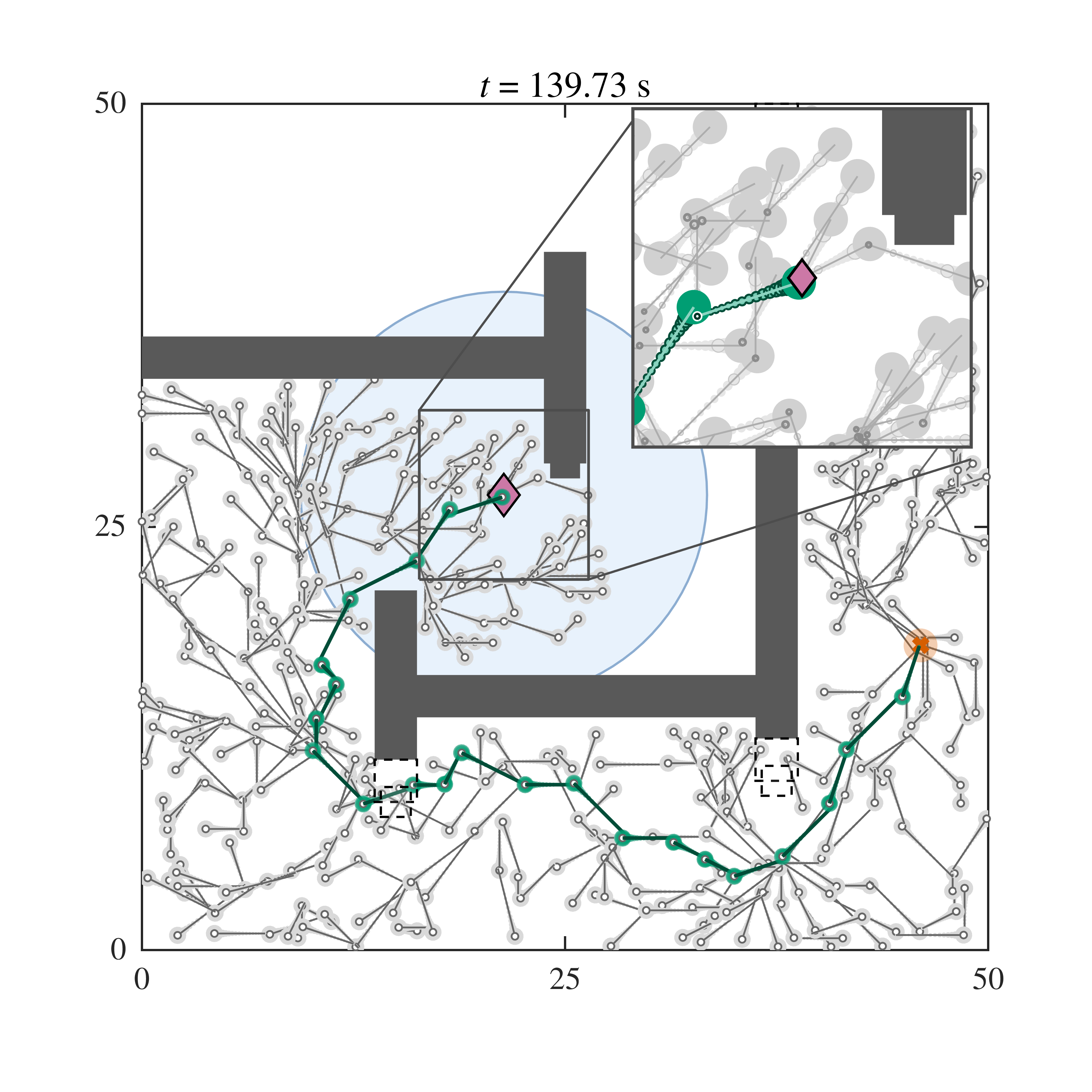}
  \end{subfigure}\hfill
  \begin{subfigure}[t]{0.32\textwidth}
    \centering
    \includegraphics[trim=0.65cm 0.6cm 0.6cm 0.55cm, clip, width=\textwidth]{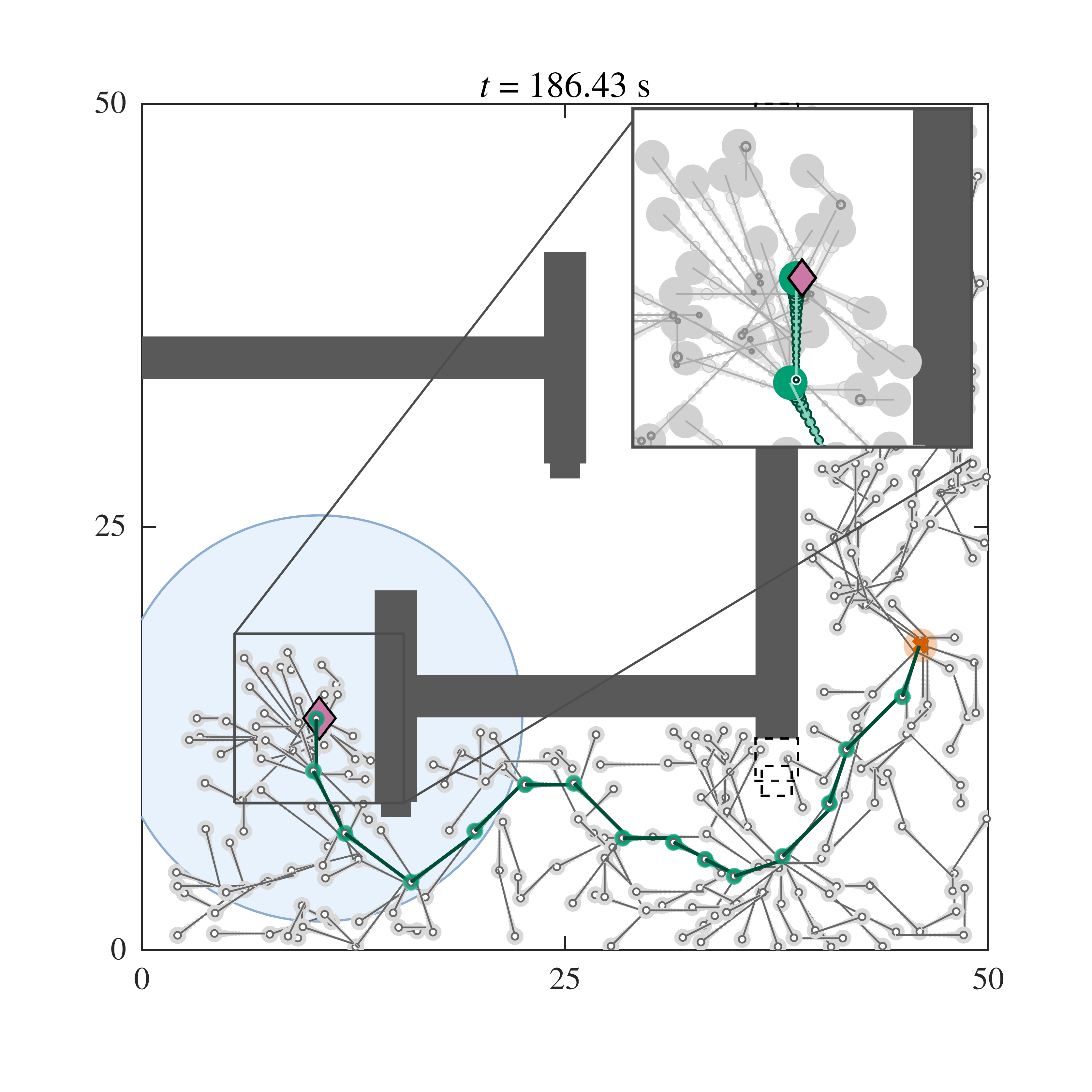}
  \end{subfigure}\hfill
  \begin{subfigure}[t]{0.32\textwidth}
    \centering
    \includegraphics[trim=0.65cm 0.6cm 0.6cm 0.55cm, clip, width=\textwidth]{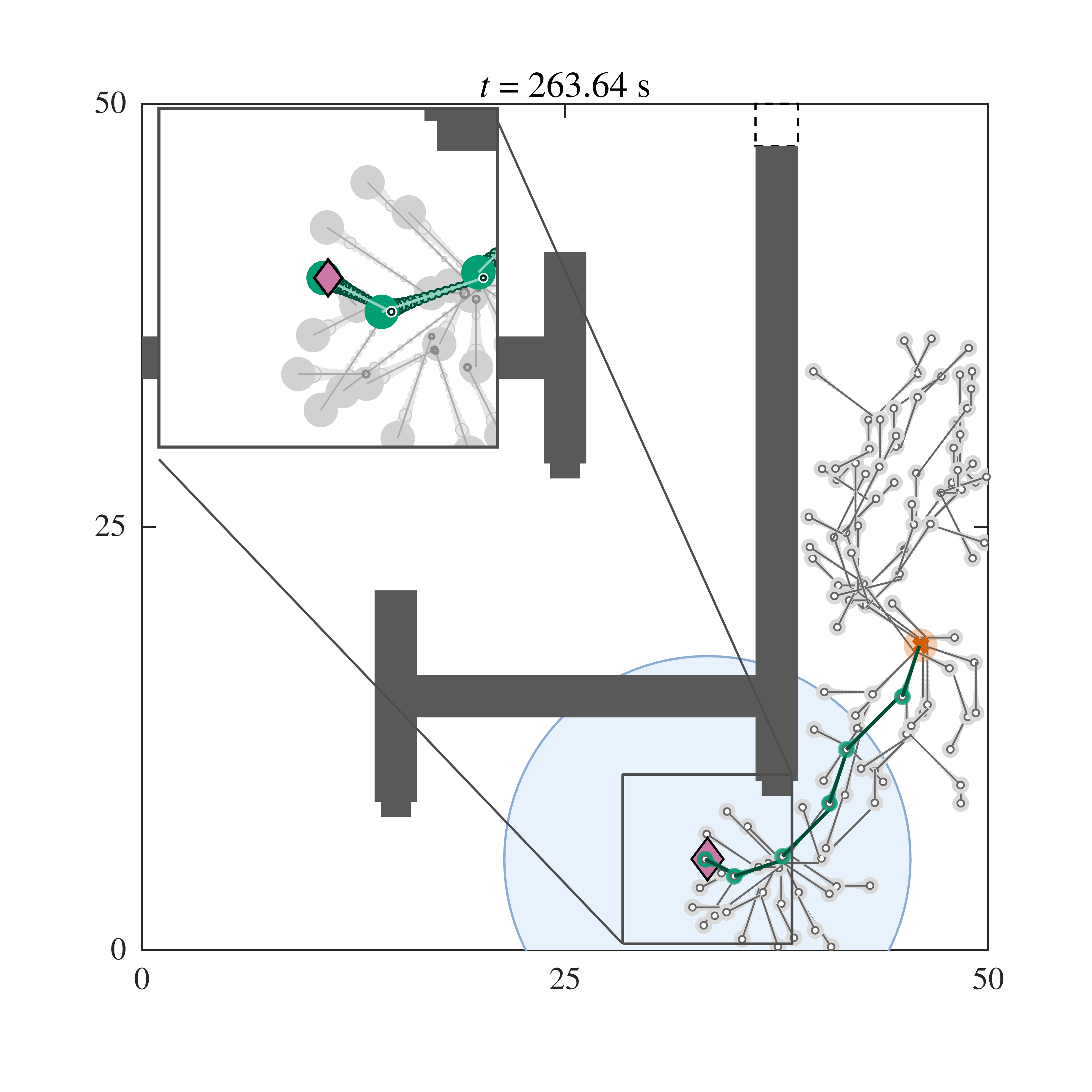}
  \end{subfigure}
  \caption{\manuscriptRevisions{Time history of PiP-X guiding a quadrotor through a $50$\,m\,$\times$\,$50$\,m maze from the start (right) to the goal (orange cross, left); panel titles indicate the elapsed time $t$. The quadrotor (diamond) senses walls (dark gray) within its sensor radius (light blue). Dashed outlines mark obstacle walls not yet sensed. The minimum-cost tree of funnel edges rooted at the goal is shown in light gray; green shows the current funnel-path from the quadrotor to the goal, rewired as new walls are sensed. Insets magnify the funnel-tree and funnel-path near the robot --- each funnel outlet lies within the inlet of the subsequent funnel. Trajectories and funnels are projected onto the $(p_x, p_y)$ subspace for visualization.}} 
  \label{fig:quad_maze_sense_results}
\end{figure*}

\manuscriptRevisions{The motion planning task is to fly at a set altitude $p_z = H$ from a user-specified start location to a goal region in the \mbox{$p_x$--$p_y$} space. Therefore, we consider the translational position as configurations \mbox{$q := (p_x,\, p_y,\, p_z) \in \config \subseteq \mathbb{R}^3$}, whereas the state space is 12D, \mbox{$\stateVector \in \mathcal{S} \subseteq \mathbb{R}^9 \times \mathcal{SO}(3)$}.
Owing to a reduced 2.5D workspace,
the sampling is in $\mathbb{R}^2$, and it suffices to check for possible collisions in a 2D plane between ellipses and obstacles.}

\subsubsection{Experimental setup:} 

\manuscriptRevisions{For this planning task, a library of funnels is appropriately pre-constructed; starting from rest at $q_0 = (0, 0, H)$, we consider different ($p_x$, $p_y$) setpoints lying within an $\epsilon$-neighborhood centered at origin with $p_z = H$ (see \figref{fig:funnel_library}). The invariant set certificates around the nominal trajectory are computed using Lyapunov theory and SOS-based method described in \secref{subsec:funnel_computation}. The SOS program in \eqref{eq:SOS_optimization_problem} is parsed and converted to an SDP using SOSTOOLS \citep{SOSTOOLS} and solved using Mosek \citep{MOSEK}.} \manuscriptRevisions{Nominal trajectory generation via nonlinear program (NLP) in \eqref{eq:nominal_trajectory_optimization} is solved using YALMIP~\citep{YALMIP} + IPOPT~\citep{IPOPT}. We use MATLAB's Symbolic Math toolbox to derive the Taylor-series polynomial approximation of the deviation dynamics~\eqref{eq:deviation_dynamics_approximated}.}


\manuscriptRevisions{Each funnel in the library is characterized by a key-identifier based on the end position $(p_x, p_y)$, nominal trajectory and corresponding nominal control inputs, TVLQR feedback gains, and ellipsoidal invariant sets (all time-discretized within a finite-time horizon). 
From system dynamics in \eqref{eq:quad_dynamics}, it is worth noting that translation position (and configuration by definition) are cyclic states; see \eref{eq:noncyclic_states}. This makes the online replanning problem tractable to solve with a finite number of pre-computed funnels.}

Using the \mbox{funnel library} as in \figref{fig:library_quadrotor}, Algorithm~\ref{algo:main_algorithm} is tested in two different 2D environments, \textit{random forest} and \textit{maze}, with various types of \manuscriptRevisions{obstacle space dynamicity}. All the computations are performed on a workstation with a 6-core, 2.6GHz Intel CPU and 32GB RAM.
\manuscriptRevisions{We provide implementation code\footnote{\href{https://github.com/khalid2696/pipx-revisited}{\texttt{github.com/khalid2696/pipx-revisited}}} of our algorithm, PiP-X for three systems: unicycle, cart-pole, and quadrotor, and present an open-source package\footnote{\href{https://github.com/khalid2696/computeSOSFunnels}{\texttt{github.com/khalid2696/computeSOSFunnels}}} to compute funnels using SOS programming.}

\begin{figure*}[t]
    \centering
    \includegraphics[width=0.9\textwidth]{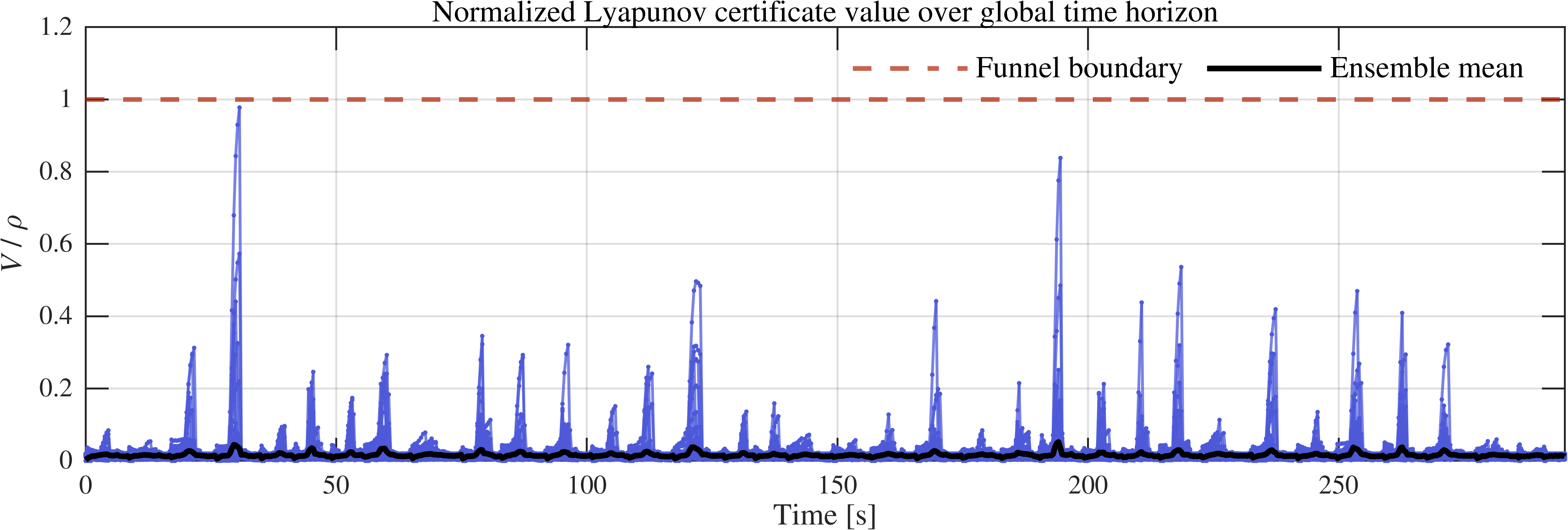}
    \caption{\manuscriptRevisions{Normalized Lyapunov function value, $(\mathbf{x} - \mathbf{x}_{nom})^\top \mathbf{P} (\mathbf{x} - \mathbf{x}_{nom})/\rho$ of the quadrotor system simulated with bounded state perturbations while traversing in a maze workspace. Using the solution funnel-path given by the algorithm, function values at knot points are obtained from $100$ randomized trajectory rollouts with $5$ bounded perturbations per funnel-edge.}}
    \label{fig:results_lyapunov_function_value}
\end{figure*}

\subsubsection{Monte Carlo trials:}
\label{sec:monte_carlo_trials}

A sample run of PiP-X in a user-defined maze environment is shown in \figref{fig:quad_maze_sense_results}. The robot perceives obstacle-walls of the maze within a finite sensing radius and updates its \manuscriptRevisions{solution funnel-paths} accordingly.  

\manuscriptRevisions{To empirically verify set invariance, we input the solution funnel-paths to the dynamics simulator and inject bounded state perturbations, and analyze the system's actual trajectory. We observe that the trajectory of the system lies within the solution funnel-path throughout the course of its traversal, as evidenced by the normalized Lyapunov function value, \eqref{eq:quadratic_Lyapunov_function}--\eqref{eq:invariant_set_certificates} (see \figref{fig:results_lyapunov_function_value}). We observe that the state trajectories stay within the funnel boundary ($V \leq \rho$) till the quadrotor reaches the goal region. The peaks in the Lyapunov function value occur due to the injected perturbations or in the outlet/inlet handoff times between subsequent (composable) funnel-edges in the solution funnel-path.}


\manuscriptRevisions{Using Monte Carlo trials, we test our algorithm's performance in two different kinds of environments --- (i) initially unknown and (ii) dynamically changing --- forest and maze, with randomized obstacles and start/goal conditions. We consider algorithm success and length of traversed trajectory as the performance metrics. Algorithm failure is defined to be its inability to compute a feasible motion plan within a user-defined idleness timeout $T_I$ (Line~\ref{algoline:online_phase_start}, \algoref{algo:main_algorithm}) or any collision with an obstacle.} 

\textbf{1. Initially unknown forest with finite robot-sensing:} 
We consider a 2D workspace of dimensions $50$\,m\,$\times$\,$50$\,m with circular obstacles of radii in the range of [$2$,\,$4$]\,m at randomized locations (see \figref{fig:graph_representation_of_funnel_network}-c). The sensing radius of the quadrotor is $12$ m. Each scenario is characterized by the number of tree-obstacles $N_{t}$ present in the environment. In each scenario, we randomize the start-goal configurations and obstacle locations. The start and goal locations are spaced out $40$ m diametrically apart for uniformity while analyzing performance. 

\begin{figure}[t]
    \centering
    \includegraphics[width=\columnwidth]{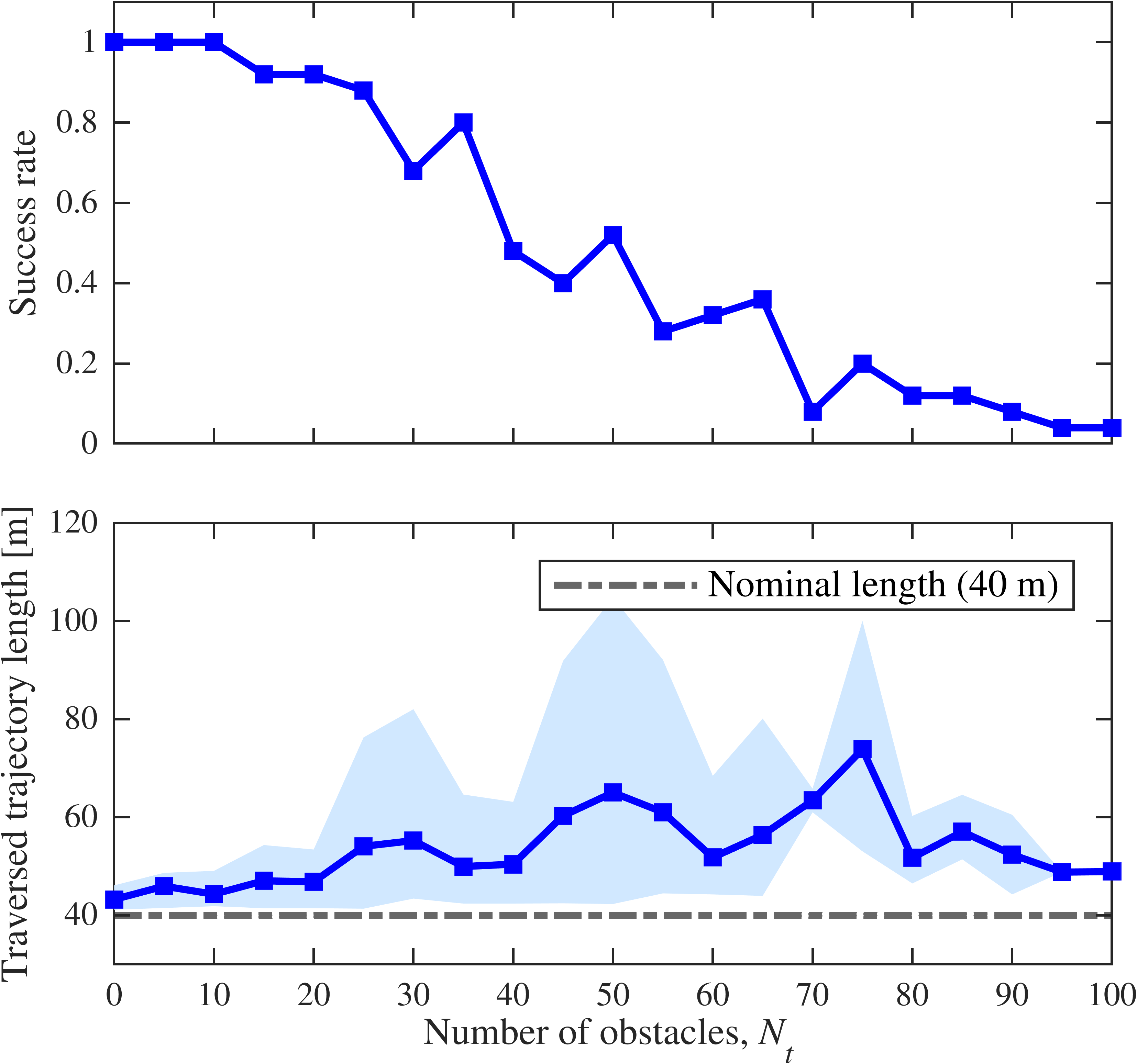}
    \caption{\manuscriptRevisions{Unknown forest environment with finite sensing: (top) success rate, (bottom) mean and (0.1, 0.9) quantiles of traversed trajectory length, across $25$ trials of each scenario. For numerical context, $N_t = 100$ corresponds to $\sim40\%$ obstacle density (ratio of obstacle space volume to that of workspace).}}
    \label{fig:results_forest_sensing}
\end{figure}

\manuscriptRevisions{The number of obstacles $N_{t}$ is varied from $0$ to $100$ in increments of five. We ran $25$ different trials in each scenario, reporting success rate, and mean and quantiles of traversed trajectory length (see \figref{fig:results_forest_sensing}).} Note that if there were no obstacles and the robot is holonomic, the nominal trajectory length would be $40$\,m.

We observe that the algorithm has $100\%$ success rate until \manuscriptRevisions{$N_t = 10$ ($\sim5\%$ of workspace being occupied by obstacles)}. After that, the success rate drops from $1$ to $0$ as $N_t$ increases. The algorithm almost completely fails for \manuscriptRevisions{$N_t \geq 95$, which approximately translates to $39\%$} of workspace covered with obstacles. As expected, path length increases with number of obstacles until we start encountering algorithm failure --- wherein a few successful trials skew the average traversed trajectory length.

\begin{table*}[!b]
    \centering
    \begin{tabular}{l c c c c c c c c c}
         \hline \textbf{$\#$ configurations sampled} & $25$ & $50$ & $100$ & $150$ & $200$ & $250$ & $300$ & $350$ & $400$\\ 
         
         
         \textbf{Median computation time [s]} & $0.172$ & $0.544$ & $2.006$ & $4.979$ & $9.347$ & $15.697$ & $25.475$ & $38.586$ & $55.260$ \\ 
         \hline
    \end{tabular} \vspace{0.2cm}
    \caption{\manuscriptRevisions{Computation times of funnel roadmap construction phase (lines \ref{algoline:offline}$-$\ref{algoline:end_offline} of \algoref{algo:main_algorithm}, PiP-X). Each median value obtained from $100$ different Monte Carlo trials in a random forest workspace.}}
    \label{table:runtime}
\end{table*}

\textbf{2. Random forest with dynamic obstacles:}
Similar to the previous workspace, this environment is such that obstacles are deleted and added at random, emulating a dynamic space. The changes occur anywhere in the workspace and the robot is capable of sensing all those changes. \manuscriptRevisions{We characterize a workspace scenario through} number of obstacles $N_t$ and change-percentage $C$. For example, $C = 20\%$ in a workspace with $N_t = 55$ implies $11$ pre-existing obstacles are removed and $11$ new ones are added, changing locations and sizes. $C = 0\%$ trivially refers to a static environment.

\begin{figure}[t]
    \centering
    \includegraphics[width=0.95\columnwidth]{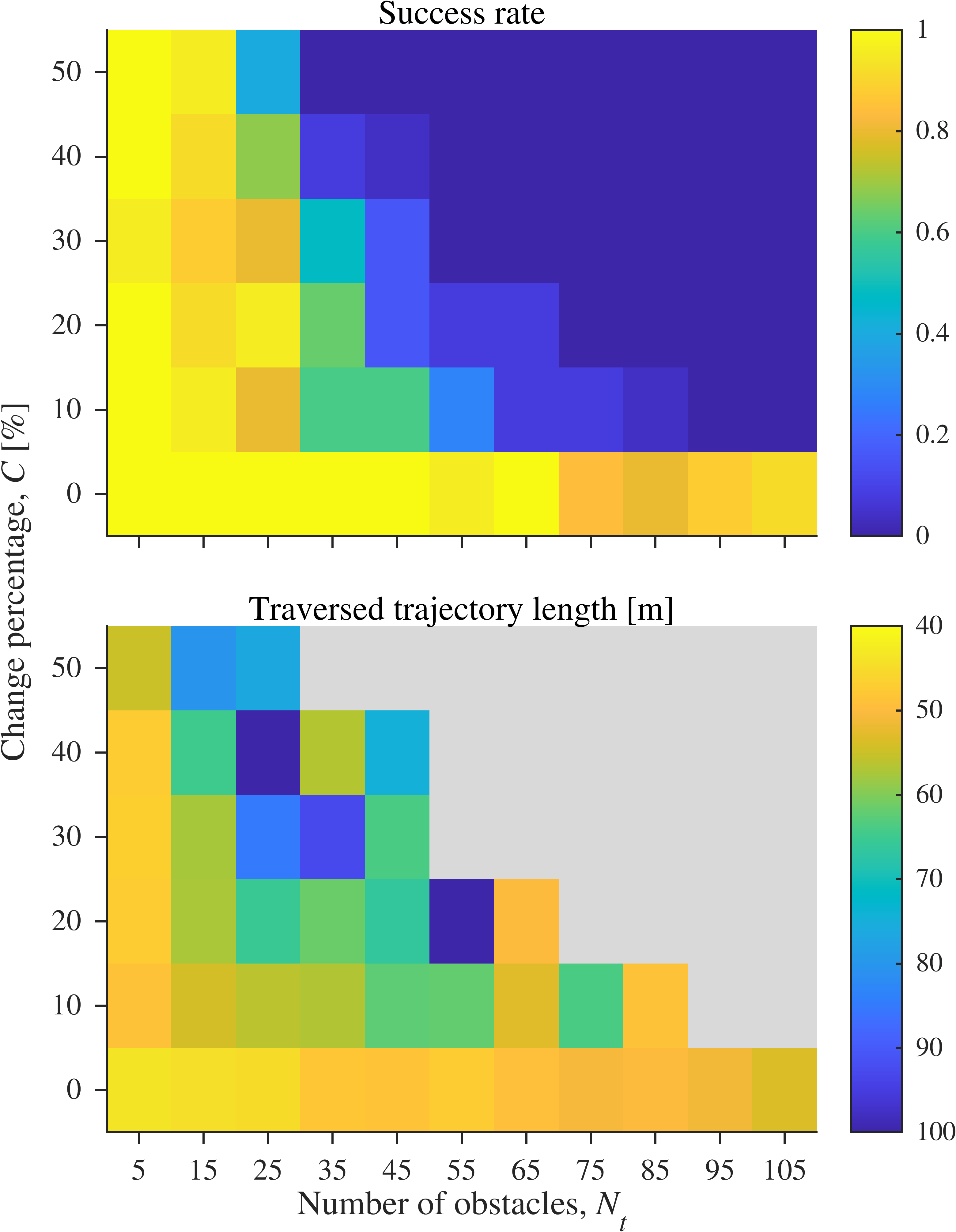}
    \caption{\manuscriptRevisions{Performance in forest environment with dynamic obstacles: mean values from $25$ trials of each scenario. In both panels, lighter (yellow) cells indicate better performance: higher success rate (top) and shorter traversed trajectory length (bottom). Trajectory length is averaged over successful trials only; gray cells denote scenarios with no successful trial. Trajectory lengths above $100$\,m are shown at the darkest color (blue).}}
    \label{fig:results_forest_dynamic}
\end{figure}

\manuscriptRevisions{We vary $N_t$ in the range [$5$, $105$] in increments of $10$. The change-percentage $C$ is varied from $0$ to $50$ in steps of $10$. In each scenario,} we run $25$ trials (different start/goal configurations) and report success rate and mean of traversed trajectory length in the form of heatmaps, see \figref{fig:results_forest_dynamic}.

\manuscriptRevisions{We observe that algorithm failure and average length of traversed trajectory increase with either increasing number of obstacles: $N_t \geq 55$ ($\sim25\%$ of workspace being occupied by obstacles), or higher level of changes: \mbox{$C \geq 30\%$}. It completely fails when the environment is densely filled with obstacles or is highly dynamic (upper right in \figref{fig:results_forest_dynamic}, top).}

\textbf{3. Initially unknown maze with finite robot-sensing:}
A maze environment with rectangular obstacle-walls is designed in a two-dimensional $50$\,m\,$\times$\,$50$\,m workspace, similar to the one in \figref{fig:quad_maze_sense_results}. The robot senses the walls within a finite radius of $12$ m.
\manuscriptRevisions{We consider $250$ different scenarios of start/goal configurations to empirically validate \algoref{algo:main_algorithm}'s performance.
We observe that our algorithm is always capable of computing an initial motion plan, and almost always replan on-the-fly as new obstacle-walls are perceived, resulting in a $80.80\%$ success rate across $250$ different trials.}

\textbf{4. Initially unknown maze with dynamic changes:} 
\manuscriptRevisions{In an unknown maze environment we incorporate `{windows}' in the obstacle walls that can open (obstacle deletion) or close (obstacle addition) at random, emulating a dynamic setup. We consider the proportion of window length to wall length to be $\sim\!25\%$. The sensed windows switch between two modes --- open (inactive obstacle) and closed (active obstacle) --- at random, modulated by change-percentage $C$.} 

\manuscriptRevisions{The values of $C$ (knob for obstacle space dynamicity) we consider are $25\%$, $50\%$, and $75\%$. For each different $C$, we run $100$ trials in different scenarios of start/goal configurations. The average success rates from different Monte Carlo runs for each change-percentage value are: $C = 25\%$ -- 0.86, $C = 50\%$ -- 0.89, $C = 75\%$ -- 1.00}.

\manuscriptRevisions{These results are counter-intuitive when compared to the dynamic forest environment, where success degraded with increasing dynamicity. The difference stems from workspace structure: maze failures arise largely from the planner being unable to route around long obstacle-walls near the workspace boundary, and a higher change-percentage opens (and closes) more windows in those walls. Obstacle changes in an unstructured random forest fragment a previously connected free space, whereas in the maze they open new passages through otherwise impassable walls.}

\subsection{Discussion}
\label{subsec:discussions}
As a general observation \manuscriptRevisions{from all Monte Carlo simulations, almost all algorithm} failures are due to \textit{idleness} timeouts $T_I$, implying the algorithm's inability to identify and report that a solution path does not exist, as is with the case of all \mbox{sampling-based} motion planning techniques \manuscriptRevisions{--- \textit{probabilistic completeness}}. Another common reason for failure is the algorithm's inability to fit a volumetric region of space in narrow gaps, especially in densely cluttered environments. In scenarios with highly dynamic obstacles, an obstacle is more probable to appear on the traversing funnel-edge, inevitably leading to a collision with it. \manuscriptRevisions{For the following computation time and comparison studies, we use the simulated 6DOF quadrotor system in a forest and maze environment.} 

\subsubsection{Computation time analysis:}
The various modules of the online phase \algomultilineref{algoline:online_phase_start}{algoline:online_phase_end} in \algoref{algo:main_algorithm} \manuscriptRevisions{--- obstacle sensing, replanning, and robot motion --- have varying time complexities and hence are executed at different operating frequencies. We analyze the execution time} of the replanner (line \ref{algoline:replanning} of \algoref{algo:main_algorithm}) because that is the primary scope of this work. \manuscriptRevisions{In our (possibly unoptimized) implementation in MATLAB, the median computation time on a PC with 6-core, 2.6GHz CPU and 32GB RAM for each iteration of replanner in the maze environment is in the order of $16.78$\,ms (computed from $6850$ data points). This implies our replanner is capable of running at $\sim\!60$\,Hz nominally, comparable with \manuscriptRevisions{state-of-the-art} real-time planners.}


The frequency of the online replanner varies with density of obstacles in the workspace. More the obstacle-space changes, either due to sensing new obstacles, obstacles moving, or appearing/disappearing, greater the graph-rewiring requirement. \manuscriptRevisions{To study this corelation, we increase the obstacle density in an initially unknown forest environment and analyze the replanning times (line \ref{algoline:replanning} of \algoref{algo:main_algorithm}). In a challenging scenario with $25\%$ obstacle density (\mbox{$N_t = 55$}), the median \mbox{replanning} compute time (from $441$ data points) we encountered is $6.26$\,ms (i.e., $159.74$\,Hz); \mbox{($0.1$, $0.9$)} quantiles were ($0.16$,\,$1104.39$)\,ms with \mbox{($0.25$, $0.75$)} quantiles being ($0.26$,\,$15.87$)\,ms.} 

\manuscriptRevisions{We also analyze the compute time required to iteratively build a roadmap of funnels and to compute the initial solution funnel-path in it (lines \ref{algoline:offline}$-$\ref{algoline:end_offline} of \algoref{algo:main_algorithm}). Table~\ref{table:runtime} reports how the median execution time scales with number of new configurations sampled and added to the funnel roadmap. We do not report the computation time of pre-calculating the funnel library since it depends on the underlying optimization toolkit and solver used, and is not the focus of this work.}

 



\subsubsection{Baseline comparison:}
\manuscriptRevisions{To highlight the benefits of feedback motion planning, we compare our algorithm with RRT$^{X}$ \citep{Otte.Frazzoli.RRTX16}, an online sampling-based \textit{geometric} planner in an unknown forest environment and in a maze workspace.} 
\manuscriptRevisions{In order to emphasize the relevance of certifying closed-loop stability by our proposed framework and feedback motion planning in general, while verifying the motion plans we inject bounded state perturbations at intermediate times. Even though disturbances are not explicitly considered in the system dynamics during funnel computation, invariant reachability set analysis presented in Section \ref{subsec:funnel_computation} quantifies system's robustness to initial-state perturbations. Note that, by design, RRT$^{X}$ outputs only open-loop motion plans.} 

\begin{figure}[t]
    \centering
    \includegraphics[width=\columnwidth]{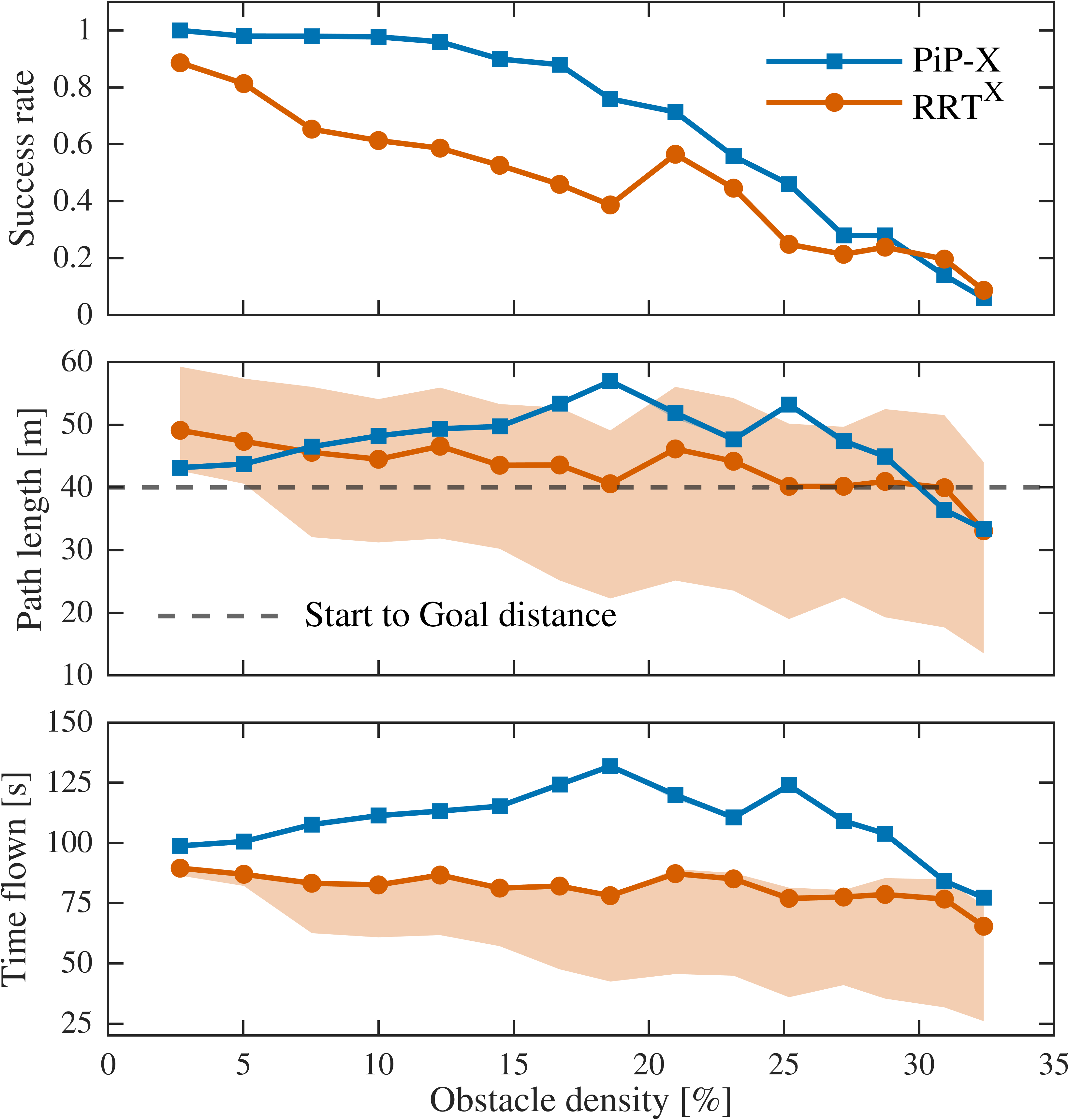}
    \caption{\manuscriptRevisions{PiP-X (ours) v/s RRT$^{X}$ \citep{Otte.Frazzoli.RRTX16} with bounded state perturbations in forest environment --- comparing success rate (top), distance and time flown by the quadrotor before colliding or freezing (middle and bottom, respectively). Obstacle density refers to the volume of obstacle space in proportion to the workspace. Median values (solid lines) and ($0.1$, $0.9$) quantiles (shaded bands) from $100$ trajectory rollouts, averaged across $50$ trials in each setting.}}
    \label{fig:baseline_comparison}
\end{figure}

\manuscriptRevisions{For the comparisons in forest environment, we vary the obstacle density (measured as a proportion of the workspace) and analyze how long both the motion planners, PiP-X and RRT$^{X}$, are able to fly the quadrotor safely without freezing or colliding with obstacles despite the injected state perturbations. As before, the start and goal locations are spaced $40$\,m apart. We run $50$ trials (different start/goal configurations) for each obstacle density setting, with $100$ randomized rollouts of quadrotor dynamics \eqref{eq:quad_dynamics} in each trial. The results are illustrated in \figref{fig:baseline_comparison}.} 

\manuscriptRevisions{From $50$ trials in the maze workspace, we observe PiP-X has $71.54\%$ success rate, whereas RRT-X has $4.58\%$ success rate, averaged across $100$ trajectory rollouts with bounded state perturbations in each trial. Algorithm success is as defined previously: navigating through the maze without colliding with any obstacle walls and reaching the goal despite state perturbations. The median distance flown in the $xy$-plane till reaching the goal (success) or till a collision (failure) are: PiP-X -- $78.09$ ($78.03$, $79.93$)\,m and RRT-X -- $44.14$ ($28.12$, $53.24$)\,m. The values in parenthesis represent ($0.1$, $0.9$) quantiles in $100$ rollouts, averaged across $50$ trials.}

%


\manuscriptRevisions{We observe that PiP-X outperforms RRT$^{X}$ across both workspace types (forest and maze) and almost all settings (obstacle densities). This observation highlights the efficacy of feedback motion planning. Even if the size of obstacles had been inflated to increase safety, the fact that RRT$^{X}$ does not consider closed loop dynamics means that there are no guarantees the robot would have access to a controller capable of tracking the nominal trajectory. Whereas, \mbox{PiP-X} being a feedback motion planner, explicitly considers system dynamics and feedback controller performance/limitations, and computes kinodynamically feasible motion plans that are characterized by robustness certificates.}

\manuscriptRevisions{
\subsubsection{Limitations:}
We remark that our funnel-based feedback motion planning framework is limited by the offline stage --- the online planner is only as capable as the library of SOS-based funnels available to it. While this posed no difficulty for the unicycle and quadrotor systems considered in this section, the SOS program~\eqref{eq:SOS_optimization_problem} can become intractable to solve for high-dimensional systems such as dexterous robot arms or humanoids \citep{Ahmadi2014}, or difficult to initialize when the system traverses strongly nonlinear regions of the state space, as in the case of underactuated systems executing aggressive maneuvers. The next section discusses this bottleneck through an underactuated cart-pole example, and presents a hybrid approach in the spirit of volumetric set-based motion planning.} %

\section{\manuscriptRevisions{A Special Case Study: Cart-pole system}}
\label{sec:cart_pole_example}

\begin{figure}[t]
  \centering
  \includegraphics[width=\columnwidth]{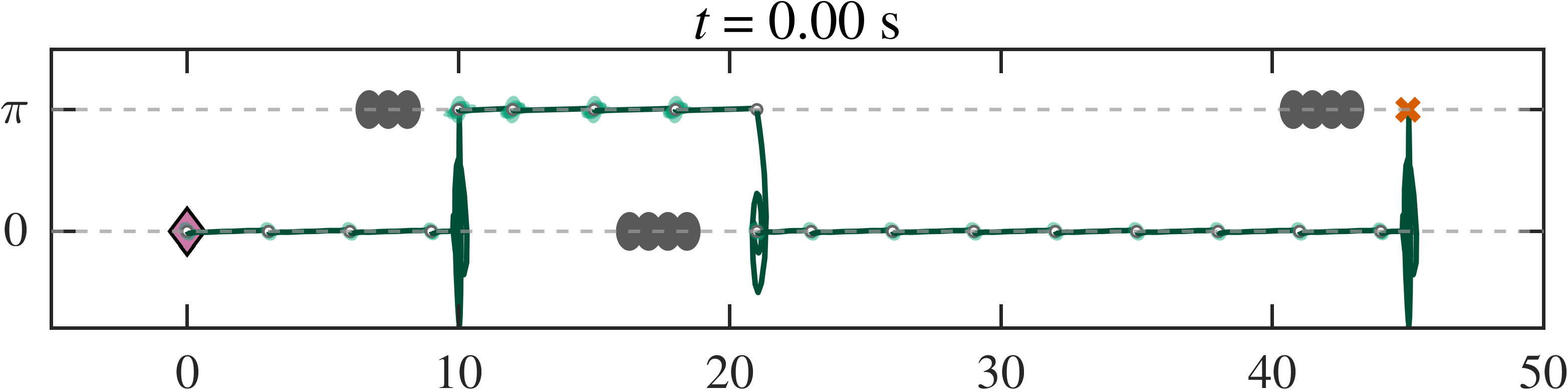}\par\vspace{3pt}
  \includegraphics[width=\columnwidth]{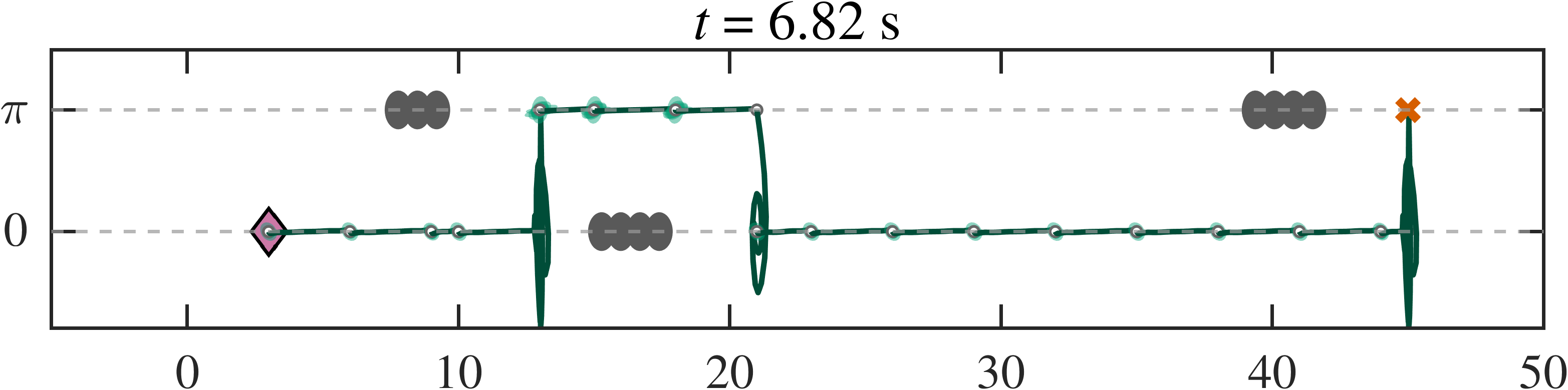}\par\vspace{3pt}
  \includegraphics[width=\columnwidth]{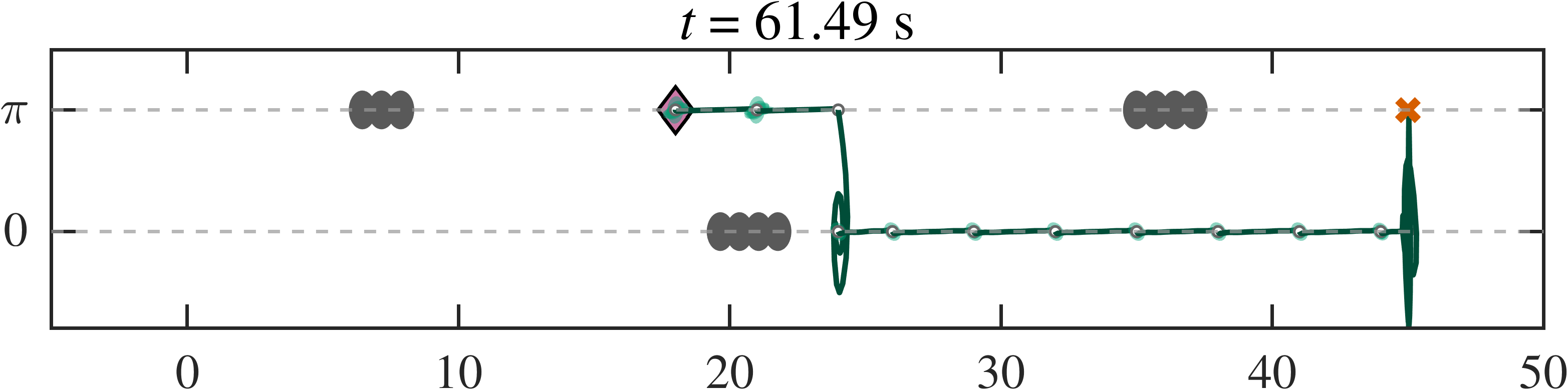}\par\vspace{3pt}
  \includegraphics[width=\columnwidth]{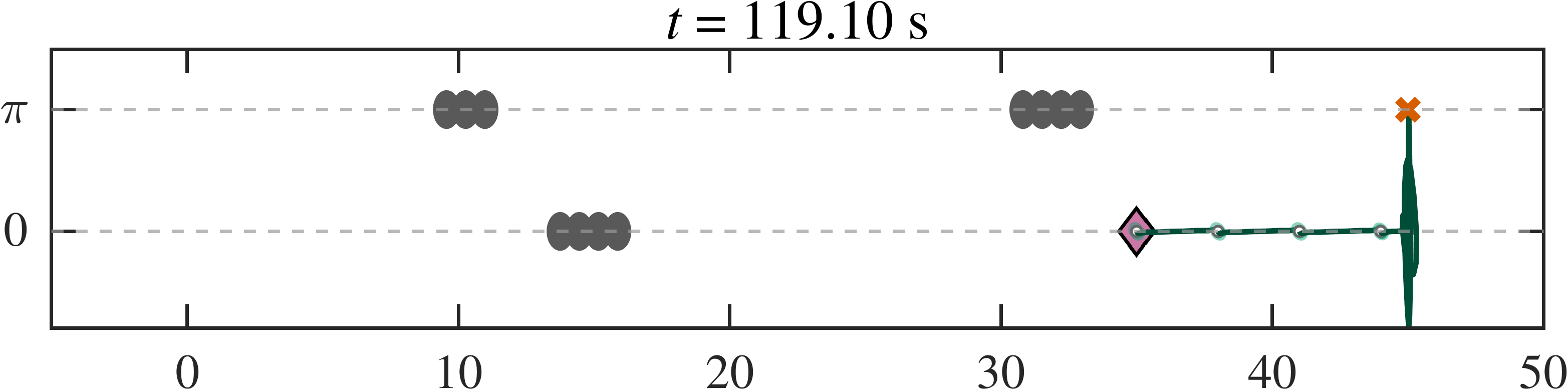}
  \caption{\manuscriptRevisions{Snapshots of PiP-X on a \mbox{cart-pole} among moving obstacles (dark gray), using the motion primitive library from \figref{fig:library_cartpole}; time increases from top to bottom. Funnels and trajectories are projected onto the $(p, \theta)$ plane, with cart position $p$ (m) on the horizontal axis and pole angle $\theta$ (rad) on the vertical axis. The \mbox{cart-pole} (diamond) starts from hanging configuration at origin ($p=0$, $\theta=0$) and must reach the upright goal (cross) at $p = 45$\,m. The solution funnel-path (green) gets rewired to avoid the dynamic obstacles.}} 
  \label{fig:cart_pole_results}
\end{figure}

\manuscriptRevisions{
The cart-pole, or a pendulum on a mobile cart, is a canonical controls example because of its highly nonlinear dynamics and underactuation. We consider a planning scenario involving translation, \mbox{swing-up}, and \mbox{swing-down} maneuvers while avoiding moving obstacles (see \figref{fig:cart_pole_results}). The state space is 4D, with the system states being cart's position and velocity, pole's angular position and velocity, \mbox{$\stateVector := [p \; v \; \theta \; \omega]^\top \in \mathbb{R}^3 \times \mathbb{S}^1$}. The control input is force on the cart along the $p$-direction, $u := F$. Under simplifying assumptions such as the absence of friction, the cart and pole being point masses, and the pendulum rod being massless, the nonlinear equations of motion are
\begingroup
\fontsize{9.5}{11.5}\selectfont
\begin{equation}
  \begin{bmatrix} \dot{p} \\[0.15cm] \dot{v} \\[0.15cm] \dot{\theta} \\[0.15cm] \dot{\omega} \end{bmatrix} = \begin{bmatrix} v \\ \mfrac{F + m\ell\omega^2 \sin \theta + mg \sin \theta \cos \theta}{M + m \sin^2 \theta} \\ \omega \\ \mfrac{-F \cos \theta - m\ell\omega^2 \sin \theta \cos \theta - (M + m) g \sin \theta}{\ell(M + m \sin^2 \theta)} \end{bmatrix},
    \label{eq:cart_pole_dynamics}
\end{equation}
\endgroup
where $M$ is the cart mass, $m$ and $\ell$ are the pole's mass and length, respectively, and $g$ is acceleration due to gravity. We consider \mbox{$\theta \in (-\pi, \: \pi]$ rad} and the force input is bounded as \mbox{$|F| \leq 10$ N}. The system parameters are \mbox{$M = 1$\,kg}, \mbox{$m = 0.1$\,kg}, \mbox{$\ell = 0.5$\,m}, \mbox{$g = 9.81$\,m/s$^2$}.}

\manuscriptRevisions{Unlike the systems considered in \secref{sec:numerical_results}, we were unable to certify the full motion plan with SOS-based funnels alone. We found the funnel computation approach of \secref{subsec:funnel_computation} inadequate for certifying invariance of the swing-up and swing-down maneuvers. Specifically, the pipeline breaks at the initialization of the bilinear alternation scheme (sequential convexification) of the SOS program~\eqref{eq:SOS_optimization_problem} --- we were unable to provide a feasible initial guess $(V_{\mathrm{guess}},\, \rho_{\mathrm{guess}})$ to warm-start the alternation procedure. We speculate that this is due to the closed-loop system transitioning through highly nonlinear regions of the state space during the swing maneuvers, or perhaps due to the conservatism introduced by the generalized \mbox{S-procedure} and SOS programming. Notably, the same approach succeeded for certifying translation maneuvers at both the top ($\theta_i = \theta_f = \pi$) and down ($\theta_i = \theta_f = 0$) levels, suggesting the difficulty is specific to the swing trajectories rather than to the cart-pole dynamics as such.}

\manuscriptRevisions{Our motion planning approach for this system is therefore hybrid. For translation at the top and down levels, we retain the SOS-based funnel library design of \secref{subsec:funnel_computation}. For the swing-up and swing-down transitions, we instead combine energy-shaping methods from the cart-pole literature \citep{spong1995,chung1995,astrom2000} with a local LQR-based attractor to synthesize switching control policies, in place of the decoupled design combining trajectory-optimization-based feedforward generation with TVLQR feedback controller synthesis. The resulting swing trajectories carry statistical reachability certificates obtained from dynamics rollouts rather than formal invariance guarantees. 
Such composition of heterogeneous trajectory classes (or funnels) for motion planning is in similar spirit to the maneuver automaton framework of \citet{Frazzoli.Dahleh.Feron.TRO05}, which composes plans from trim primitives and maneuvers.}

\manuscriptRevisions{For the swing maneuvers, using an energy error-based Lyapunov function
\begin{align}
\begin{split}
    &V = \tfrac{1}{2}\widetilde{E}^2 + \tfrac{\mu}{2}v^2,
  \qquad \mu > 0, \\
  &\widetilde{E} \triangleq E - E_r, \\
    &E \triangleq \tfrac{1}{2}m\ell^2\omega^2 - mg\ell\cos\theta,
    \label{eq:swing_Lyapunov_function}
\end{split}
\end{align}
where reference energy $E_r$ differs based on whether the task is swing-up ($E_r = mg\ell$) or swing-down ($E_r =-mg\ell$), we derive the swing control law:
\begingroup
\fontsize{9.5}{11}\selectfont
\begin{equation}
    u_{\mathrm{sw}} = k\,(m\ell\omega\cos\theta\widetilde{E} - \mu v)
    - m\sin\theta(\ell\omega^2 + g\cos\theta),
    \label{eq:swing_control_law}
\end{equation} 
\endgroup
for some gain $k>0$. The associated convergence properties of the closed-loop system follow from LaSalle's invariance principle \citep{spong2020, khalil2002}. Through this energy-based approach, we obtain convergence to the target energy level set ($\widetilde{E} \rightarrow 0$, $v \rightarrow 0$) in the cart velocity, pole angle and angular velocity, $(v,\theta,\omega)$ --- interestingly, the non-cyclic coordinates (see \eqref{eq:noncyclic_states} and the system dynamics in \eqref{eq:cart_pole_dynamics}). For the cart position $p$ we obtain only empirical guarantees from numerical studies, discussed below.} 

\manuscriptRevisions{To stabilize the closed-loop system at the terminal states (for swing-up, $\stateVector_f = [0, 0, \pi, 0]^\top$ and for swing-down, $\stateVector_f = [0, 0, 0, 0]^\top$), we synthesize a local LQR controller at the corresponding equilibrium point, serving as an attractor near the terminal state. We design the control switching condition --- from energy-based to LQR --- by defining a handoff region contained strictly within the certified region-of-attraction (ROA) of the LQR stabilizer, yielding an end-to-end (approximate) reachability guarantee from a compact set of initial states to the upright/downward equilibrium.}
\manuscriptRevisions{We direct readers to \citep{jaffar2026cartpole} for a more comprehensive discussion on reachability analysis of switched energy-based/LQR controller for cart-pole swing maneuvers.}

\manuscriptRevisions{Quantifying invariance in a probabilistic rather than deterministic sense has precedent: \citet{Steinhardt2012} combine supermartingale theory with SOS programming to upper-bound the probability that a nonlinear system leaves a specified region in finite time. In the same spirit, we quantify the approximation incurred by the empirically observed position bound $p_{\mathrm{bound}}$ using Hoeffding's inequality~\citep{hoeffding1963probability}.}  
\manuscriptRevisions{Let $\{\stateVector_0^{(i)}\}_{i=1}^N$ be i.i.d.\ uniform samples from a compact set of initial conditions $\mathcal{X}_0$. For each sample, we integrate the system dynamics~\eqref{eq:cart_pole_dynamics} under control law~\eqref{eq:swing_control_law}; each rollout $i$ is a Bernoulli trial with success defined as the cart position $p^{(i)}(t)$ remaining within $p_{\mathrm{bound}}$ for all $t \in [0, t_f]$. Define the empirical success rate
\begin{equation}
  \hat{s}_N := \frac{1}{N}\sum_{i=1}^{N}
    \mathbf{1}\!\left[\, \sup_{t \in [0,\, t_f]} \bigl|p^{(i)}(t)\bigr|
      \leq p_{\mathrm{bound}} \,\right].
\label{eq:bernoulli_success_rate}
\end{equation}
The one-sided Hoeffding inequality bounds the deviation of $\hat{s}_N$ from the true success probability $s^\star$:
$\Pr\bigl(\hat{s}_N - s^\star \geq \epsilon\bigr)
  \leq \exp(-2N\epsilon^2)$.
That is, $s^\star \geq \hat{s}_N - \epsilon$ with confidence $1-\delta$ for $\epsilon = \sqrt{\ln(1/\delta)/(2N)}$. In our numerical experiments, all $N = 5000$ rollouts satisfied the position bound: $\hat{s}_N = 1$, yielding $s^\star \geq 0.978$ with $99\%$ confidence ($\delta = 0.01$, $\epsilon \approx 0.022$).} 

\manuscriptRevisions{For the motion planning task (similar to \figref{fig:cart_pole_results}), we offline-compute a library of funnels and two swing trajectories to be used during the online planning stage (see \figref{fig:library_cartpole}). Using the SOS-based invariance certification method in \secref{subsec:funnel_computation}, we computed $6$ funnels for translation at the top ($\theta = \pi$): $\stateVector_i = [0, 0, \pi, 0]^\top$ and $\stateVector_f = [p_f, 0, \pi, 0]^\top$ where $p_f \in \{-3, -2, -1, 1, 2, 3\}$. Similarly, $6$ funnels were computed for translation at the down level ($\theta = 0$). The swing-up and swing-down trajectories along with their statistical reachability certificates are calculated using the energy-based control law~\eqref{eq:swing_control_law} and dynamics rollouts, respectively.}

\manuscriptRevisions{During online motion replanning, we use the pre-computed library of $12$ funnels and $2$ swing (transition) maneuvers in Algorithm~\ref{algo:main_algorithm}. Note that cart position $p$ is a cyclic coordinate, and while building the funnel roadmap and checking inter-composability of funnels, the funnels are translated along $p$ using a suitable shift operator $\Psi_c(\cdot)$.} 

\manuscriptRevisions{The workspace is boxed by \mbox{$p \in [-5, \: 50]$\,m}. We consider dynamic obstacles that move linearly at either top ($\theta = \pi$) or bottom ($\theta = 0$) as illustrated in \figref{fig:cart_pole_results}. The obstacles are considered to be circular with radius $1$\,m, and are capable of changing their velocities repeatedly at random: $|v_o| \in [1, 1.5]$\,m/s. We instantiate the workspace with $3$ obstacles that are randomly at top/bottom levels.} 

\manuscriptRevisions{The motion planning task is to reach a goal region around the upright configuration ($p = 45$, $\theta = \pi$) starting from hanging configuration ($p=0$, $\theta = 0$) while avoiding the moving obstacles. We ran $100$ randomized Monte Carlo trials and found the algorithm to succeed in $94$ of the trials ($94.0\%$ success rate). \figref{fig:cart_pole_results} illustrates snapshots of motion plan executed by the cart-pole in one such successful trial.}


\section{Conclusions}
\label{sec:conclusion}

This paper presents PiP-X, a novel sampling-based \textit{online} global feedback motion \textit{\mbox{replanning}} algorithm using \textit{funnels}. A network (or roadmap) of funnel-edges is iteratively constructed using sampling techniques, and a concurrent calculation of the shortest-path subgraph (tree) of funnels rooted at the goal ensures optimal funnel-path from robot configuration to the goal region. The use of incremental graph rewiring and a pre-computed library of motion primitives ensure that our method can quickly repair paths on-the-fly, \manuscriptRevisions{achieving real-time planning capabilities.}

\manuscriptRevisions{The roadmap of funnel-edges and its inter-composability information} are mapped using a directed-graph data structure representation, helping us leverage \manuscriptRevisions{computationally efficient} graph search methods to \manuscriptRevisions{quickly compute motion plans characterized by feedback control}. Analyzing and formally certifying stability of \manuscriptRevisions{closed-loop} trajectories using \manuscriptRevisions{Lyapunov theory and SOS optimization} ensures \manuscriptRevisions{invariance and safety} of the solution-paths. Additionally, verifying the composability of funnel-pairs turns out to be a \textit{relaxed} alternative to the two-point boundary value problem, encountered in most \mbox{sampling-based} motion planners that require rewiring. 

\manuscriptRevisions{Our framework is validated on simulated unicycle, cart-pole, and quadrotor platforms} in a variety of environments and scenarios. Performance of the algorithm in terms of success and traversed-trajectory length is examined. Our approach combines concepts from invariant set theory, sampling-based motion planning, and incremental graph-search \manuscriptRevisions{to create a unifying framework that enables \textit{global} feedback motion replanning for nonlinear robot systems in obstacle-cluttered dynamic workspaces.}

\begin{acks}
\manuscriptRevisions{We would like to thank all the anonymous reviewers of this paper, as well as the reviewers of the preliminary version of this work that appeared in WAFR `22, for their insightful comments and feedback. The authors are grateful to Professor Nikhil Chopra for all the valuable discussions on this work. We also thank the members of Motion and Teaming Lab, UMD --- Sharan Nayak, Loy McGuire, Alex Mendelsohn, Alkesh Srivastava, and Dalan Loudermilk for their feedback during the preparation of this manuscript.}

%
\manuscriptRevisions{During the preparation of this manuscript, the authors used \textit{Anthropic’s Claude} to assist with copy-editing and grammar checking, identifying relevant literature for the related work section, generating boilerplate and visualization code, and reviewing code. All content was subsequently reviewed and verified by the authors.} 
\end{acks}

\begin{funding}
This work was partially supported by the Naval Air Systems Command (NAVAIR) under the grant N00421-21-1-0001.
\end{funding}

\balance

\bibliographystyle{SageH} 

\end{document}